\documentclass[lettersize,journal]{IEEEtran}
\usepackage{amsmath,amsfonts}
\usepackage{algorithmic}
\usepackage{algorithm}
\usepackage{array}
\usepackage[caption=false,font=normalsize,labelfont=sf,textfont=sf]{subfig}
\usepackage{textcomp}
\usepackage{stfloats}
\usepackage{url}
\usepackage{verbatim}
\usepackage{graphicx}
\usepackage{cite}

\usepackage{amssymb}

\usepackage{amsmath}
\usepackage{color}
\usepackage{times}
\usepackage{epsfig}
\usepackage{graphics}
\usepackage{amsmath}
\usepackage{amssymb}
\usepackage{multirow}
\usepackage{amsthm,amsmath,amssymb}
\usepackage{mathrsfs}
\usepackage{rotating}
\usepackage{bbm}
\usepackage{booktabs}
\usepackage{tabularx}
\usepackage{enumitem}

\setlist[enumerate]{listparindent=\parindent}
\begin{document}
	
	%	\title{
	%		Level-Aware Fusion Networks for Remote Sensing Image to Consistent Multi-level Map Translation}
	\title{
		Level-Aware Consistent Multilevel Map Translation From Satellite Imagery}
	\author{
	    Ying~Fu,
		Zheng~Fang,
		Linwei~Chen, 
		Tao~Song,
		Defu~Lin,
		\thanks{
			Z. Fang, Y. Fu are with the School of Computer, Beijing Institute of Technology, Beijing 100081, China (fuying@bit.edu.cn, fangzheng@bit.edu.cn).
			
			L. Chen is with the School of information and electronics, Beijing Institute of Technology, Beijing 100081, China (e-mail: chenlinwei@bit.edu.cn).
T. Song and D. Lin are with the School of Astronautics, Beijing Institute of Technology, Beijing 100081, China (10901034@bit.edu.cn, lindf@bit.edu.cn).}% 
	}
	%\author{IEEE Publication Technology,~\IEEEmembership{Staff,~IEEE,}
	% <-this % stops a space
	%\thanks{This paper was produced by the IEEE Publication Technology Group. They are in Piscataway, NJ.}% <-this % stops a space
	%\thanks{Manuscript received April 19, 2021; revised August 16, 2021.}}
	
	% The paper headers
	\markboth{IEEE Transactions on Geoscience and Remote Sensing}%
	{Fu \MakeLowercase{\textit{et al.}}: Level-Aware Consistent Multilevel Map Translation From Satellite Imagery}
	
	%\IEEEpubid{0000--0000/00\$00.00~\copyright~2021 IEEE}
	% Remember, if you use this you must call \IEEEpubidadjcol in the second
	% column for its text to clear the IEEEpubid mark.
	
	\maketitle
	
	\begin{abstract}
		%\linwei{Rewrite this part.}
		%		It is easier and faster to update maps by using deep learning to translate remote sensing images into multi-level maps.
		With the rapid development of remote sensing technology, we can get high-quality remote sensing images.
		They contain rich cartographic information and make it possible to translate remote sensing images into maps quickly and conveniently by using the deep learning technique.
		However, existing methods either only focus on the generation of single-level remote sensing images to maps, or do not fully consider the challenges of the generation of multi-level remote sensing images to maps and tackle them.
		%		In this paper, we analyze three challenges in multi-level map generation and propose a novel level-aware fusion network for consistency multi-level map translation.
		In this paper, we propose a novel level-aware fusion network for the remote sensing based multi-level map generation task.
		The proposed method aims to tackle three challenges of this task, including the large domain gap, level-dependent content differences, and main content consistency.
		%		Our network has the dual generator architecture, which is similar to a cartographer further retouching and correcting a map on a draft.
		%		This architecture is used to tackle the large domain gap.
		To deal with the large domain gap, we propose to generate maps in a coarse-to-fine way.
		Specifically, we first employ a map element extractor to extract the main geographic element feature from remote sensing images, which is helpful to keep the main content consistency.
		Secondly, we take a variety of information as inputs to improve the result of a render generator.
		The remote sensing image, level label, and feature are fed together into a render generator to generate the preliminary map.
		Thirdly, we design a level classifier to further explore the different levels of the map, which can well keep the level-dependent content differences.
		Finally, we design a multi-level fusion generator to generate a consistent multi-level map from the multi-level preliminary map, which further ensures the main content consistency.
		In addition, we collect a high-quality multi-level dataset for remote sensing based multi-level map generation.
		Experimental results on remote sensing based multi-level map generation show that the proposed method can provide substantial improvements over the current state-of-the-art remote sensing based map generation methods in terms of both objective metric and visual quality. 
		%		We conduct extensive experiments to demonstrate the effectiveness of our method, and we achieve better results at all levels.
	\end{abstract}
	
	\begin{IEEEkeywords}
		remote sensing image, large domain gap, level-dependent content differences, main content consistency.
	\end{IEEEkeywords}
	
	\section{Introduction}
	The multi-level map is widely used in the transportation industry, express delivery industry, personal travel, etc.
	Its production relies on vector data, which is time-consuming to collect and update \cite{shi2009automatic}. 
	Meanwhile, with the rapid development of remote sensing (RS) technology, the quality of RS images is getting higher.
	We can use satellites, drones, and airplanes to collect RS images of the areas we need timely.
	The collected high-quality RS images have high spatial resolution and contain rich cartographic information.
	This makes it possible to translate RS images into maps quickly and conveniently by using deep learning.

	%\figureautorefname
	%%%%%%%%%%%%%%%%%%%%%%%%%%%%%%%%%%%%%%%%%
	\begin{figure}[tb]
		\begin{center}
			\scalebox{0.60}{
				\begin{tabular}{cccccccccc}
					\begin{sideways}\end{sideways}
					\includegraphics[width=4.01cm, angle=0]{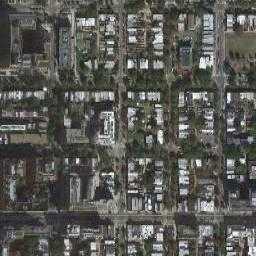}\hspace{-3mm}
					&\includegraphics[width=4.01cm, angle=0]{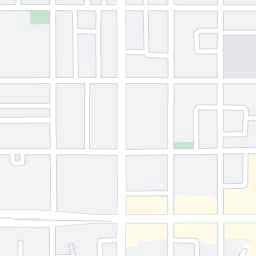}\hspace{-3mm}
					&\includegraphics[width=4.01cm, angle=0]{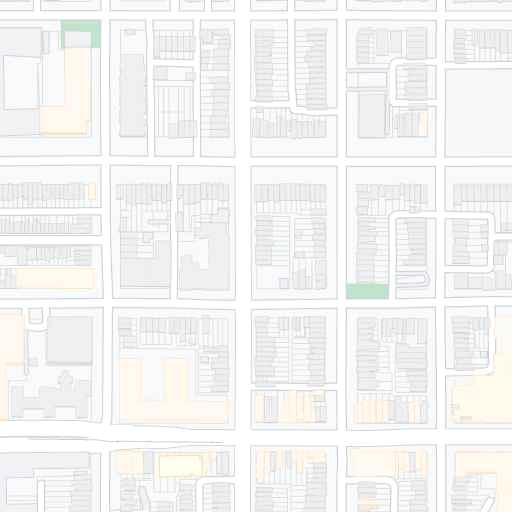}
					\begin{sideways}\end{sideways}
					\\
					(a) RS image & (b) map at the 16-th level & (c) map at the 17-th level\\
					& $512\times 512$ & $1024\times 1024$
					% \\ \label{fig:intro_a} & \label{fig:intro_b} & \label{fig:intro_c}
					\\
					\begin{sideways}\hspace{+6mm} 16-th level\end{sideways}
					\includegraphics[width=4.01cm, angle=0]{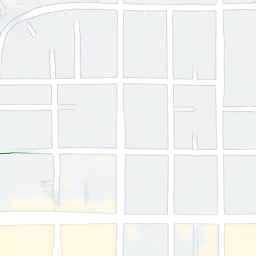}\hspace{-3mm}
					&\includegraphics[width=4.01cm, angle=0]{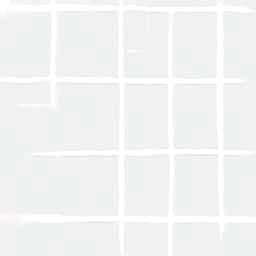}\hspace{-3mm}
					&\includegraphics[width=4.01cm, angle=0]{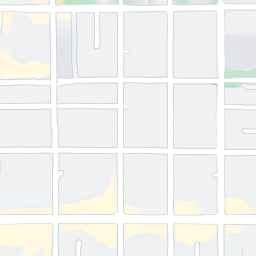}\hspace{+0mm}
					%&\includegraphics[width=4.01cm, angle=0]{img/results/15_GT_1_3_6.jpg}
					\begin{sideways}\qquad $512\times 512$\end{sideways}
					\\
					\begin{sideways}\hspace{+6mm} 17-th level\end{sideways}
					\includegraphics[width=4.01cm, angle=0]{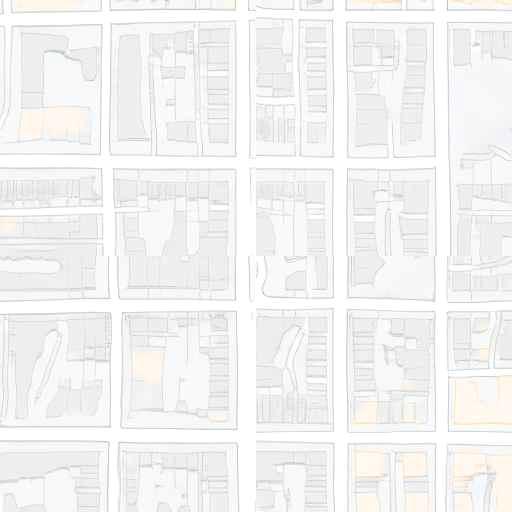}\hspace{-3mm}
					&\includegraphics[width=4.01cm, angle=0]{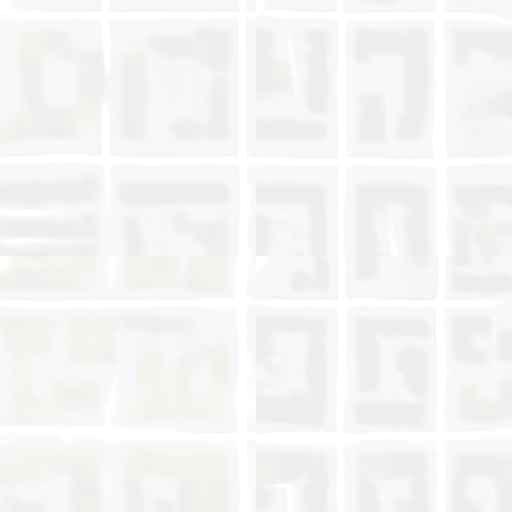}\hspace{-3mm}
					&\includegraphics[width=4.01cm, angle=0]{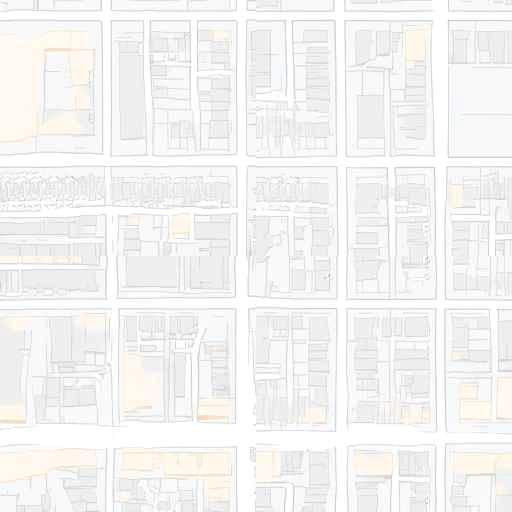}\hspace{+0mm}
					%&\includegraphics[width=4.01cm, angle=0]{img/results/16_GT_1_3_6.jpg}
					\begin{sideways}\qquad $1024\times 1024$\end{sideways}
					\\
					(d) Pix2PixHD \cite{pix2pixhd}  & (e) SMAPGAN \cite{smapgan} & (f) Ours
					% \caption{}
					% \subfloat[]{\label{fig:intro_d}} % & \label{fig:intro_e} & \label{fig:intro_f}
					% &(d) Ground truth
					%& (d) Ours & (e) Ground truth
					%(a) & (b) & (c) & (d) %& (e) \\
			\end{tabular}}
		\end{center}
		\vspace{-2mm}
		\caption{
			The RS based multi-level map generation is at different levels. (a) The RS image. (b) and (c) The corresponding ground truth map at the 16-th and the 17-th levels. 
			It can be seen that there are differences between maps at different levels, but there are also similarities and pixel distribution varies greatly between RS images and maps.
			%Results of generated maps with multiple zoom levels from existing single-level map generation methods. 
			(d)-(f) Results from the existing RS based single-level map generation methods (Pix2PixHD \cite{pix2pixhd} and SMAPGAN \cite{smapgan}), and ours. It can be seen that our method provides high accuracy. 
			% Examples of multi-level maps generation from aerial images. 
			%(a) Aerial image; (b) results of Pix2PixHD \cite{pix2pixhd}; (c) results of SMAPGAN \cite{2020smapgan}; 
			%(d) Our results; (e) Ground truth. 
			%It shows our method achieves better accuracy and main content consistency than existing single-level map generation methods.
		}
		\vspace{-4mm}
		\label{fig:intro}
	\end{figure}
	
	Recently, some works have utilized deep learning to generate map image from RS image \cite{smapgan,geogan,fuying,cscgan, Multi-scale}.
	% RS images can be easily collected and updated with the help of airplanes and satellites.
	% And as soon as the latest RS images are obtained, these algorithms can generate map images in seconds. 
	% Update can be in second.
	% real-time satellite
	% In this way, map can be updated in time and with low cost.
	However, these existing methods~\cite{smapgan,geogan,fuying} are limited to single-level map. 
	These methods provide maps on a single scale and easily lead to the content inconsistency problem when applied to multi-level map (see Figure~\ref{fig:intro}(d) and (e)).
	%	There are other methods\cite{cscgan, Multi-scale} that are designed for multi-level map generation. 
	Besides, some methods\cite{cscgan, Multi-scale} are designed for the RS based multi-level map generation, but they do not adequately analyze the specificity of the RS based multi-level map generation.
	It limits their accuracy and they fail to deal with the following three challenges.
	$\romannumeral1)$ {\bf Large domain gap}. There is large domain gap between RS image and map, \emph{e.g.}, pixel distribution is very different in RS image and map (see Figure~\ref{fig:intro}(a) and (b)).
	% In general, existing studies have difficulty generating high-quality multi-level maps, because three problems are not fully considered.
	$\romannumeral2)$ {\bf Level-dependent content differences}. 
	Maps at different levels have different scales, their content (\emph{e.g.}, size of map elements) is adjusted and optimized in terms of their scales.
	It makes the content at each level slightly different (see Figure~\ref{fig:intro}(b) and (c)).
	% Multi-level maps have differences between levels, with different levels of maps showing different details and different sizes of map elements;
	% \fangzheng{e, it is not like font sty, it is selectively expressed at different levels}
	$\romannumeral3)$ {\bf Main content consistency}. Maps at different levels provide information about the same geographic area, thus they should be consistent in the main content (see Figure~\ref{fig:intro}(b) and (c)), \emph{i.e.}, the main map elements in the same geographic area should be the same.

\begin{figure}[tb]
		\centering %使插入的图片居中显示
		\scalebox{0.60}{
			\begin{tabular}{c}
				\includegraphics[width=12cm, angle=0]{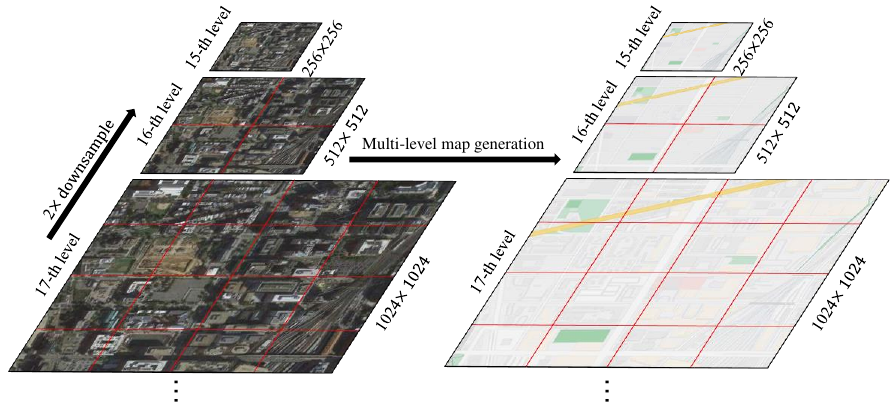}\\
				(a) The process of the RS based multi-level map generation.  \\
				%\fbox{\rule{0pt}{2in} \rule{.9\linewidth}{0pt}} \\
				\includegraphics[width=14cm, angle=0]{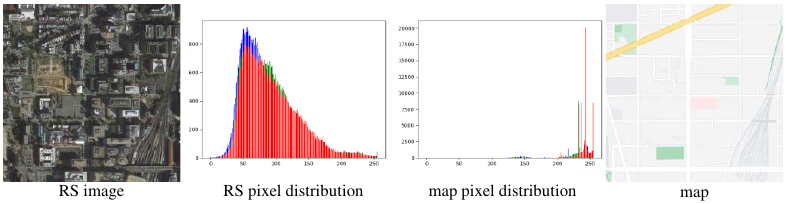}\\
				(b) The pixel distribution of RS image and map.\\
				\includegraphics[width=14cm, angle=0]{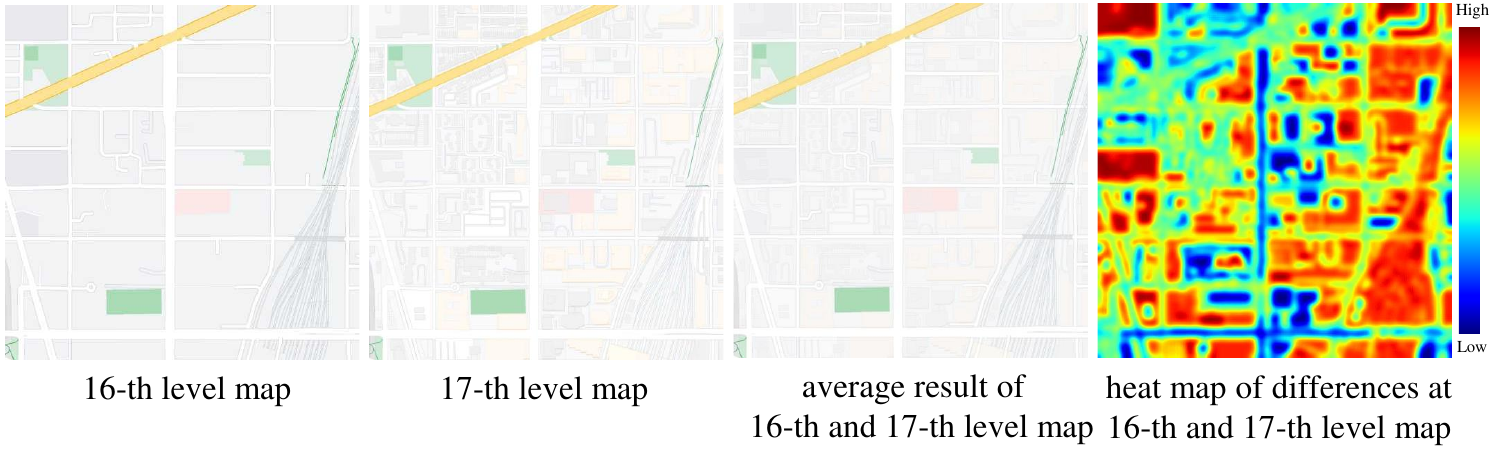}\\
				(c) The maps at 16-th level and 17-th level, average result, and heat map of differences.
			\end{tabular}
		}
		\vspace{-0mm}
		\caption{
			The illustration of the RS based multi-level map generation, large domain gap, level-dependent content differences, and main content consistency.
			(a) The overview of the RS based multi-level map generation. The multi-level map is a set of maps with a pyramid structure. (b) The pixel distributions of the RS image and map show the large domain gap between the RS image and the map. (c) The average result looks like the 16-th and the 17-th level maps. It means that there is consistency between the main geographical elements of the different levels, \emph{i.e.}, main content consistency. The heat map is obtained by mapping the absolute value of pixel difference between the 16-th and the 17-th level maps. The bluer color denotes the smaller value difference between pixels, \emph{i.e.}, main content consistency. The redder color denotes the greater value difference between pixels, \emph{i.e.}, level-dependent content differences.
			%			
			%			The blue content means main content consistency, and the red content means level-dependent content differences.
			%Based on pixel-wise understanding of aerial images, we first generate maps for each zoom level as initial maps with level-aware map generator. Then consistency-aware map generator takes initial maps at different zoom level as sequence to generate refined map. It builds connection between maps at different zoom level, so as to keep the content consistency and refine maps at each zoom level. 
		}
		\vspace{-0mm}
		\label{fig:3}
	\end{figure}

	To generate a high-quality multi-level map from RS image, in this paper, we propose a level-aware fusion network to tackle these challenges. 
	It consists of a level classifier, a map element extractor, a render generator, and a multi-level fusion generator. 
	As for the large domain gap, the huge difference in pixel distribution of RS image and map makes it difficult for the generator to generate a high-quality map, as shown in Figure~\ref{fig:3}(b).
	%	Because RS image and map are not strictly aligned.
	%	The real map needs to consider the elements of beauty and practicality, omit some edge details, and supplement some occluded content.
	%	The cartographers need to smooth the edges of the map elements and supplement the occluded contents on the draft map.}
	%\linwei{Why is it hard? }
	Thus, we propose to generate maps in a coarse-to-fine way.
	Specifically, we design the dual generator architecture for the network, the render generator, and the multi-level fusion generator.
	We use the render generator to generate preliminary maps, and then use the multi-level fusion generator to generate refined maps based on the preliminary maps.
	%	This is similar to a cartographer further retouching and correcting a map on a draft.
	As for the level-dependent content differences, maps at different levels display different geographic elements.
	As shown in Figure~\ref{fig:3}(c), the red part of the heat map shows the differences between maps at different levels.
	We design a level classifier to ensure the level-dependent content differences.
	It can discriminate maps from different levels and force the networks to generate a map with level-specific content.
	As for the main content consistency, we need to ensure that the main geographical elements of maps at different levels are displayed in the corresponding positions.
	As shown in Figure~\ref{fig:3}(c), the blue part of the heat map shows the same geographic elements between different levels.
	We design a map element extractor and a multi-level fusion generator to tackle these problems.
	%	To keep content consistent, . 
	The map element extractor aims to extract the feature of the main geographic elements (\emph{e.g.}, main roads, waters, and background) from the RS image.
	This feature can help the generator to pay more attention to these geographic elements, which can alleviate the lack of the main geographic elements at all levels.
	The multi-level fusion generator aims to fusion the $(k-1)$-th level preliminary map and the $k$-th level preliminary map to generate the $k$-th level refined map.
	We perform the fusion operation at each level to further ensure the main content consistency. 
	
	In addition, we collect a large-scale RS based Multi-Level Map Generation (MLMG) dataset with equal amounts of data at four levels (15, 16, 17, and 18) to ensure that all levels are balanced for training.
	%	Because there is no existing suitable multi-level map datasets for training and evaluation.
	%	The dataset is collected from four major U.S. cities and four major Chinese cities.
	To keep the data diversity, the dataset is collected from the United States and China, two countries with large differences in RS image and map image.
	For each country, we provide 8000 samples for training and 1700 samples for evaluation. 
	Each sample consists of an RS image, a corresponding map image, a level label, and an element label.
	%\fangzheng{(2000*4+1700)*2=19400}
	%\linwei{2000*4 = 8000!= 19400}
	%There are 2000 pairs for each level to training,.
	% 	\linwei{why????????}
	% \fangzheng{It is explained in the data set section, there is no need to write such detailed introduction, right?}
	
	In summary, our main contributions are as follows
	%\linwei{rewrite, according to intro above.}
	\begin{itemize}
		\item{We present a level-aware fusion network to generate a high-quality multi-level map from RS image only.}
		\item{We design render generator, level classifier, map element extractor, and multi-level fusion generator to tackle challenges of large domain gap, level-dependent content differences, and main content consistency.}
		%		\item{Design map element extractor and multi-level fusion generator to ensure content consistency for multi-level map and to tackle map aesthetics,}
		%		\item{We collect an RS based multi-level map generation dataset, which has the same amount of data at each level to avoid data imbalance between different levels.}
		\item{We collect an RS based multi-level map generation dataset, which can serve as a benchmark to evaluate and improve the multi-level map generation method.}
		%		\item{We present a level-aware fusion network to generate consistent multi-level map translation. It solves the level-dependent content differences, content consistency and map aesthetics and can generates more accurate multi-level map.}
		%			and generates more accurate multi-level maps. 
		%			\linwei{what challenges?}}
		%		\item{We design a level classifier, a map element extractor, a multi-level fusion generator to solve the three challenges, and achieve satisfactory performance.}
		%		\item{We collect a dataset of multi-level data with the same amount of data in each level. Its quantity and quality exceed the existing map generation dataset.}
		%		\item{We collect a large scale high quality multi-level map genertion dataset. It quantity and quality exceed the existing map generation dataset. }
	\end{itemize}
	
	The remainder of this paper is organized as follows.
	Section \uppercase\expandafter{\romannumeral2} reviews the related work. 
	%	Section \uppercase\expandafter{\romannumeral3} provides motivation and network details.
	%	In Section \uppercase\expandafter{\romannumeral4}, we introduce a large-scale dataset named RS images dataset for multi-level map generation
	%	(MLMG). 
	In Section \uppercase\expandafter{\romannumeral3}, we introduce the motivation and the details of our methods.
	Section \uppercase\expandafter{\romannumeral4} introduces our collected dataset (MLMG). 
	We provide experimental results and comparisons in Section \uppercase\expandafter{\romannumeral5}. 
	Finally, the conclusion is drawn in Section \uppercase\expandafter{\romannumeral6}.
	
	\section{RELATED WORK}
	In this section, we first briefly review the RS based high-level visual tasks, then introduce the existing studies on the RS based map generation in detail, which include the RS based single-level map generation and the RS based multi-level map generation, and finally introduce the existing public datasets for the RS based map generation.
	%%%%%%%%%%%%%%%%%%%%%%%%%%%%%%%%%%%
	\subsection{RS based high-level visual task }
	With the development of RS technology, the acquisition of high-quality RS images is simpler and more convenient. 
	This facilitates methods based on deep learning, which requires high-quality data for training.
	%	High-quality RS images provide support for the relevant deep learning methods based on RS images.
	%	High-quality RS images are widely used, including RS semantic segmentation, RS road extraction, and RS based map generation.
	The RS based high-level visual tasks include RS based semantic segmentation, RS based road extraction, RS based map generation, and so on.
	There are many categories and small sizes of geographical elements in RS images, which makes RS semantic segmentation a certain difficulty.
	The existing RS based semantic segmentation methods\cite{kampffmeyer2016semantic,kemker2018algorithms,diakogiannis2020resunet,dong2019denseu} mainly solve this problem of difficult semantic segmentation of geographical elements in RS images.
	Existing works\cite{TGRS1,TGRS2,TGRS3,TGRS4,TGRS5,TGRS6,TGRS7} focus on extracting road from RS images.
	The task of RS based road extraction is to extract the roads from RS images.
	They use the geometric and topological features of roads to assist the road extraction.
	The existing RS based target detection methods\cite{han2021redet,ding2019learning,yang2019scrdet} are mainly to solve the problem of detecting small and dense targets with arbitrary rotation angles in RS images.
	Besides, there are also some RS based map generation methods\cite{smapgan,fuying,geogan,Multi-scale,cscgan}. 
	These methods make it possible to generate maps quickly and conveniently.
	\subsection{RS based map generation}
	%	In the traditional method, map is produced by experts from map vector data.
	%	This map production method has high map accuracy and good quality, but the production process is too time-consuming.
	%	It is difficult to map the disaster area in time in case of sudden geographical disasters.
	The RS based map generation is an essential image-to-image translation task.
	It aims to convert the RS image to a readable map.
	However, the RS based map generation needs to additionally consider the large domain gap between RS image and map, and solve this problem to improve the result.
	There are some classic methods\cite{pix2pix, pix2pixhd, cycleGAN, stargan,starganv2} for the image-to-image translation task.
	%	Next, we introduce some classic methods for the image-to-image translation task.
	%	Pix2pix\cite{pix2pix} is a unified framework to tackle the image translation task.
	%	It uses cGAN\cite{cgan} to implement segmented image to street-view translation, edge image to real image translation, and RS image to map translation.
	%	Pix2pixHD\cite{pix2pixhd} improves on Pix2pix by using multi-scale discriminators and generators to tackle the translation task for the high-resolution image.
	%	%	CycleGAN\cite{cycleGAN} is proposed to solve the image translation problem for unpaired data.
	%	Although Pix2pix and Pix2pixHD work well for image translation, they require the availability of pairing data.
	%	CycleGAN\cite{cycleGAN} introduces cycle consistency to tackle the image translation problem using unpaired data.
	%	Besides, StarGAN\cite{stargan} and StarGANv2\cite{starganv2} are proposed to tackle the multi-domain image translation problem, and they are both supervised methods.
	%	They use one generator to implement the image translation between multi-domains and can effectively utilize the data information of different domains.
	However, they are not specifically designed for the RS based map generation task and do not consider the large domain gap between RS images and maps.
	These make most of their results inferior to those of methods specifically designed for the translation from RS images to maps.
	There are some methods\cite{geogan,smapgan,fuying} designed specifically for the RS based map generation tasks.
	GeoGAN\cite{geogan} attempts to translate RS images to map images using cGAN\cite{cgan}.
	%	SMAPGAN\cite{smapgan} proposes a semi-supervised generative model that allows map generation using incompletely paired RS-map data.
	SMAPGAN\cite{smapgan} is a semi-supervised model that uses incompletely paired RS image-map data for training and generates high-quality maps.
	%	It allows map generation using incompletely paired RS-map data.
	Fu \emph{et al.}\cite{fuying} propose CreativeGAN to generate more accurate map images using semantic information.
	%	However, these studies are limited to single-level map generation tasks and are not extended to multi-level map generation tasks.
	However, these methods only consider the RS based single-level map generation.
	
	%	Chen \emph{et al.}\cite{Multi-scale} proposes a simple tandem training strategy to solve multi-level map generation task.
	Chen \emph{et al.}\cite{Multi-scale} propose a simple training strategy to generate the multi-level map.
	At the highest level (the $k$-th level, when $k$ is the largest), it uses the RS image to generate the map.
	%	This is the same with other map generation methods.
	%	At other levels, it uses maps generated by high levels to generate maps for this level.
	At other levels, this strategy uses multiple separated models to learn the mapping relationship between the $k$-th map and the $(k-1)$-th map.
	This is the reason why it can only train on the dataset that collects map pairs.
	%	So ,it can only be trained on specially collected map-map pairs and is not easy to extend to other dataset.
	%	It takes map generated by high levels as input to generate map for low level.
	%	It takes the generated $k$-th map as input to generate the $(k-1)$-th map.
	Obviously, the results of this strategy are limited by the results of the highest level, and the error is accumulate along with the level.
	%	In addition, the strategy training process is cumbersome and does not make full use of data at all levels.
	In addition, the training process is cumbersome because it needs to train a special model for each level.
	Liu \emph{et al.}\cite{cscgan} propose a single model multi-level map generation network that can generate multi-level maps using a single model.
	The innovation of this network is the addition of a map-level classifier after the discriminator which is similar to StarGAN\cite{stargan}.
	%	It is similar to stargan\cite{stargan}.
	This method takes the ready-made road location shape information as one of the inputs.
	%	But it uses too much annotation information and ready-made road location shape information. \linwei{Unreadable. The related works are full of grammar mistakes.}
	%	This information costs a lot of time of the professional cartographers. 
	So we cannot use this method to quickly generate the multi-level map only from the RS image.
	In addition, the multi-level map discussed in this method is not a real multi-level map, \emph{i.e.}, a multi-level map of the same area.
	Its map dataset is a map of different levels from different regions.
	%	This method is difficult to use in practice for fast multi-level map generation.
	This limits its use in the RS based multi-level map generation.
	%	The goal of map generation tasks based on deep learning is to quickly generate maps. 
	%	This method obviously cannot achieve this goal. \linwei{How is it obvious?}
	
	In general, existing methods either only focus on a single-level, or cannot satisfy the needs of the multi-level map in the same area.
	Thus, we adequately analyze the challenges in the RS based multi-level map generation and propose an end-to-end method to generate the multi-level map only from the RS image.
	%	We propose an end-to-end method Our method only needs to use RS images to generate corresponding multi-level map images.
	%	\linwei{Summarize their shortcuts and explain how our method is different.}
	
	\subsection{Public dataset for the RS based multi-level map generation}
	The development of the RS based map generation datasets is still in a preliminary stage, and there is no well-developed dataset for the RS based multi-level map generation for the time being.
	Isola \emph{et al.}\cite{pix2pix} provide a small dataset of RS image-map pairs, but the dataset is relatively small and only has single-level data.
	With the development of RS technology, high-quality RS images are easier to obtain and the quality of datasets is higher.
	Fu \emph{et al.}\cite{fuying} collect and produce a large dataset, AIDOMG.
	The AIDOMG is sampled from nine regions, and it provides high-quality RS images, map images, and corresponding semantic labels for single-level.
	%	Unfortunately, this dataset only includes data at a single-level and does not expand to multi-levels.
	Liu \emph{et al.}\cite{cscgan} provide an RS based multi-level map dataset with annotated data, but this dataset does not have multi-levels of data for the same region.
	The details of these datasets are shown in Table \ref{tab:datasets}.
	%	The multi-level map generation task, the network needs the same amount of data in each level to ensure the training balance of each level.
	%	Besides, the network also needs to have a multi-level data of the same area as a test set for evaluating the network.
	In order to ensure the quality of results at all levels, it should provide the level balanced data for training and multi-level maps in the same area for evaluation.
	None of the existing datasets can satisfy the requirements of the RS based multi-level map generation dataset.
	Thus, we collect and produce a large RS based multi-level map dataset from Google Maps, which contains an equal number of samples at four levels for training, and multi-level data of the same area for evaluation.
	This dataset contains high-quality RS images and map images to provide support for our method training.
	%	Therefore, we collect and produce multi-level map data from Google Maps, containing eight different cities and four levels from 15-18.
	%	Our dataset has large samples and regional diversity
	%	Considering that the existing datasets are difficult to meet our requirements, we collect and produce multi-level map data from Google Maps, containing eight different cities and four levels from 15-18.
	
	%	\linwei{Summarize their shortcuts and show why our method is better.}
	
	\section{Method}
	In this section, we first formulate the task, and then we describe our model in detail.
	
	\subsection{Formulation}

	%\linwei{This part should be straight and concise.}
	%	The existing single-level maps generate good results\cite{geogan,smapgan,fuying}, but the single-level maps cannot satisfy people's needs for obtaining information of different levels of detail.
	%	Multi-level map generation is to generate maps at multiple levels, which look like an image pyramid, from RS images, as shown in Figure \ref{fig:3}(a).
	
	With the development of RS technology, we can quickly and simply collect high-quality RS images, which contain rich geographical information. 
	This facilitates the map generation task.
	Specifically, the RS based multi-level map generation task is to extract the geographical information in the RS image pyramid and generate the multi-level maps, as shown in Figure \ref{fig:3}(a).
	The RS image pyramid is obtained by performing a series of 2 downsampling on a single high-resolution RS image in terms of the scale of the map zoom level.
	%	RS based multi-level map generation task is to generate maps of multiple levels from the RS image pyramid, .
	The multi-level map shows a very different pixel distribution compared with the RS image, which is defined as a large domain gap (see Figure \ref{fig:3}(b)).
	It is similar to the RS image pyramid, but it cannot be obtained by downsampling. 
	Maps at different levels have some differences and similarities in the geographical elements, which are defined as level-dependent content differences and main content consistency (see Figure \ref{fig:3}(c)).
	These characteristics make the task challenging.
	%	With the development of RS technology, it is more convenient and simple to obtain high-quality RS images.
	%	This makes it possible to generate maps from RS images
	%	RS based multi-level map generation task is to generate maps of multiple levels from the RS image pyramid, as shown in Figure \ref{fig:3}(a).
	%	The RS image pyramid is obtained by performing a series of 2 downsampling on a single high-resolution RS image in terms of the scale of the map zoom level.
	%	Multi-level map generation is to use remote sensig images which have the image pyramid structure to generate multi-level maps which look like an image pyramid, as shown in Figure \ref{fig:3}(a).
	%	Multi-level mapa is widely used in our daily life, and it is necessary to propose a method to generate high-quality multi-level map.
	%	The existing methods of RS based map generation\cite{geogan,smapgan,fuying} focus on RS based single-level map generation, and cannot meet the requirement for obtaining detailed information of different levels.
	%	The large domain gap between RS image and map is also not considered in the existing method.
	%	It is necessary to propose a new method to generate high-quality multi-level maps.
	%	Using RS images to generate multi-level maps is a challenging and meaningful task.
	
\begin{figure*}[tb]
		\centering %使插入的图片居中显示
		\scalebox{0.8}{
			\begin{tabular}{c}
				\includegraphics[width=22cm, angle=0]{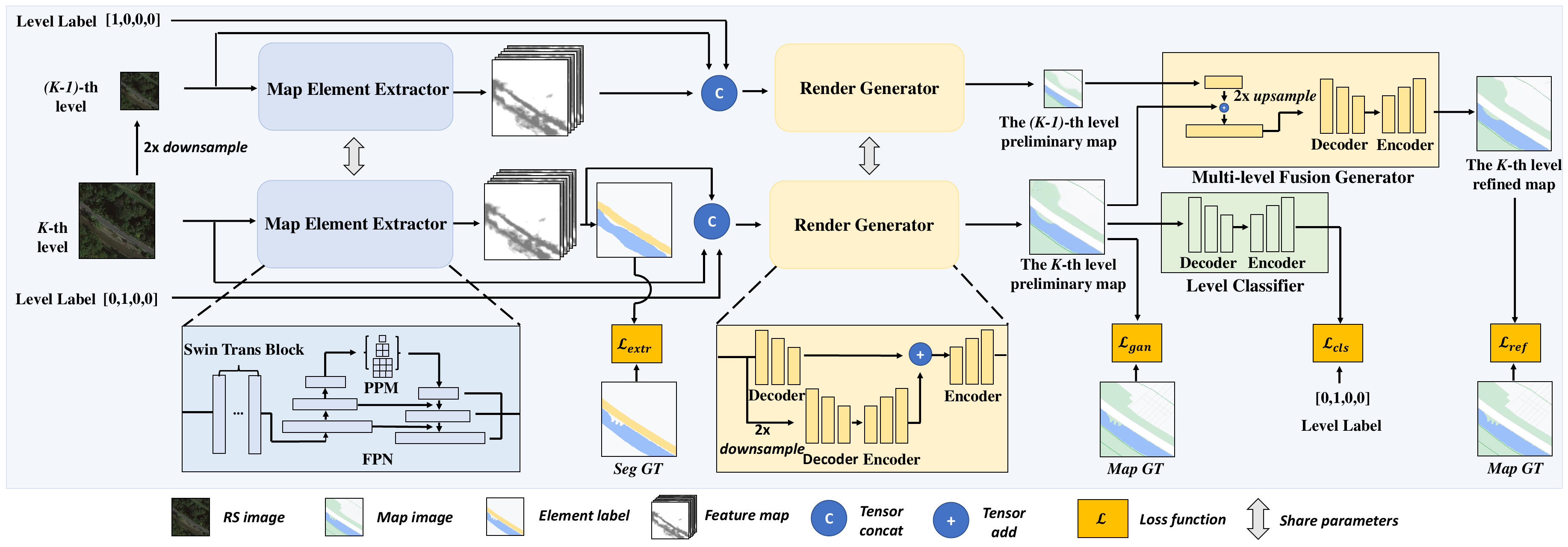}\\
				%				(a) The overview of our proposed method. \\
				%\fbox{\rule{0pt}{2in} \rule{.9\linewidth}{0pt}} \\
				
			\end{tabular}
			
		}
		\vspace{-1mm}
		\caption{
			The overview of our pipeline. The map element extractor is used to extract the main element feature. The function of the render generator is to generate the preliminary map by using the feature, level label, and RS image. Besides, the level classifier allows the render generator to learn the differences at different levels.
			Finally, the multi-level fusion generator fuses preliminary maps of different levels to generate a more accurate refined map.
		}
		\vspace{-2mm}
		\label{fig:overview}
	\end{figure*}

	To deal with these three challenges in the task of RS based multi-level map generation, \emph{i.e.}, large domain gap, level-dependent content differences, and main content consistency. We propose a level-aware fusion network to generate multi-level maps from RS images that are considered the large domain gap, the level-dependent content differents, and the main content consistency.
	It consists of a level classifier, a map element extractor, a render generator, and a multi-level fusion generator.
	The overview of our proposed method is illustrated in Figure~\ref{fig:overview}.
	
	%%%%%%%%%%%%%%%%%%%%%%%%%%%%%%%%%%%
	%%%%%%%%%%%%%%%%%%%%%%%%%%%%%%%%%%%

	%%%%%%%%%%%%%%%%%%%%%%%%%%%%%%%%%%%
	\begin{figure*}[tb]
		\begin{center}
			\scalebox{0.66}{
				\begin{tabular}{ccccc}
					\includegraphics[width=5cm, angle=0]{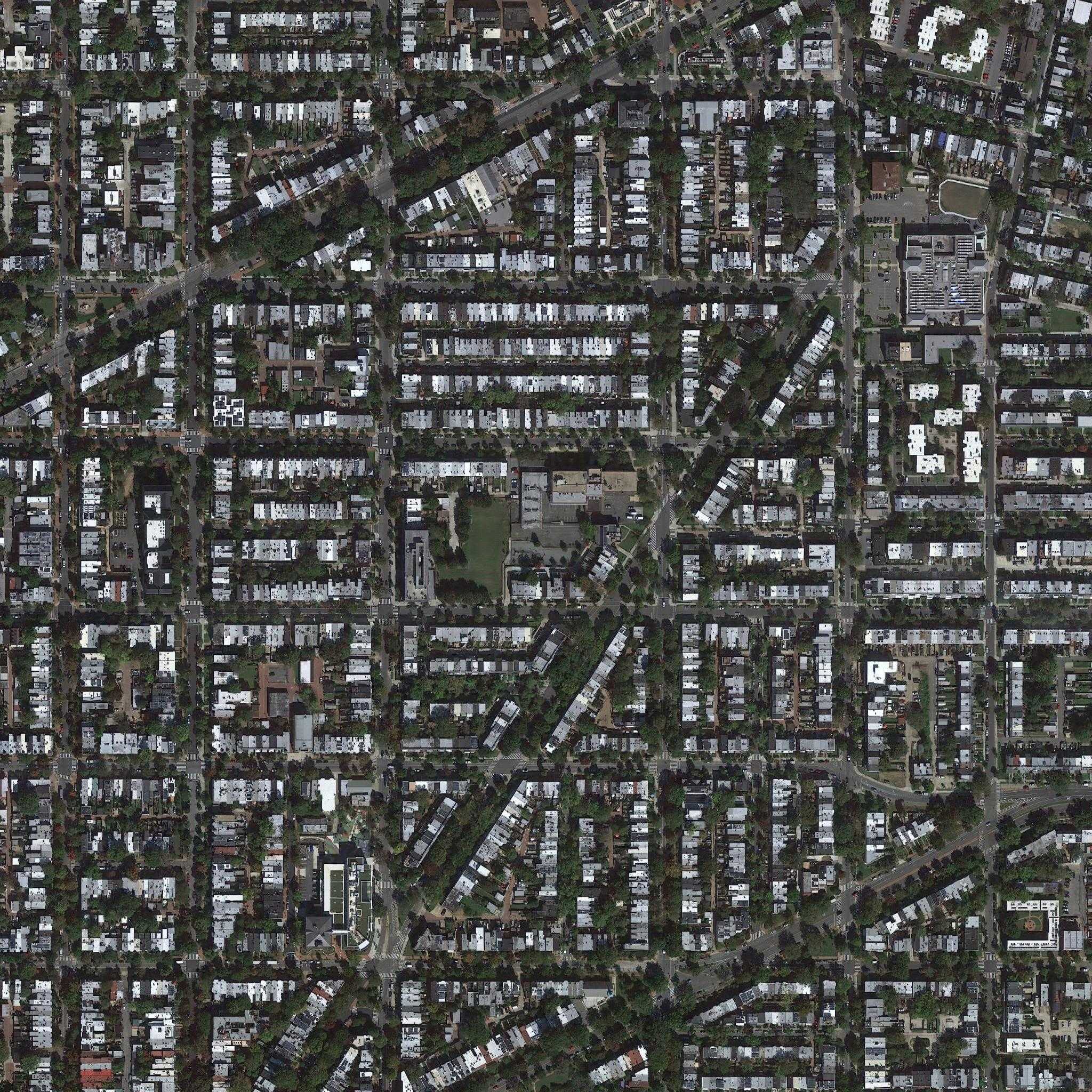}\hspace{-3mm}
					&\includegraphics[width=5cm, angle=0]{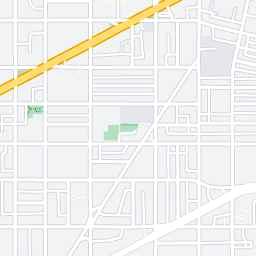}\hspace{-3mm}
					&\includegraphics[width=5cm, angle=0]{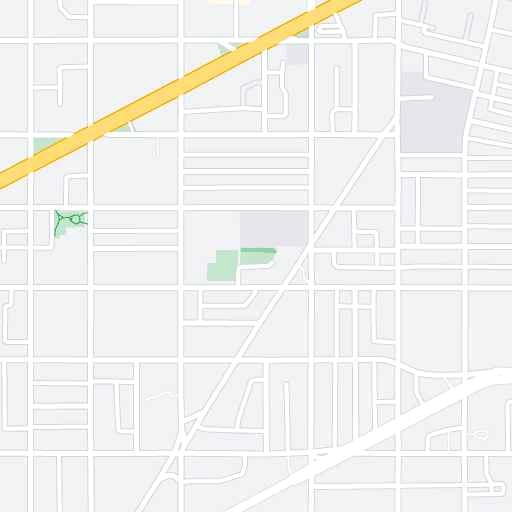}\hspace{-3mm}
					&\includegraphics[width=5cm, angle=0]{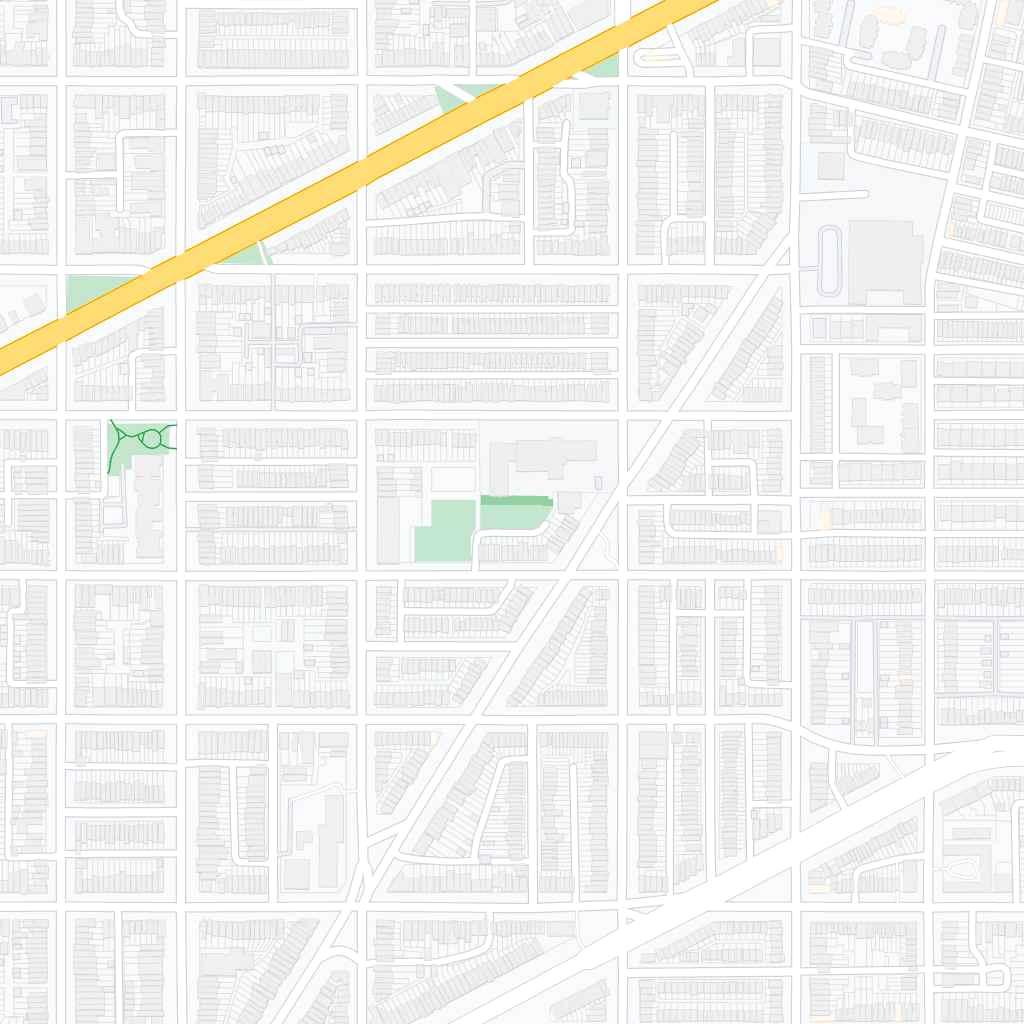}\hspace{-3mm}
					&\includegraphics[width=5cm, angle=0]{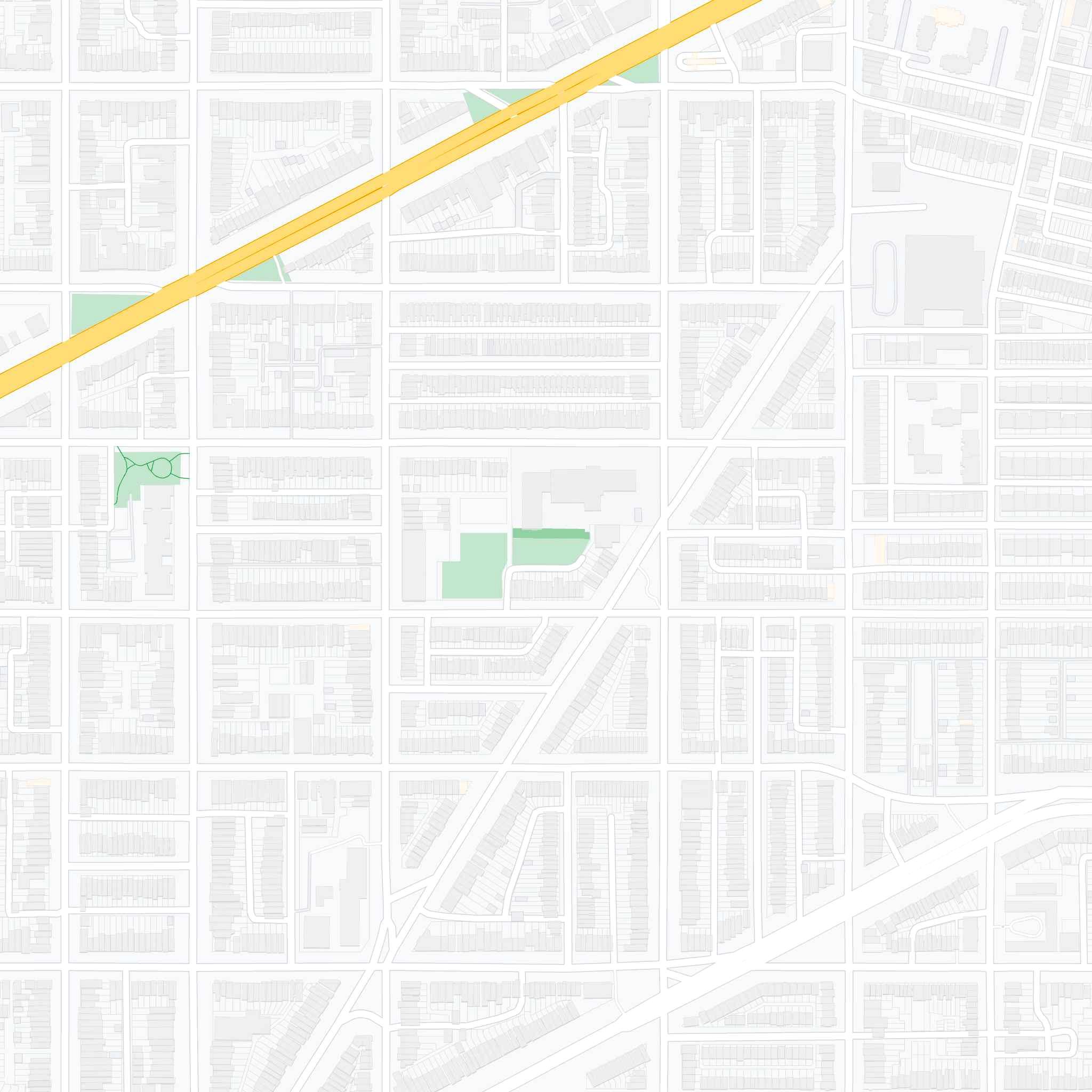}
					\\
					\includegraphics[width=5cm, angle=0]{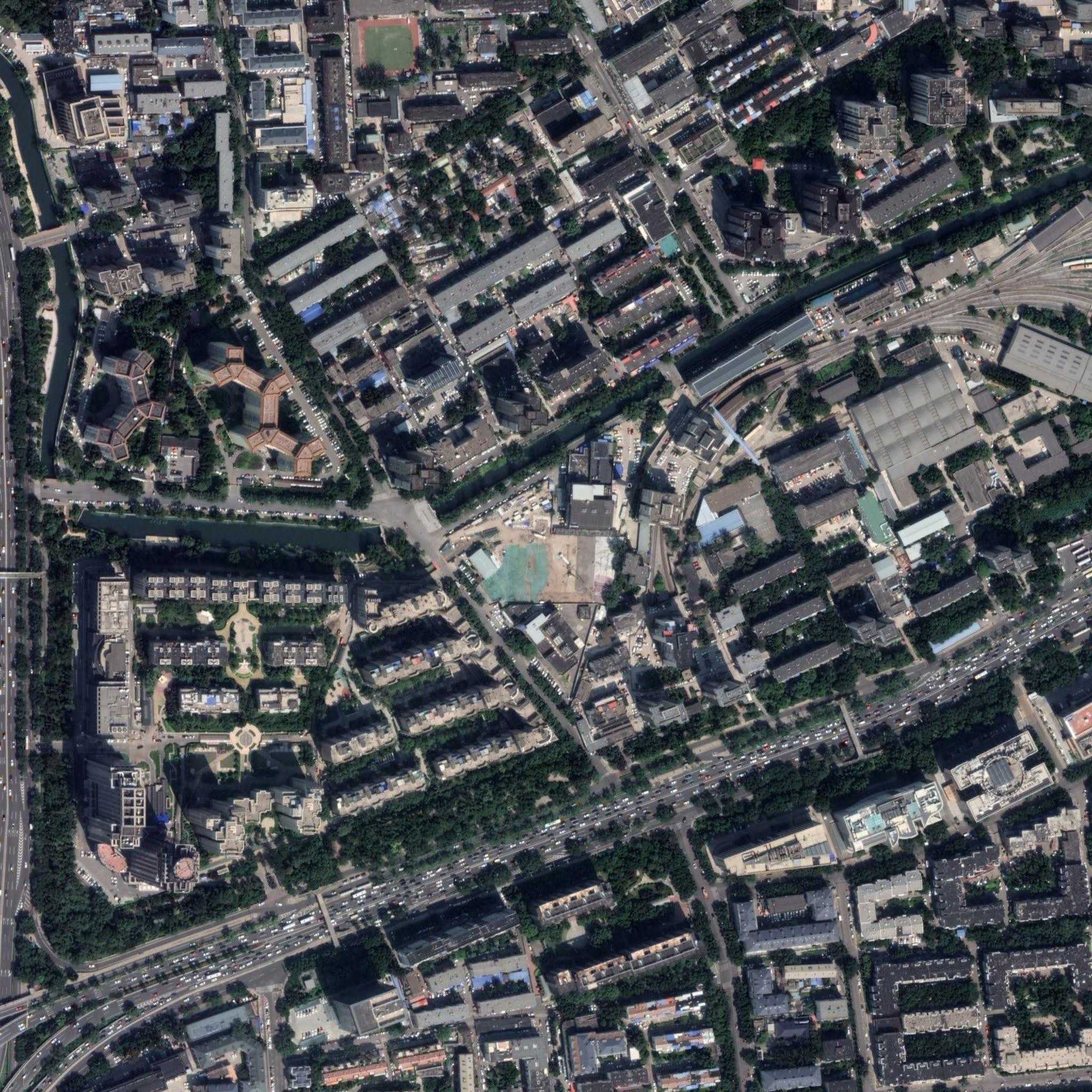}\hspace{-3mm}
					&\includegraphics[width=5cm, angle=0]{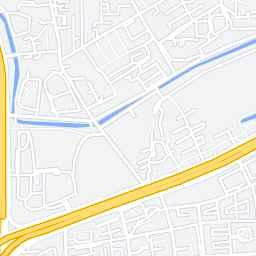}\hspace{-3mm}
					&\includegraphics[width=5cm, angle=0]{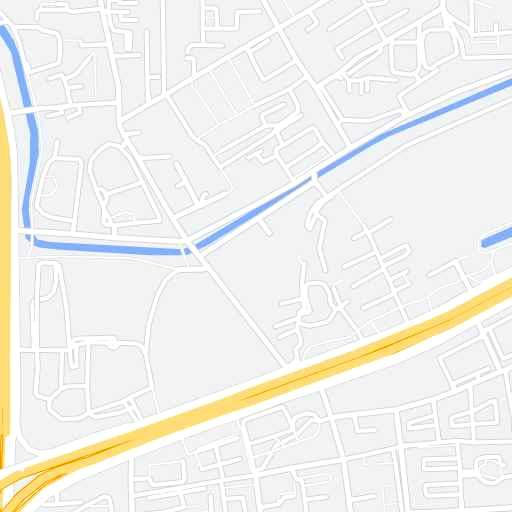}\hspace{-3mm}
					&\includegraphics[width=5cm, angle=0]{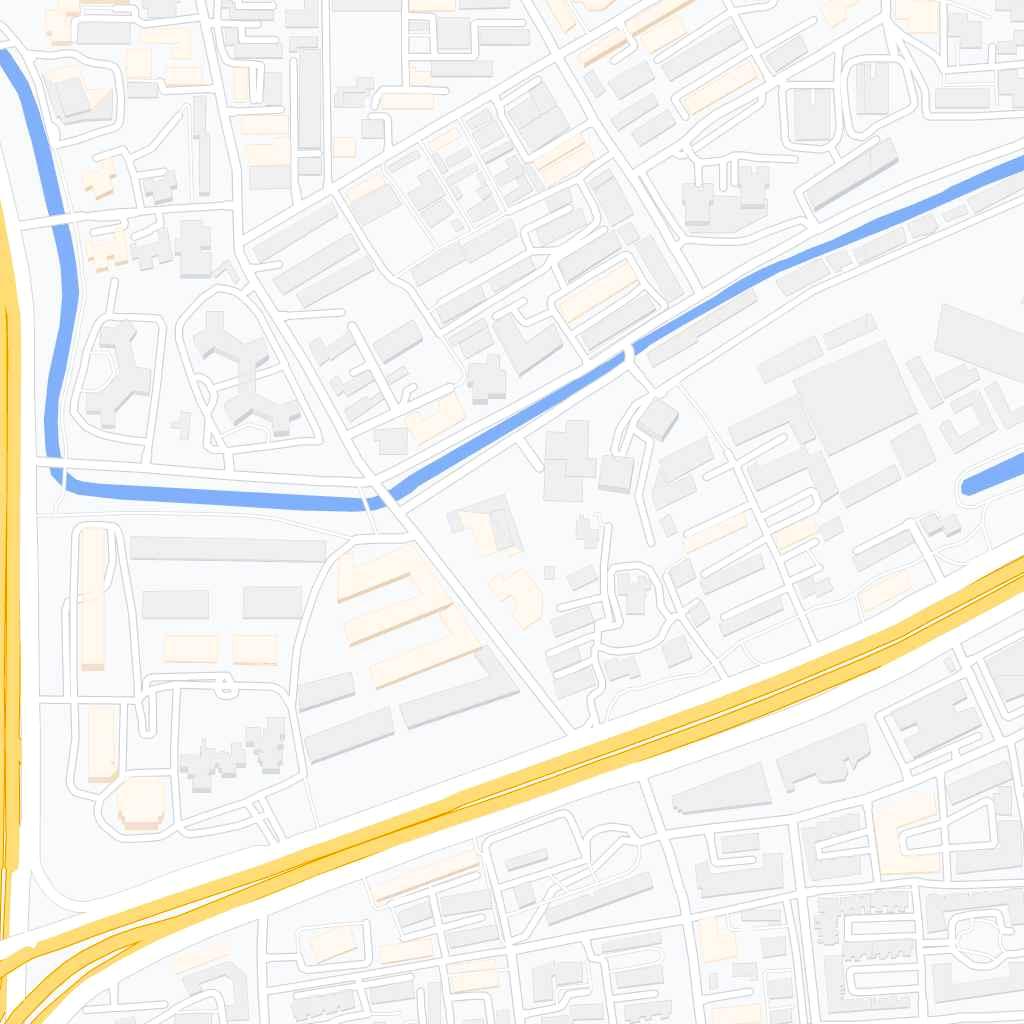}\hspace{-3mm}
					&\includegraphics[width=5cm, angle=0]{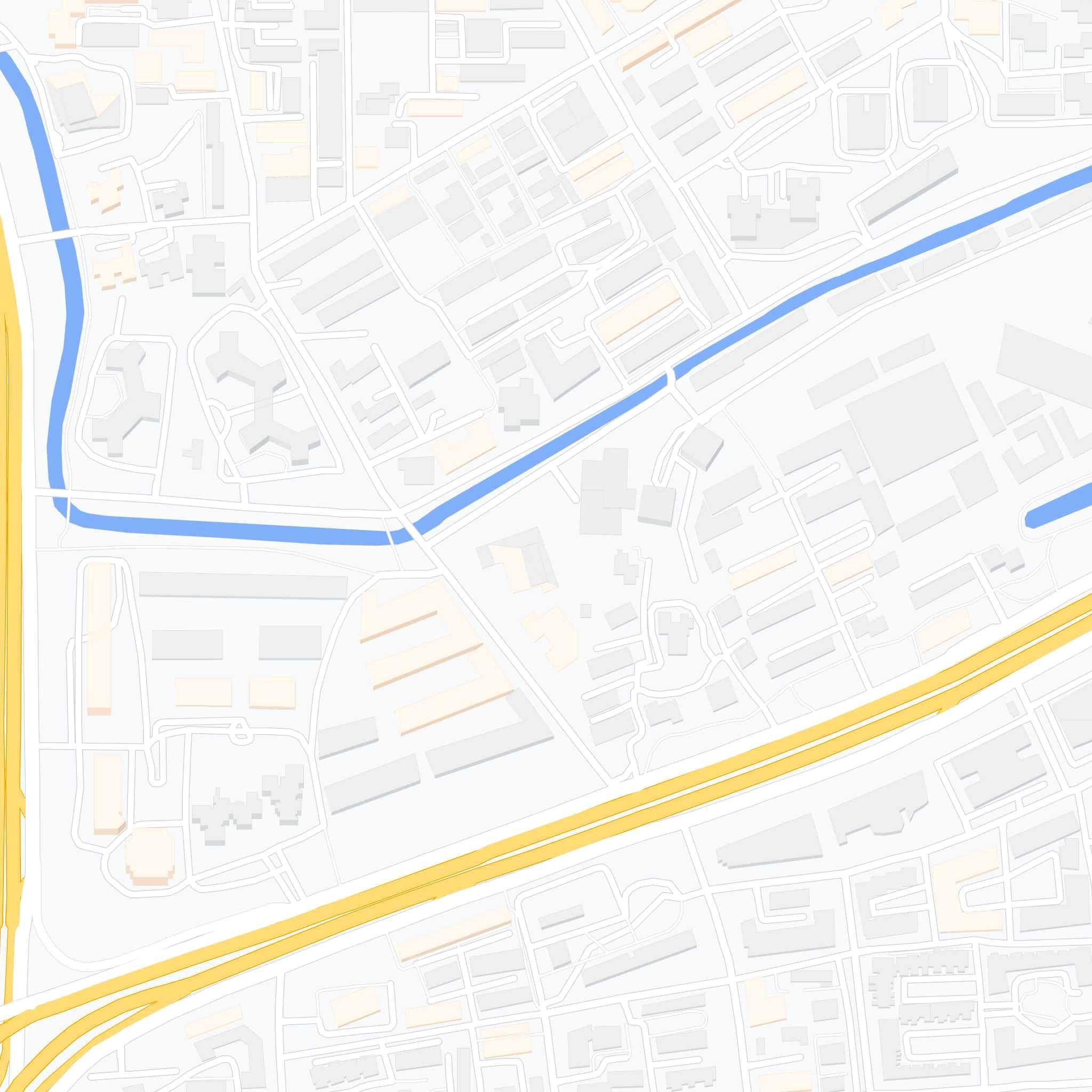}
					\\
					% (a) Aerial image & (b) 15-th level map & (c) 16-th level map & (d) 17-th level map & (e) 18-th level map
					(a) RS image & (b) map at the 15-th level & (c) map at the 16-th level & (d) map at the 17-th level & (e) map at the 18-th level
					\\
					$2048\times 2048$& $256\times 256$ & $512\times 512$ & $1024\times 1024$ & $2048\times 2048$
					\\
					
			\end{tabular}}
		\end{center}
		\vspace{3mm}
		\caption{Examples of our RS based Multi-Level Map Generation dataset. 
			%The first row are samples from Shanghai, the second row columns are samples from Rio de Janeiro.
			The first row shows the samples from the US, the second row shows the samples from CN.}
		\vspace{-3mm}
		\label{fig:dataset}
	\end{figure*}
	%%%%%%%%%%%%%%%%%%%%%%%%%%%%%%%%%%%
	
	%%%%%%%%%%%%%%%%%%%%%%%%%%%%
	\begin{table}[tb]
		\begin{center}
			\caption{
				% Comparison between our Multi-Level Map (MLM) dataset and existing map datasets.
				Comparison with existing map datasets.
				% MLM provides more types of data (aerial images, map, segmentation label) and larger number of samples in multi-level. 
				MLMG provides larger number of samples and in more levels.
			}
			\label{tab:datasets}
			\scalebox{0.81}{
				\begin{tabular}{c|c|c|c|c|c|c}
					\hline
					Dataset & RS & Map& Label&Same Area& Level Balanced Data&Levels \\
					\hline
					Isola ~\cite{pix2pix} & $\surd$ & $\surd$ &$\times$&-&-& 1\\ 
					\hline
					AIDOMG ~\cite{fuying} & $\surd$ & $\surd$ &$\surd$&-&-& 1\\ 
					\hline
					SA dataset ~\cite{cscgan} & $\surd$ & $\surd$ &$\times$&$\times$&$\times$& 5\\ 
					\hline
					MLMG (ours) & $\surd$& $\surd$ &$\surd$&$\surd$&$\surd$& 4 \\
					\hline
			\end{tabular}}
		\end{center}
		\vspace{3mm}
		
		\vspace{-2mm}
		
	\end{table}
	% \vspace{-2mm}
	%%%%%%%%%%%%%%%%%%%%%%%%%%%%
	
	%%%%%%%%%%%%%%%%%%%%%%%%%%%%
	\begin{table}[tb]
		\begin{center}
			\caption{Details of our RS based Multi-Level Map Generation dataset. 
				It consists of samples from the United States (US) region and the Chinese (CN) region.  }
			\label{tab:MLM}
			\scalebox{0.88}{
				\begin{tabular}{c|c|c|c|c}
					\hline
					%\multirow{2}{*}{Zoom Level} & Train Samples & Test Samples &Train + Test & \multirow{2}{*}{Spatial Resolution} \\ % {Distance per Pixel} \\
					Zoom & Train Samples & Test Samples &Train + Test & Spatial  \\
					Level & US $|$ CN &  US $|$ CN &  US $|$ CN & Resolution \\
					\hline
					15 & 2,000 $|$ 2,000 & 20 $|$ 20& 2,020 $|$ 2,020& 4.8 m/pixel \\ 
					\hline
					16 & 2,000 $|$ 2,000 & 80 $|$ 80&2,080 $|$ 2,080&  2.4 m/pixel \\ 
					\hline
					17 & 2,000 $|$ 2,000 & 320 $|$ 320&2,320 $|$ 2,320& 1.2 m/pixel \\
					\hline
					18 & 2,000 $|$ 2,000& 1,280 $|$ 1,280&3,280 $|$ 3,280& 0.6 m/pixel  \\
					\hline
					Total & 8,000 $|$ 8,000 & 1,700 $|$ 1,700 &9,700 $|$ 9,700& {\bf All 18,700}  \\
					\hline
			\end{tabular}}
		\end{center}
		\vspace{3mm}
		
		\vspace{-3mm}
		
	\end{table}
	%%%%%%%%%%%%%%%%%%%%%%%%%%%%

	\subsection{Pipeline}
	%	\linwei{Our pipeline is designed to solve these tree challenges (, ) and generate accurate multi-level maps from RS images.}
	%	\linwei{rewrite this part}
	%	Our pipeline is designed to solve these three challenges, and generate accurate multi-level maps from RS images.
	Our pipeline is designed to tackle the large domain gap, the level-dependent content differences, and the main content consistency. 
	It can generate accurate multi-level maps from RS images.
	As shown in Figure~\ref{fig:overview}, the map element extractor extracts the main geographic element feature from the RS image, and then the feature is sent to the render generator. 
	The render generator takes the RS image, the main geographic element feature, and the level label as inputs to generate the preliminary map, which is coarse and needs to be refined.
	Then, the level classifier tries to classify the preliminary maps into their corresponding levels.
	This can make the results of the render generator satisfy the level-dependent content differences.
	%	Then, we use the level classifier to classify the map into its level, so that the generated maps are more in line with the corresponding levels.
	%	\linwei{?, rewrite this.}
	Besides, we use the render generator and map element extractor to generate the $(k-1)$-th level preliminary map.
	%	Finally, we send the $(k-1)$-th level preliminary map and the $k$-th level preliminary map to the multi-level fusion generator to generate the refined map of $k$-th level.
	Finally, the multi-level fusion generator takes the $(k-1)$-th level preliminary map and the $k$-th level preliminary map as inputs to generate the $k$-th level refined map.
	The refined map is the final output of our method.
	More details are provided in the following.
	
	%%%%%%%%%%%%%%%%%%%%%%%%%%%%%%%%%%%
	\begin{figure}[tb]
		\begin{center}
			\scalebox{0.40}{
				\begin{tabular}{cccc}
					\includegraphics[width=5cm, angle=0]{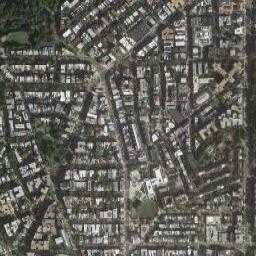}\hspace{-3mm}
					&\includegraphics[width=5cm, angle=0]{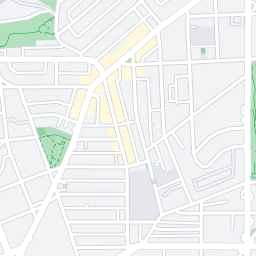}\hspace{-3mm}
					&\includegraphics[width=5cm, angle=0]{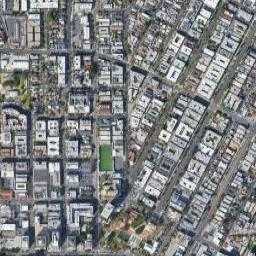}\hspace{-3mm}
					&\includegraphics[width=5cm, angle=0]{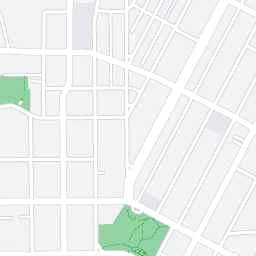}
					\\
					(a) Washington RS & (b) Washington Map & (v) Los Angeles RS & (d)Los Angeles Map
					\\
					\includegraphics[width=5cm, angle=0]{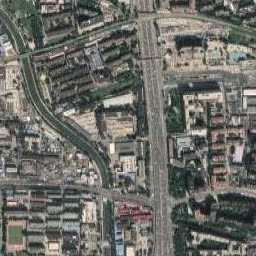}\hspace{-3mm}
					&\includegraphics[width=5cm, angle=0]{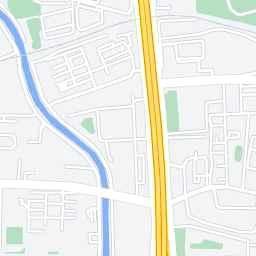}\hspace{-3mm}
					&\includegraphics[width=5cm, angle=0]{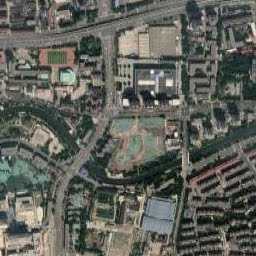}\hspace{-3mm}
					&\includegraphics[width=5cm, angle=0]{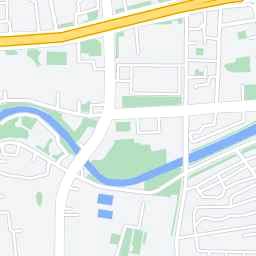}
					\\
					% (a) Aerial image & (b) 15-th level map & (c) 16-th level map & (d) 17-th level map & (e) 18-th level map
					(e) Beijing RS & (f) Beijing Map & (g) Tianjin RS & (h)Tianjin Map
					\\
					
			\end{tabular}}
		\end{center}
		\vspace{3mm}
		\caption{Examples of different cities in different countries.
			We can see that the styles of RS images and map images of different cities in the same country are similar.
		}
		\vspace{-3mm}
		\label{fig:dataset-feature}
	\end{figure}
	%%%%%%%%%%%%%%%%%%%%%%%%%%%%%%%%%%%
	
	%	\subsubsection{Level classifier.}
	\emph{1) Level classifier.}
	Multi-level maps have level-dependent content differences among different levels.
	%	If there are no additional constraint, the render generator is likely to confuse the map content at different levels and cannot well generate multi-level map.
	Thus, we propose a level classifier to constrain the render generator to generate a better multi-level map.
	The level classifier classifies the preliminary map generated by the render generator and forces the render generator to learn the level-dependent content differences.
	It takes the preliminary map as input, and the output of the level classifier is the predicted level label.
	The level classifier consists of 9 layers of convolution with the LeakyReLU activation function~\cite{leakyrelu}, and the number of channels output by the last layer is the number of layers.
	
	The level classifier can provide level constraints, and guide the generator to generate maps that satisfy the characteristics of their respective levels.
	The level classifier can well ensure the level-dependent content differences of the multi-level map.
	\emph{2) Map element extractor (ME extractor).}
	Maps at all levels have main geographic elements that are an important part of main content consistency, \emph{e.g.}, main roads, waters, and backgrounds.
	However, it is difficult for generators to guarantee that these elements are shown at all levels. 
	To make the generated images satisfy main content consistency, we design a map element extractor.
	The function of the extractor is to extract the main geographic element feature.
	Then, the main geographic element feature is sent into the generator to guide the generator to generate an accurate map.
	The map element extractor takes the RS image as input, and the output of the map element extractor is the element label which contains the main geographical elements. 
	%	Render generator takes the main geographical element feature before segmentation head as one of inputs.
	%	Because the main geographical element feature provides richer information than the element label.
	To better extract the feature, we adopt the latest Swin-Transformer\cite{swin_transformer} as the backbone.
	%	The characteristics of self-attention mechanism\cite{transformer} and block processing are very consistent with the block composition of the map.
	Then, we perform segmentation on the feature extractor by the backbone.
	Specifically, we place the pyramid pooling module (PPM)\cite{pspnet} after the bottom-up branch of the feature pyramid (FPN)\cite{fpn} and before the top-down branch to improve the ability and obtain global information~\cite{pspnet, upernet}.
	%	The feature extracted by the backbone is fed into the feature pyramid and the multi-level outputs of FPN are fused to obtain the fused feature.
	Finally, a convolutional layer as the segmentation head is used to fuse the feature and generate the final element label.
	In addition, to get the accurate feature of main geographical elements, we utilize a lightweight FCN\cite{fcn} head to process the feature of the backbone to get the auxiliary generated element label, which is used in an auxiliary loss function.
	%	There is a lightweight FCN\cite{fcn} head which is proposed to .
	
	The feature extracted by the map element extractor can provide the feature of the main geographical elements.
	It helps keep the main content consistency.
	%	By using map element extractor, the content inconsistency problem is partially alleviated. 
	%	\subsubsection{Render generator (RD generator)}
	
	\emph{3) Render generator (RD generator).}
	The render generator is the fundamental part of our method.
	The render generator is based on cGAN\cite{cgan}.
	The function of the render generator is to generate the preliminary map.
	The input of the generator includes the RS image, the level label, and the feature of the main geographic elements.
	The output of the generator is the preliminary map.
	%	Considering the high resolution of the map, we use a multi-scale generator to generate the map.
	The generator has two subnetworks, \emph{i.e.}, a local generator and a global generator.
	The global generator focuses on the whole image and the local generator focuses on the details of the image.
	The global generator takes the 2 downsampled RS image, the level label and the feature of the main geographic elements as input to generate the low-resolution preliminary map.
	%	The size of the input to the local generator is the original size, and the size of the input to the global generator is the quarter of original size.
	The local generator takes the original resolution RS image, the level label, and the feature of the main geographic elements as input and fuses the result from the global generator.
	
	The render generator is one of the components of the dual generator architecture, which is used to tackle the large domain gap.
	By using the render generator, we can get the preliminary map, which can be used to generate the refined map.
	
	%	\subsubsection{Multi-level fusion generator (MLF generator)}
	\emph{4) Multi-level fusion generator (MLF generator).}
	The render generator does not consider the relationship between different levels, therefore, it is easy to cause inconsistencies in the multi-level map.
	%	The location relationship between main geographic elements is the same at different levels, and it is useful to ensure main content consistency by fusing maps of different levels.
	In addition, to tackle the large domain gap, we propose to generate maps in a coarse-to-fine way.
	Thus, we propose a multi-level fusion generator to fuse preliminary maps of different levels to further generate the high-quality refined map.
	The multi-level fusion generator takes the $k$-th level preliminary map and the $(k-1)$-th level preliminary map as inputs and the output of the multi-level fusion generator is the $k$-th level refined map.
	The generator can be divided into two parts, the multi-level fusion head and the lightweight generator.
	The function of the multi-level fusion head is to fuse the multi-level preliminary maps to obtain the fusion features.
	To get effective fusion features, we first extract the features from the map using a convolutional layer, then interpolate the feature of the $k$-th map, and finally, add the features of the $k$-th map and the $(k-1)$-th map to obtain fusion features which fuse multi-level information.
	The lightweight generator is used to generate the refined map from fusion features.
	
	The render generator is used to tackle the large domain gap.
	The multi-level fusion generator can further keep the main content consistency.
	\begin{table}[tb]
		\begin{center}
			\caption{Quantitative results of different methods in MLMG-US dataset.
				``Avg.'' indicates the mean value of the results at each level.
			}
			\label{tab:mainresults1}
			\scalebox{0.94}{
				\begin{tabular}{c|c|cccc}
					\specialrule{0em}{1.5pt}{1.5pt}
					%\toprule[1.5pt]
					\hline
					Level & Method & FID$\downarrow$ & KMMD$\downarrow$ & WD$\downarrow$ &PSNR$\uparrow$ \\
					%Level & Method & FID$\downarrow$ & IS$\uparrow$ &PSNR$\uparrow$ & SSIM$\uparrow$ 
					%& FID$^{c}$$\downarrow$ & IS$^{c}$$\uparrow$ &PSNR$^{c}$$\uparrow$ & SSIM$^{c}$$\uparrow$  \\
					%\midrule
					\hline
					\multirow{10}{*}{15}
					& Pix2Pix \cite{pix2pix}       & 342.84 & 0.53236 & 16.267 & 20.726  \\ 
					%\cmidrule{2-7} 
					& Pix2PixHD \cite{pix2pixhd}  & 331.10 & 0.38806 & 14.358 & 20.908    \\ 
					%\cmidrule{2-7}
					& CycleGAN \cite{cycleGAN}   & 312.14 & 0.45603 & 14.692 & 20.725  \\
					%\cmidrule{2-7} 
					%& StarGANv2 \cite{2020stargan}  & - & - & - & - \\
					% \cmidrule{2-10} 
					
					& SPADE \cite{spade} & 459.11  & 0.79792  & 20.047 & 20.468  \\ 
					& SelectionGAN \cite{selectiongan} & 337.83 & 0.58850 & 16.475 & 20.617 \\ 
					& TSIT \cite{tsit} & 284.17  & 0.43861 & 13.753 & 20.540  \\ 
					& LPTN \cite{lptn} & 351.61 & 0.4380 & 17.489 & 21.327   \\ 
					%\cmidrule{2-7}
					& SMAPGAN \cite{smapgan}  & 336.35 & 0.54771 & 16.338 & \bf{22.506}  \\ 
					& CreativeGAN \cite{fuying}  & 267.37 & 0.29931 & 12.453 & 21.428 \\ 
					%\cmidrule{2-7}
					
					& Ours  & \bf{195.64} & \bf{0.23759} & \bf{11.014} & 21.532\\ 
					%\midrule
					\hline
					\multirow{10}{*}{16}
					& Pix2Pix \cite{pix2pix}       & 256.58 & 0.42622 & 14.729 & 22.517  \\ 
					%\cmidrule{2-7} 
					& Pix2PixHD \cite{pix2pixhd}  & 206.16 & 0.28886 & 12.901 & 22.785    \\ 
					%\cmidrule{2-7}
					& CycleGAN \cite{cycleGAN}   & 237.79 & 0.36792 & 13.067 & 22.545  \\
					%\cmidrule{2-7} 
					%& StarGANv2 \cite{2020stargan}  & - & - & - & - \\
					% \cmidrule{2-10} 
					
					%\cmidrule{2-7}
					& SPADE \cite{spade} & 351.68 & 0.66034 & 17.057 & 22.865  \\ 
					& SelectionGAN \cite{selectiongan} & 272.04 & 0.45795 & 14.653 & 22.702  \\ 
					& TSIT \cite{tsit} & 219.99 & 0.36471 & 13.048 & 22.543  \\ 
					& LPTN \cite{lptn} & 323.64 & 0.57608 & 16.683 & 23.454  \\ 
					& SMAPGAN \cite{smapgan}  & 292.50 & 0.51446 & 15.198 & \bf{24.819}  \\ 
					& CreativeGAN \cite{fuying}  & 193.56 & 0.23249 & 11.674 & 22.947 \\ 
					%\cmidrule{2-7}
					
					& Ours  & \bf{154.18} & \bf{0.19104} & \bf{10.838} & 23.488 \\ 
					%\midrule
					\hline
					\multirow{10}{*}{17}
					& Pix2Pix \cite{pix2pix}       & 171.39 & 0.25765 & 12.025 & 23.878 \\ 
					%\cmidrule{2-7} 
					& Pix2PixHD \cite{pix2pixhd}  & 134.30 & 0.20902 & 11.092 & 23.682    \\ 
					%\cmidrule{2-7}
					& CycleGAN \cite{cycleGAN}   & 167.12 & 0.34208 & 12.496 & 23.076  \\
					%\cmidrule{2-7} 
					%& StarGANv2 \cite{2020stargan}  & - & - & - & - \\
					% \cmidrule{2-10} 
					
					%\cmidrule{2-7}
					& SPADE \cite{spade} & 295.67 & 0.54238 & 14.779 & 24.000  \\ 
					& SelectionGAN \cite{selectiongan}  & 239.45 & 0.39211 & 13.530 & 23.914  \\ 
					& TSIT \cite{tsit} & 137.50 & 0.30070 & 11.945 & 23.264  \\ 
					& LPTN \cite{lptn} & 253.00 & 0.45528 & 14.431 & 24.198  \\ 
					& SMAPGAN \cite{smapgan}  & 286.87 & 0.54847 & 15.712 & \bf{25.340}  \\ 
					& CreativeGAN \cite{fuying}  & 129.51 & 0.17238 & 10.710 & 23.640 \\ 
					%\cmidrule{2-7}
					
					& Ours  & \bf{107.95} & \bf{0.14169} & \bf{9.813} & 24.514 \\ 
					%\midrule
					\hline
					\multirow{10}{*}{18}
					& Pix2Pix \cite{pix2pix}       & 138.45 & 0.28072 & 11.693 & 25.519  \\ 
					%\cmidrule{2-7} 
					& Pix2PixHD \cite{pix2pixhd}  & 110.35 & 0.25507 & 11.017 & 24.801    \\ 
					%\cmidrule{2-7}
					& CycleGAN \cite{cycleGAN}   & 138.92 & 0.36987 & 12.519 & 23.715  \\
					%\cmidrule{2-7} 
					%& StarGANv2 \cite{2020stargan}  & - & - & - & - \\
					% \cmidrule{2-10} 
					
					%\cmidrule{2-7}
					& SPADE \cite{spade} & 224.64 & 0.51832 & 13.771 & 25.330  \\ 
					& SelectionGAN \cite{selectiongan}  & 194.97 & 0.41975 & 13.236 & 25.442 \\ 
					& TSIT \cite{tsit} & 123.45 & 0.35038 & 12.035 & 24.167 \\ 
					& LPTN \cite{lptn} & 182.36 & 0.43861 & 13.672 & 24.599  \\ 
					& SMAPGAN \cite{smapgan}  & 246.88 & 0.55472 & 14.524 & \bf{27.005}  \\ 
					& CreativeGAN \cite{fuying}  & 100.54 & 0.22727 & 10.719 & 24.799 \\ 
					%\cmidrule{2-7}
					
					& Ours  & \bf{78.44} & \bf{0.17341} & \bf{9.503} & 25.970 \\ 
					%\midrule
					\hline
					\multirow{10}{*}{Avg.}
					& Pix2Pix \cite{pix2pix}        & 227.31 & 0.37424 & 13.679 & 23.160  \\ 
					%\cmidrule{2-7} 
					& Pix2PixHD \cite{pix2pixhd}  & 195.48 & 0.28525 & 12.342 & 23.044   \\ 
					%\cmidrule{2-7}
					& CycleGAN \cite{cycleGAN}   & 213.99 & 0.38398 & 13.193 & 22.515 \\
					%\cmidrule{2-7} 
					%& StarGANv2 \cite{2020stargan}  & - & - & - & - \\
					% \cmidrule{2-10} 
					
					%\cmidrule{2-7}
					& SPADE \cite{spade}  & 332.78 & 0.62974 & 16.413 & 23.166  \\ 
					& SelectionGAN \cite{selectiongan} & 261.07 & 0.46457 & 14.474 & 23.169  \\ 
					& TSIT \cite{tsit} & 191.28 & 0.36360 & 12.695 & 22.628  \\ 
					& LPTN \cite{lptn} & 277.65 & 0.52357 & 15.569 & 23.394  \\ 
					& SMAPGAN \cite{smapgan}  & 290.65 & 0.54134 & 15.443 & \bf{24.918} \\ 
					& CreativeGAN \cite{fuying}  & 172.74 & 0.23286 & 11.389 & 23.204 \\ 
					%\cmidrule{2-7}
					
					& Ours  & \bf{134.05} & \bf{0.18593} & \bf{10.292} & 23.876 \\ 
					%\bottomrule[1.5pt]
					\hline
			\end{tabular}}
		\end{center}
		\vspace{-0mm}
		
		\vspace{-0mm}
		
	\end{table}
	%%%%%%%%%%%%%%%%%%%%%%%%%%%%
	
	%%%%%%%%%%%%%%%%%%%%%%%%%%%%
	\begin{table}[tb]
		\begin{center}
			\caption{Quantitative results of different methods in MLMG-CN dataset.
				``Avg.'' indicates the mean value of the results at each level.
			}
			\label{tab:mainresults2}
			\scalebox{0.94}{
				\begin{tabular}{c|c|cccc}
					\specialrule{0em}{1.5pt}{1.5pt}
					%\toprule[1.5pt]
					
					\hline
					Level & Method & FID$\downarrow$ & KMMD$\downarrow$ & WD$\downarrow$ &PSNR$\uparrow$ \\
					%Level & Method & FID$\downarrow$ & IS$\uparrow$ &PSNR$\uparrow$ & SSIM$\uparrow$ 
					%& FID$^{c}$$\downarrow$ & IS$^{c}$$\uparrow$ &PSNR$^{c}$$\uparrow$ & SSIM$^{c}$$\uparrow$  \\
					%\midrule
					\hline
					\multirow{10}{*}{15}
					& Pix2Pix \cite{pix2pix}       & 332.01 & 0.58042 & 16.077 & 24.540 \\ 
					%\cmidrule{2-7} 
					& Pix2PixHD \cite{pix2pixhd}  & 264.73 & 0.49512 & 14.251 & 23.948   \\ 
					%\cmidrule{2-7}
					& CycleGAN \cite{cycleGAN}   & 243.28 & 0.51064 & 14.741 & 23.718  \\
					%\cmidrule{2-7} 
					%& StarGANv2 \cite{2020stargan}  & - & - & - & - \\
					% \cmidrule{2-10} 
					
					%\cmidrule{2-7}
					& SPADE \cite{spade} & 367.41 & 0.69403 & 17.401 & 23.663  \\ 
					& SelectionGAN \cite{selectiongan}  & 323.33 & 0.56767 & 14.679 & 23.883  \\ 
					& TSIT \cite{tsit} & 254.89 & 0.51055 & 14.388 & 23.272  \\ 
					& LPTN \cite{lptn} & 320.06 & 0.58184 & 15.330 & 23.683  \\ 
					& SMAPGAN \cite{smapgan}  & 414.42 & 0.70441 & 17.143 & \bf{25.766}  \\ 
					& CreativeGAN \cite{fuying}  & 225.38 & 0.40546 & 0.40546 & 24.403 \\ 
					%\cmidrule{2-7}
					
					& Ours  & \bf{189.01} & \bf{0.34095} & \bf{11.414} & 24.385 \\ 
					
					%\midrule
					\hline
					\multirow{10}{*}{16}
					& Pix2Pix \cite{pix2pix}       & 331.97 & 0.53578 & 14.521 & 27.426  \\ 
					%\cmidrule{2-7} 
					& Pix2PixHD \cite{pix2pixhd}  & 193.22 & 0.34912 & 12.300 & 25.669    \\ 
					%\cmidrule{2-7}
					& CycleGAN \cite{cycleGAN}   & 164.28 & 0.30605 & 11.972 & 25.114  \\
					%\cmidrule{2-7} 
					%& StarGANv2 \cite{2020stargan}  & - & - & - & - \\
					% \cmidrule{2-10} 
					
					& SPADE \cite{spade} & 317.71 & 0.62258 & 15.110 & 26.604  \\ 
					& SelectionGAN \cite{selectiongan}  & 272.06 & 0.44437 & 12.598 & 26.150  \\ 
					& TSIT \cite{tsit} & 193.88 & 0.39535 & 12.190 & 25.418  \\ 
					& LPTN \cite{lptn} & 292.19 & 0.57657 & 14.640 & 25.409  \\ 
					%\cmidrule{2-7}
					& SMAPGAN \cite{smapgan}  & 376.17 & 0.65042 & 15.743 & \bf{28.269}  \\ 
					& CreativeGAN \cite{fuying}  & 157.25 & 0.26949 & 11.062 & 25.894 \\ 
					%\cmidrule{2-7}
					% & SMAPGAN \cite{2020smapgan}  & 181.5 & \bf{0.0470} & \bf{0.2358} & 2.774 & \bf{27.88}  \\
					
					& Ours  & \bf{141.47} & \bf{0.25077} & \bf{10.805} & 25.332 \\ 
					
					%\midrule
					\hline
					\multirow{10}{*}{17}
					& Pix2Pix \cite{pix2pix}       & 210.13 & 0.34034 & 11.514 & 26.604  \\ 
					%\cmidrule{2-7} 
					& Pix2PixHD \cite{pix2pixhd}  & 169.32 & 0.35069 & 12.297 & 25.315    \\ 
					%\cmidrule{2-7}
					& CycleGAN \cite{cycleGAN}   & 114.20 & 0.27646 & 10.590 & 24.812  \\
					%\cmidrule{2-7} 
					%& StarGANv2 \cite{2020stargan}  & - & - & - & - \\
					% \cmidrule{2-10} 
					
					%\cmidrule{2-7}
					& SPADE \cite{spade} & 305.92 & 0.65596 & 15.141 & 26.363  \\ 
					& SelectionGAN \cite{selectiongan}  & 250.43 & 0.43441 & 12.480 & 25.581  \\ 
					& TSIT \cite{tsit} & 173.37 & 0.47257 & 12.962 & 25.183  \\ 
					& LPTN \cite{lptn} & 233.89 & 0.56163 & 14.378 & 24.921  \\ 
					% & Ours  & 120.7 & 0.0876 & 0.2863 & 2.453 & 25.14 \\ 
					& SMAPGAN \cite{smapgan}  & 331.03 & 0.68852 & 15.800 & \bf{27.545}  \\ 
					& CreativeGAN \cite{fuying}  & 123.77 & 0.25430 & 10.641 & 25.472 \\ 
					%\cmidrule{2-7}
					
					& Ours  & \bf 105.27  & \bf 0.19193 & \bf 9.892 & 25.361 \\
					% & Ours(Only LAMG)  & 42.9 & 0.0075 & 0.0869 & 2.650 & 25.14 \\ 
					
					%\midrule
					\hline
					\multirow{10}{*}{18}
					& Pix2Pix \cite{pix2pix}       & 120.55 & 0.27553 & 10.093 & 27.054  \\ 
					%\cmidrule{2-7} 
					& Pix2PixHD \cite{pix2pixhd}  & 125.63 & 0.32556 & 11.593 & 26.255    \\\ 
					%\cmidrule{2-7}
					& CycleGAN \cite{cycleGAN}   & 90.25 & 0.28707 & 10.442 & 25.756  \\
					%\cmidrule{2-7} 
					%& StarGANv2 \cite{2020stargan}  & - & - & - & - \\
					% \cmidrule{2-10} 
					
					%\cmidrule{2-7}
					& SPADE \cite{spade} & 226.82 & 0.58484 & 13.959 & 27.163  \\ 
					& SelectionGAN \cite{selectiongan}  & 194.92 & 0.45119 & 12.667 & 26.636  \\ 
					& TSIT \cite{tsit} & 134.08 & 0.43336 & 12.313 & 25.729  \\ 
					& LPTN \cite{lptn} & 181.25 & 0.53740 & 14.328 & 24.626  \\ 
					& SMAPGAN \cite{smapgan}  & 267.91 & 0.69492 & 15.331 & \bf 28.674   \\ 
					& CreativeGAN \cite{fuying}  & 90.98 & 0.24425 & 10.218 & 26.965 \\ 
					%\cmidrule{2-7}
					
					& Ours  & \bf 67.43  & \bf 0.19328 & \bf 9.549 & 26.556 \\ 
					
					%\midrule
					\hline
					\multirow{10}{*}{Avg.}
					& Pix2Pix \cite{pix2pix}       & 248.66 & 0.43302 & 13.051 & 26.406  \\ 
					%\cmidrule{2-7} 
					& Pix2PixHD \cite{pix2pixhd}  & 188.22 & 0.38012 & 12.610 & 25.297    \\ 
					%\cmidrule{2-7}
					& CycleGAN \cite{cycleGAN}   & 153.00 & 0.34506 & 11.936 & 24.850  \\
					%\cmidrule{2-7} 
					%& StarGANv2 \cite{2020stargan}  & - & - & - & - \\
					% \cmidrule{2-10} 
					
					%\cmidrule{2-7}
					& SPADE \cite{spade} & 304.46 & 0.63935 & 15.403 & 25.948  \\ 
					& SelectionGAN \cite{selectiongan}  & 260.18 & 0.47441 & 13.106 & 25.563  \\ 
					& TSIT \cite{tsit} & 189.05 & 0.45296 & 12.963 & 24.901  \\ 
					& LPTN \cite{lptn} & 256.85 & 0.56436 & 14.669 & 24.660  \\ 
					& SMAPGAN \cite{smapgan}  & 347.38 & 0.68457 & 16.004 & \bf 27.564  \\ 
					& CreativeGAN \cite{fuying}  & 149.34 & 0.29337 & 11.152 & 25.683 \\ 
					%\cmidrule{2-7}
					% & SMAPGAN \cite{2020smapgan}  & 255.1 & 0.1399 & 0.4446 & 2.384 & \bf{27.32}  \\ 
					
					& Ours  & \bf 125.80 & \bf 0.24423 & \bf 10.415 & 25.409 \\ 
					%\bottomrule[1.5pt]
					\hline
			\end{tabular}}
		\end{center}
		\vspace{-0mm}
		
		\vspace{-0mm}
		
	\end{table}
	%%%%%%%%%%%%%%%%%%%%%%%%%%%%
	
	\subsection{Loss Function}
	In this subsection, we introduce the loss functions used by each component.
	%	\subsubsection{Level classifier}
	\emph{1) Level classifier.}
	%	We use the cross-entropy loss\cite{cross-entropy} as the loss function of level classifier.
	The level classifier is used in the classification task, and the cross-entropy loss\cite{cross-entropy} is widely used in the fields of classification and semantic segmentation\cite{stargan,deeplabv3+,pspnet}. 
	Thus, we use the cross-entropy loss as the loss function of the level classifier, in line with the functionality of the level classifier.
	The cross-entropy loss can be expressed as
	\begin{equation}
		\label{Loss4}
		\begin{aligned}
			\mathcal{L}_{cls}=\frac{1}{N}\sum_k\sum^M_{c=1}y_{kc}log\left(p_{kc}\right),
		\end{aligned}
	\end{equation}
	where $N$ is the number of samples, $M$ is the number of levels, $y$ is the real distribution, and $p$ is the predicted distribution. 
	%	\subsubsection{ME extractor}
	
	\emph{2) ME extractor.}
	The ME extractor essentially performs a pixel-wise semantic segmentation task.
	%	ME extractor is based on semantic segmentation.
	Thus, we use the cross-entropy loss\cite{cross-entropy} as the loss function of the ME extractor. 
	The function of ME extractor can be expressed as
	\begin{equation}
		\label{Loss4}
		\begin{aligned}
			\mathcal{L}_{extr}=\lambda_{dec}\mathcal{L}_{dec}+\lambda_{aux}\mathcal{L}_{aux},
		\end{aligned}
	\end{equation}
	where $\mathcal{L}_{dec}$ penalizes the distance between the final output and the actual label.
	$\mathcal{L}_{aux}$ penalizes the distance between the output of the FCN head\cite{fcn} and the actual label. We set $\lambda_{dec}=1$ and $\lambda_{aux}=0.4$ to make the results more accurate.
	
	%	\subsubsection{RD generator}
	\emph{3) RD generator.}
	For better RS based map generation, we adopt content loss $\mathcal{L}_{con}$, adversarial loss $\mathcal{L}_{adv}$, perceptual loss $\mathcal{L}_{per}$ and feature-matching loss $\mathcal{L}_{fm}$.
	In general, the formula of the loss function of the RD generator can be expressed as
	\begin{equation}
		\label{Loss4}
		\begin{aligned}
			\mathcal{L}_{gan}&=\lambda_{con}\mathcal{L}_{con}+\lambda_{adv}\mathcal{L}_{adv}+\lambda_{per}\mathcal{L}_{per}+\lambda_{fm}\mathcal{L}_{fm},
		\end{aligned}
	\end{equation}
	where we let $\lambda_{adv}=1$ and $\lambda_{con}=\lambda_{per}=\lambda_{fm}=10$ for loss balancing.
	
	The content loss\cite{pix2pix} $\mathcal{L}_{con}$ is used to calculate the pixel gap between the generated image and the real image, which facilitates the generation of more accurate images. 
	We use mean absolute error as the content loss.
	The loss function is
	\begin{equation}
		\label{Loss4}
		\begin{aligned}
			\mathcal{L}_{con}=\frac{1}{N}\sum_{i=1}^N\left|G_{RD}(I_r)-I_m\right|,
		\end{aligned}
	\end{equation}	
	where $N$ is the number of pixels of the image, $I_m$ is ground truth, $I_r$ is the RS image, and $G_{RD}$ is the RD generator.
	
	The adversarial loss\cite{gan} $\mathcal{L}_{adv}$ makes the details of the image more realistic.
	The loss function is
	\begin{equation}
		\label{Loss3}
		\begin{aligned}
			\mathcal{L}_{adv}&=\mathbb{E}_{I_r,I_m}\left[logD\left(I_r,I_m\right)\right]
			\\&+\mathbb{E}_{I_r}\left[log\left(1-D\left(I_r,G_{RD}(I_r)\right)\right)\right],
		\end{aligned}
	\end{equation}	
	where $I_r$ is the RS image, $I_m$ is the ground truth, and $D$ is the discriminator.

	The perceptual loss\cite{per_loss} $\mathcal{L}_{per}$ can improve the overall visual quality of the generated map.
	The loss function is
	\begin{equation}
		\label{Loss4}
		\begin{aligned}
			\mathcal{L}_{per}&=\sum^n_{i=1}\frac{1}{N_i}\left\|F^{\left(i\right)}\left(I_m\right)-F^{\left(i\right)}\left(G_{RD}(I_r)\right)\right\|_1,
		\end{aligned}
	\end{equation}
	where $F$ is the feature extraction network, $i$ denotes the $i$-th layer of the feature map from $F$, and $n$ is the number of feature map layers. We use VGG16 as the feature extraction network.
	
	The features-matching loss\cite{pix2pixhd} $\mathcal{L}_{fm}$ is useful to stabilize the training. It penalizes the difference between the real image and generated image extracted from the discriminator.
	The loss function is
	\begin{equation}
		\label{Loss4}
		\begin{aligned}
			\mathcal{L}_{fm}&=\sum^n_{i=1}\frac{1}{N_i}\left\|D^{\left(i\right)}\left(I_r,I_m\right)-D^{\left(i\right)}\left(I_r,G_{RD}(I_r)\right)\right\|_1,
		\end{aligned}
	\end{equation}
	where $n$ is the number of discriminator layers.

	%	\subsubsection{MLF generator}
	\emph{4) MLF generator.}
	The function of the MLF generator and RD generator is both to generate the map.
	Thus, we use the same loss function for the MLF generator.
	The loss function $\mathcal{L}_{ref}$ of the MLF generator is similar to the RD generator.
	It can be expressed as
	\begin{equation}
		\label{Loss4}
		\begin{aligned}
			\mathcal{L}_{ref}&=\lambda_{con}\mathcal{L}_{con}+\lambda_{adv}\mathcal{L}_{adv}+\lambda_{per}\mathcal{L}_{per}+\lambda_{fm}\mathcal{L}_{fm},
		\end{aligned}
	\end{equation}
	where we let $\lambda_{adv}=1$ and $\lambda_{con}=\lambda_{per}=\lambda_{fm}=10$ for loss balancing.
	
	In general, the loss function of the entire model can be expressed as
	
	\begin{equation}
		\label{Loss2}
		\begin{aligned}
			\mathcal{L}&=\lambda_{gan}\mathcal{L}_{gan}+\lambda_{cls}\mathcal{L}_{cls}\\&+\lambda_{extr}\mathcal{L}_{extr}+\lambda_{ref}\mathcal{L}_{ref},
		\end{aligned}
	\end{equation}
	where we set $\lambda_{con}=\lambda_{cls}=\lambda_{extr}=1$ and $\lambda_{ref}=4$ for loss balancing.
	
	\section{Our MLMG Dataset}
	RS based multi-level map generation task requires paired multi-level data.
	However, due to the pyramid structure of paired multi-level data, the amount of data at each level decreases exponentially with the decrease of level number.
	It is the inherent level data imbalance problem in the multi-level map.
	%	Too little training data can easily lead to the degradation of result at this level.
	The reason for the degradation of results at this level is the little training data.
	Thus, the RS based multi-level map generation dataset should provide the level balanced data for training.
	The level balanced data is used to avoid the degradation of the result at the level where the number of samples is little.
	Besides, the RS based multi-level map generation dataset should also provide multi-level maps of the same area for evaluation.
	%	The multi-level map generation dataset need to have data diversity and data balance.
	%	The multi-level map generation dataset need paired multi-level data.
	%	It should provide the level balanced data for training and the multi-level maps at the same area for evaluation.
	%	The level balanced data is used to avoid the degradation of the result at the level where the number of samples is little.
	%	The multi-level maps at the same area are used to evaluated the result of the map generation methods.
	%	Without the level balanced data, the results are terrible at these levels, which have little data for training.
	%	Without the multi-level maps at the same area, there is no way to evaluate the result for multi-level map.
	%	The multi-level map generation task need a high quality multi-level dataset which has data diversity, and data balance. 
	However, the existing public map datasets cannot satisfy these requirements of the RS based multi-level map generation dataset.
	Thus, we collect and produce a large RS based multi-level map generation dataset, called MLMG.
	The RS image and map of the MLMG dataset are collected from Google Maps, and we perform Kmeans\cite{Kmeans} processing on the map to produce the element label.
	
	MLMG is respectively collected from the United States and China. 
	The RS image and map are very different in the United States and China.
	As shown in Figure~\ref{fig:dataset}, the roads in China tend to be wide and distribute in low density. 
	There is no obvious parallel-perpendicular relationship between roads.
	%	As shown in Figure~\ref{fig:dataset}, the road style in China favors wide, small densities, and no obvious parallel-perpendicular relationship between roads. \linwei{favors wide? small densities? TOO MUCH CHIGLISH. The roads in China tend to be wide and distribute in low density.}
	The roads in the United States tend to be straight and distribute in high density. 
	The ground is neatly divided into neighborhoods to form a block.
	The RS based multi-level map generation dataset collected from the United States cities is called MLMG-US.
	The RS based multi-level map generation dataset collected from the Chinese cities data is called MLMG-CN.
	
	We can collect multi-level maps directly from an area in Google Maps for evaluation, but we cannot use them directly for training because of their inherent level data imbalance problem.
	%	Collecting multi-level maps for evaluation is easy, but collecting level balanced data for training is difficult because the inherent level data inbalance problem.
	%	When there are four levels, the number of maps at the highest level is 64 times the number of maps at the lowest level.
	The map number at the $(k-1)$-th level is one-fourth of the map number at the $k$-th level, one-sixteenth of the number of the map at the $(k+1)$-th level, and so on.
	%	\linwei{rethink your explaination. e.g., resolution at k = 2 * resolution at k-1.}
	The unbalanced number of the map in the levels leads to the poor quality of the generated multi-level map, especially for the map at the $(k-1)$-th.
	%	This \linwei{The data imbalance?} leads to poor quality of $(k-1)$-th map generation. 
	%	In these data, maps where the areas shown in the lower-level can be obtained by stitching together the higher-level maps.
	Fortunately, we find that the architectural styles and map styles of different major cities in the same country are similar, as shown in Figure~\ref{fig:dataset-feature}.
	We can see that buildings in Washington and Los Angeles are dense but orderly, and roads divide the ground into neat blocks.
	The roads in Beijing and Tianjin are relatively wide and the buildings are not dense.
	Thus, we can collect samples from major cities in the same country to supplement each level sample to the same number.
	For MLMG-US, we first collect a set of paired multi-level data from Washington at 15-18 levels. 
	Then, we collect corresponding high-quality RS images and map images from Los Angeles, San Francisco, New York, and Washington, for supplementing the 15-18 level data to equal.
	Similarly, for MLMG-CN, we first collect a set of multi-level data from Beijing with 15-18 level pairs. The rest are supplemented from Tianjin, Shanghai, Guangdong, and Beijing cities.
	The details of our MLMG dataset are shown in Table~\ref{tab:MLM}.

	%%%%%%%%%%%%%%%%%%%%%%%%%%%%%%%%%%%
	\begin{figure*}[tb!]
		\begin{center}
			\scalebox{0.86}{
				\begin{tabular}{cccccccc}
					\begin{sideways}\qquad 15-th\ level\end{sideways}
					\includegraphics[width=3.01cm, angle=0]{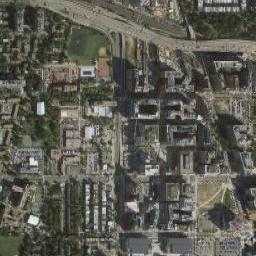}\hspace{-3mm}
					&\includegraphics[width=3.01cm, angle=0]{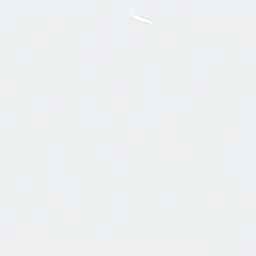}\hspace{-3mm}
					&\includegraphics[width=3.01cm, angle=0]{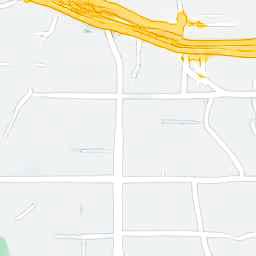}\hspace{-3mm}
					&\includegraphics[width=3.01cm, angle=0]{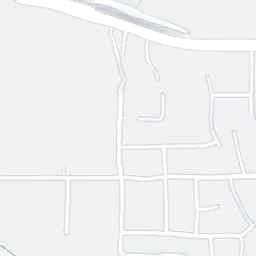}\hspace{-3mm}
					&\includegraphics[width=3.01cm, angle=0]{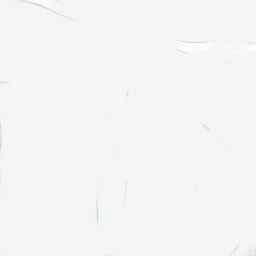}\hspace{-3mm}
					&\includegraphics[width=3.01cm, angle=0]{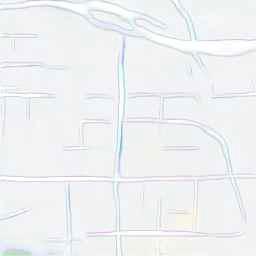}\hspace{-3mm}\quad
					\begin{sideways}\qquad $256\times 256$\end{sideways}
					\\
					\begin{sideways}\qquad 16-th\ level\end{sideways}
					\includegraphics[width=3.01cm, angle=0]{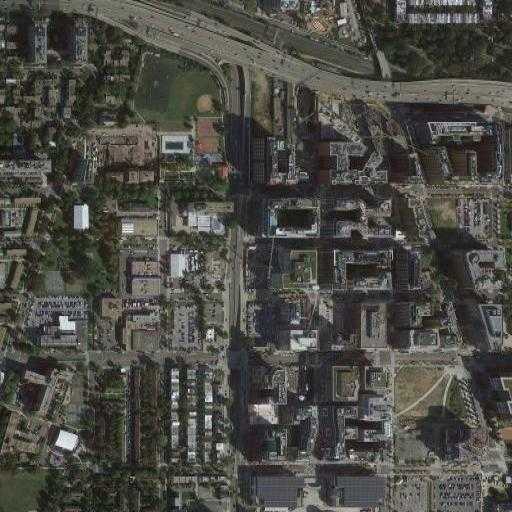}\hspace{-3mm}
					&\includegraphics[width=3.01cm, angle=0]{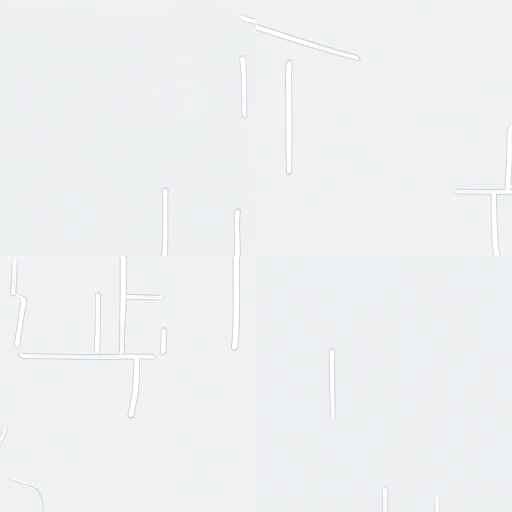}\hspace{-3mm}
					&\includegraphics[width=3.01cm, angle=0]{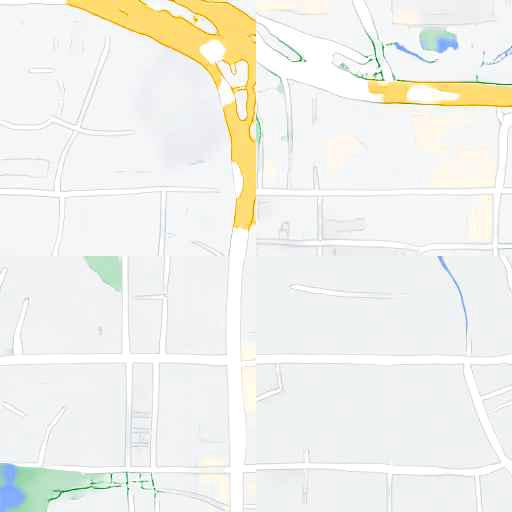}\hspace{-3mm}
					&\includegraphics[width=3.01cm, angle=0]{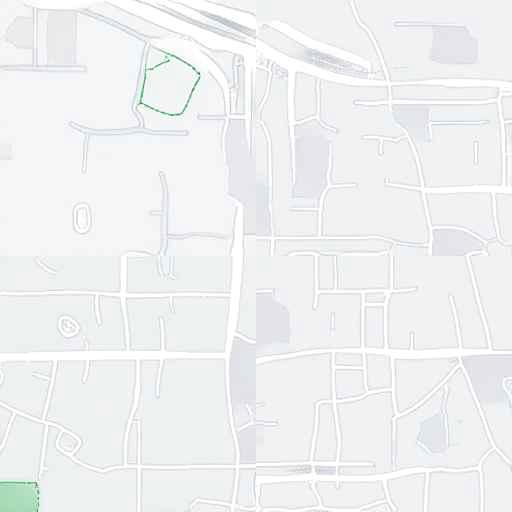}\hspace{-3mm}
					&\includegraphics[width=3.01cm, angle=0]{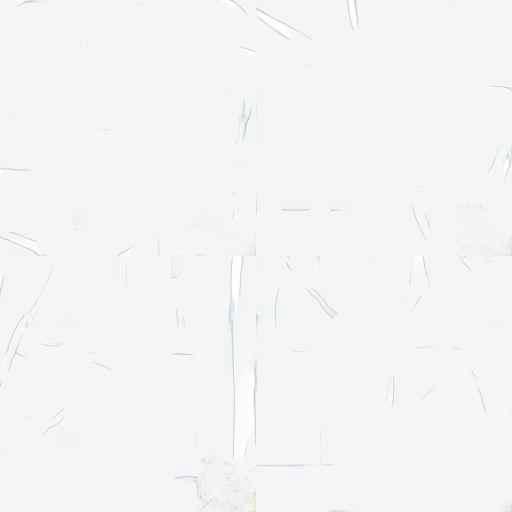}\hspace{-3mm}
					&\includegraphics[width=3.01cm, angle=0]{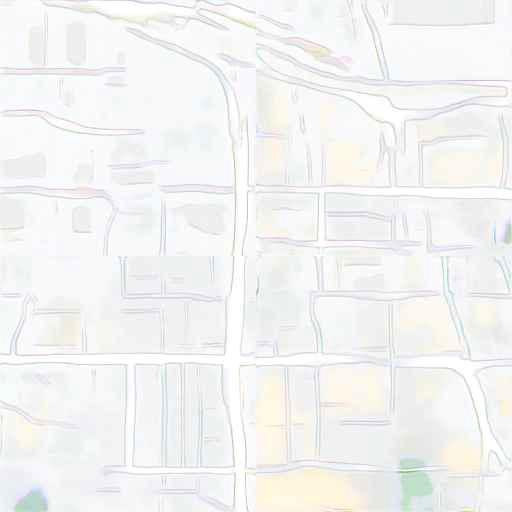}\hspace{-3mm}\quad
					\begin{sideways}\qquad $512\times 512$\end{sideways}
					\\
					\begin{sideways}\qquad 17-th\ level\end{sideways}
					\includegraphics[width=3.01cm, angle=0]{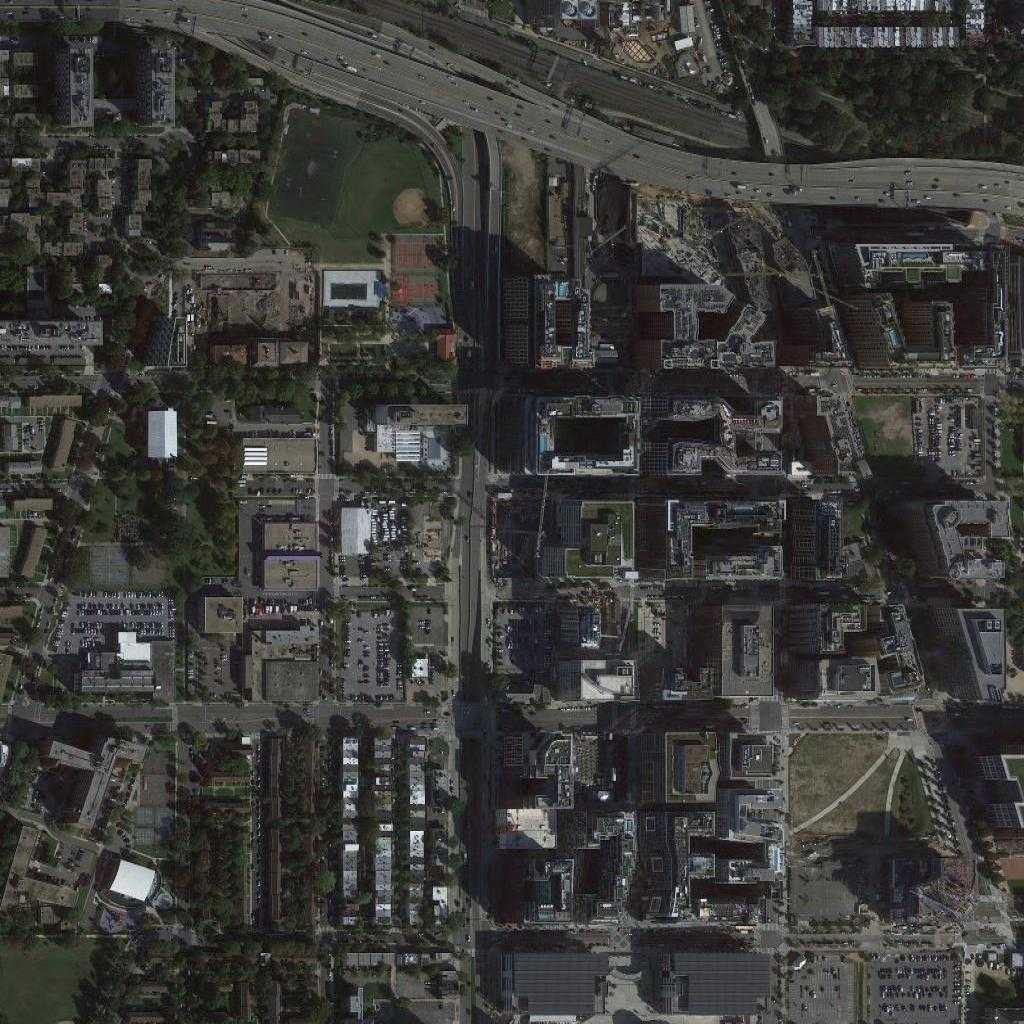}\hspace{-3mm}
					&\includegraphics[width=3.01cm, angle=0]{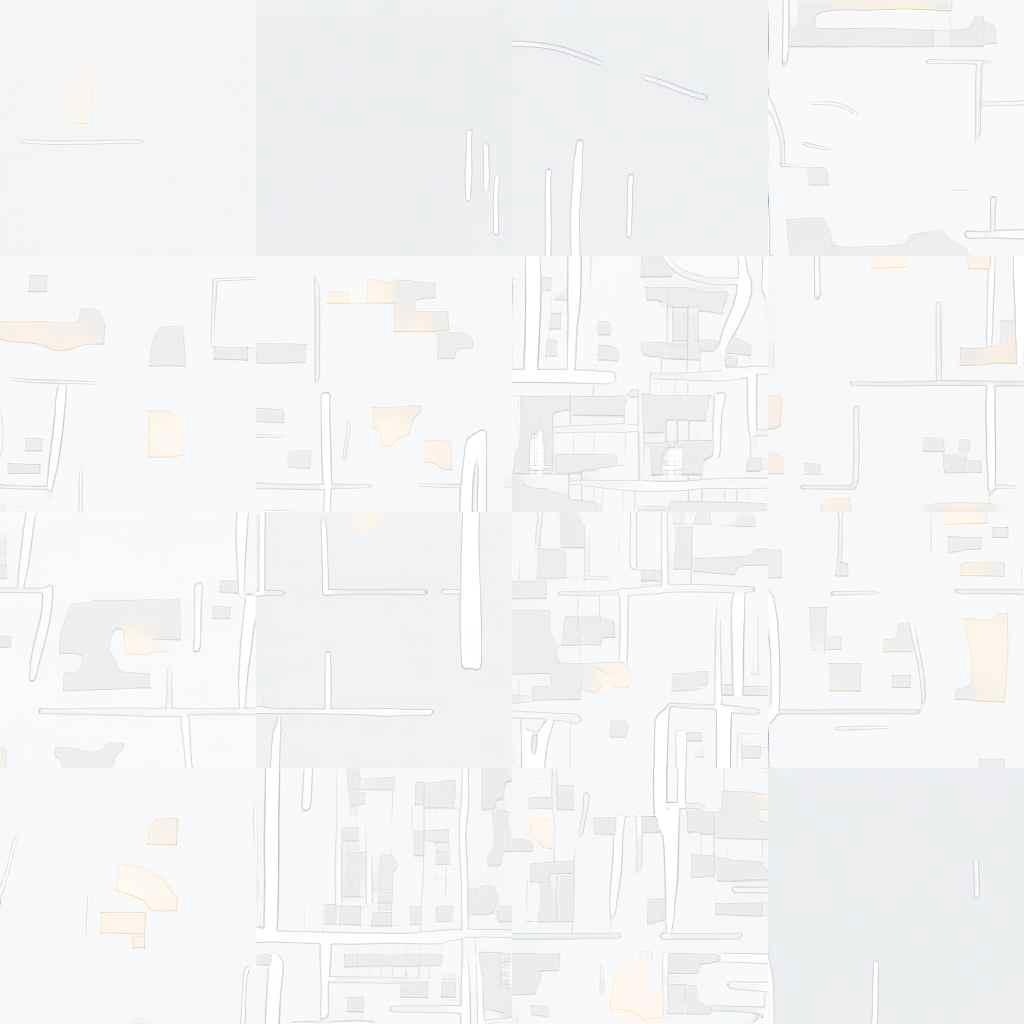}\hspace{-3mm}
					&\includegraphics[width=3.01cm, angle=0]{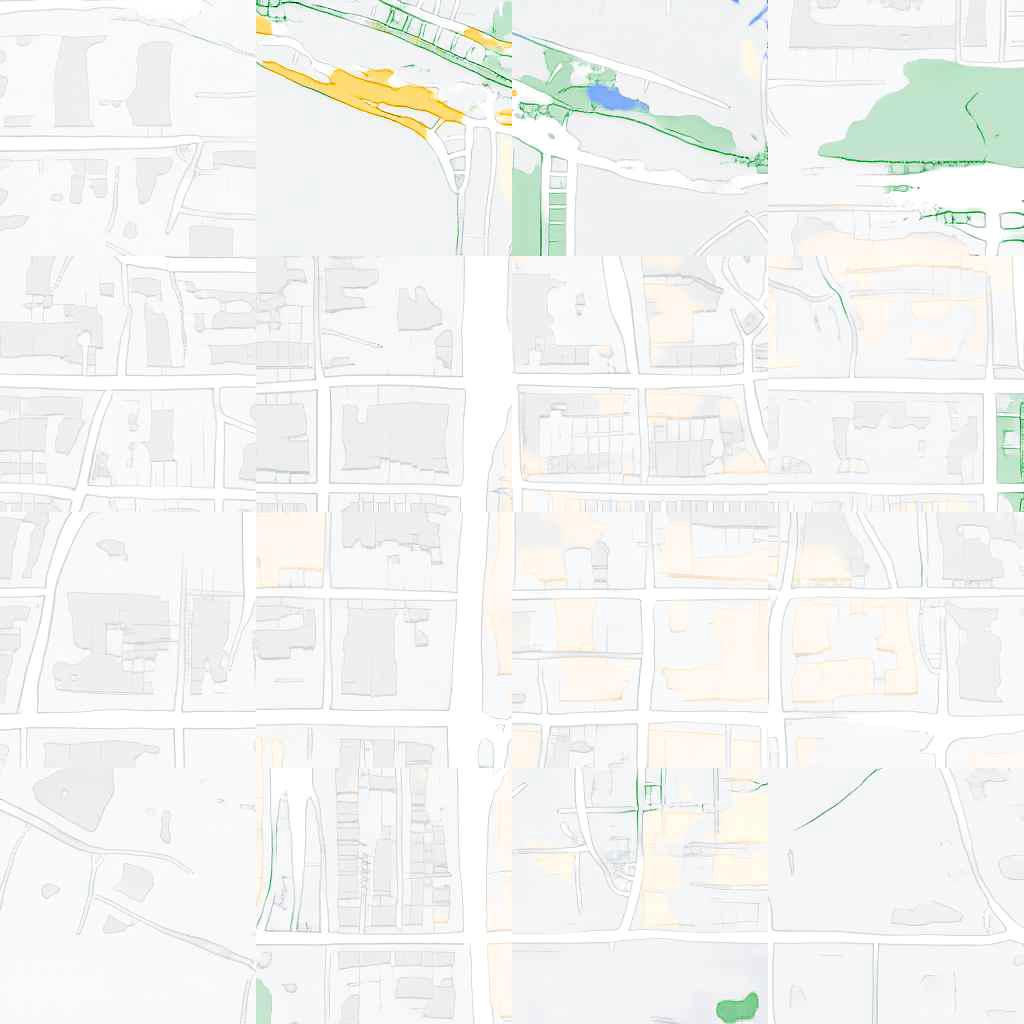}\hspace{-3mm}
					&\includegraphics[width=3.01cm, angle=0]{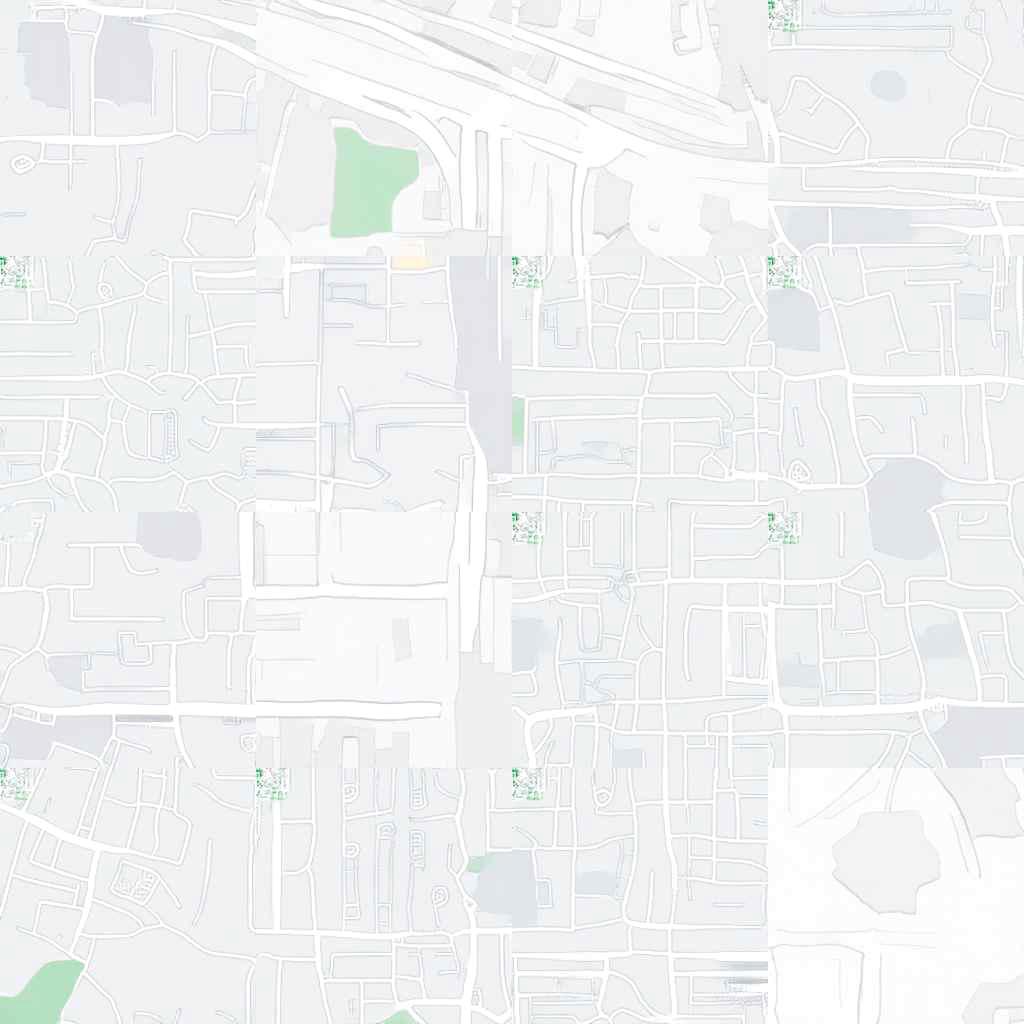}\hspace{-3mm}
					&\includegraphics[width=3.01cm, angle=0]{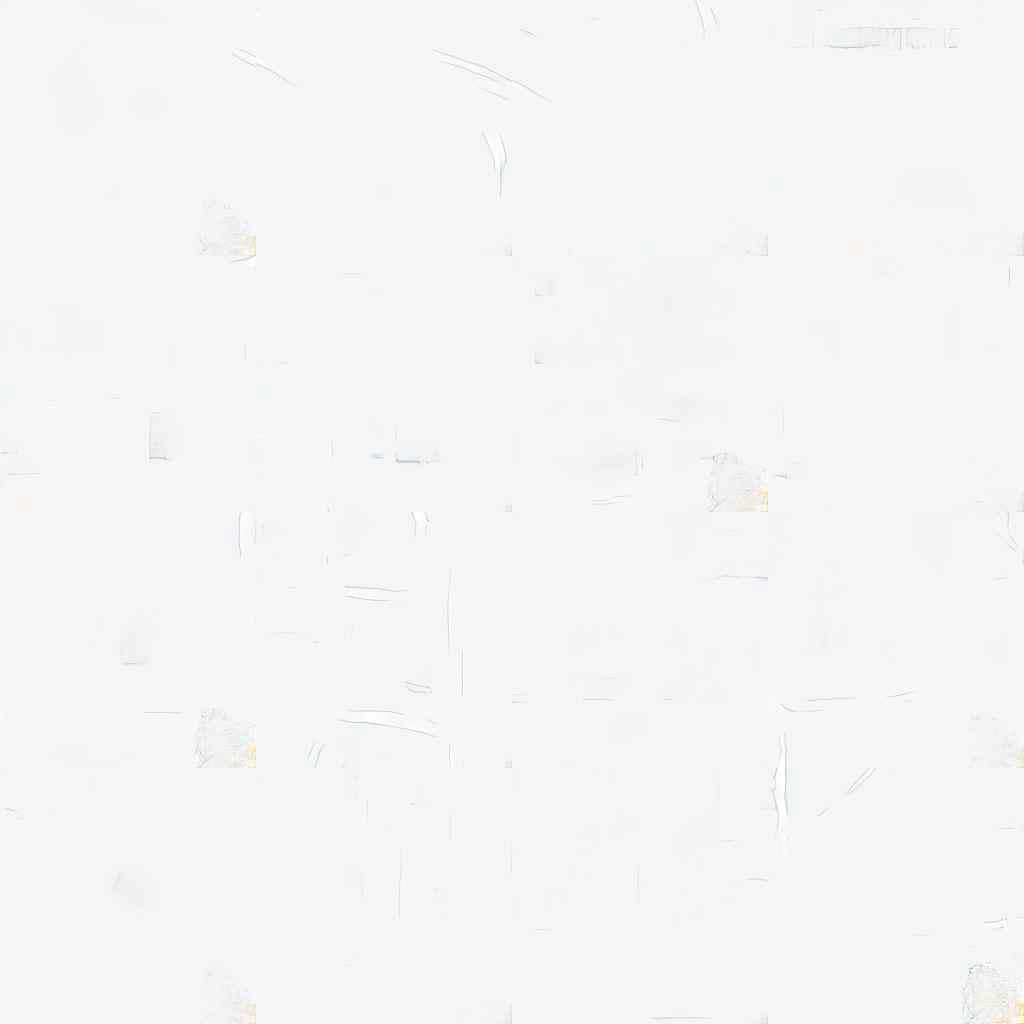}\hspace{-3mm}
					&\includegraphics[width=3.01cm, angle=0]{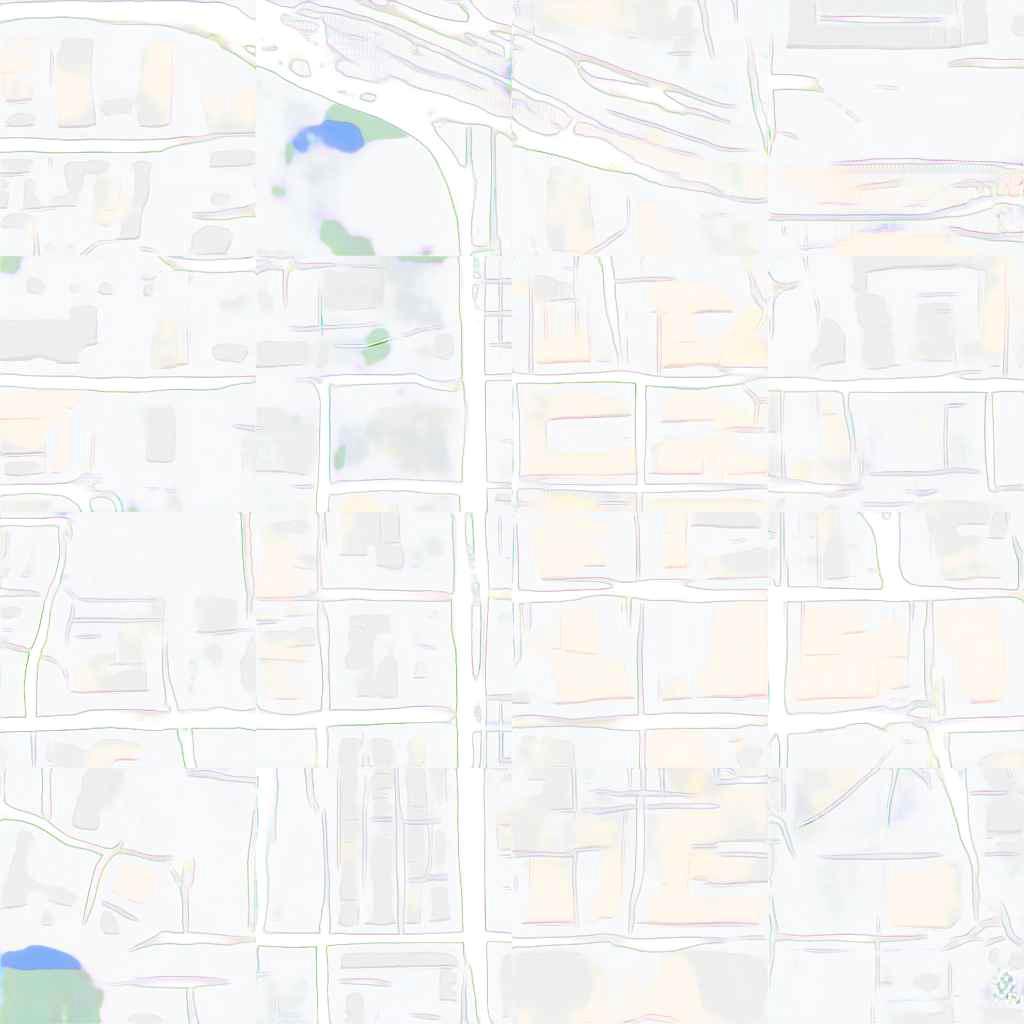}\hspace{-3mm}\quad
					\begin{sideways}\qquad $1024\times 1024$\end{sideways}
					\\
					
					\begin{sideways}\qquad 18-th\ level\end{sideways}
					\includegraphics[width=3.01cm, angle=0]{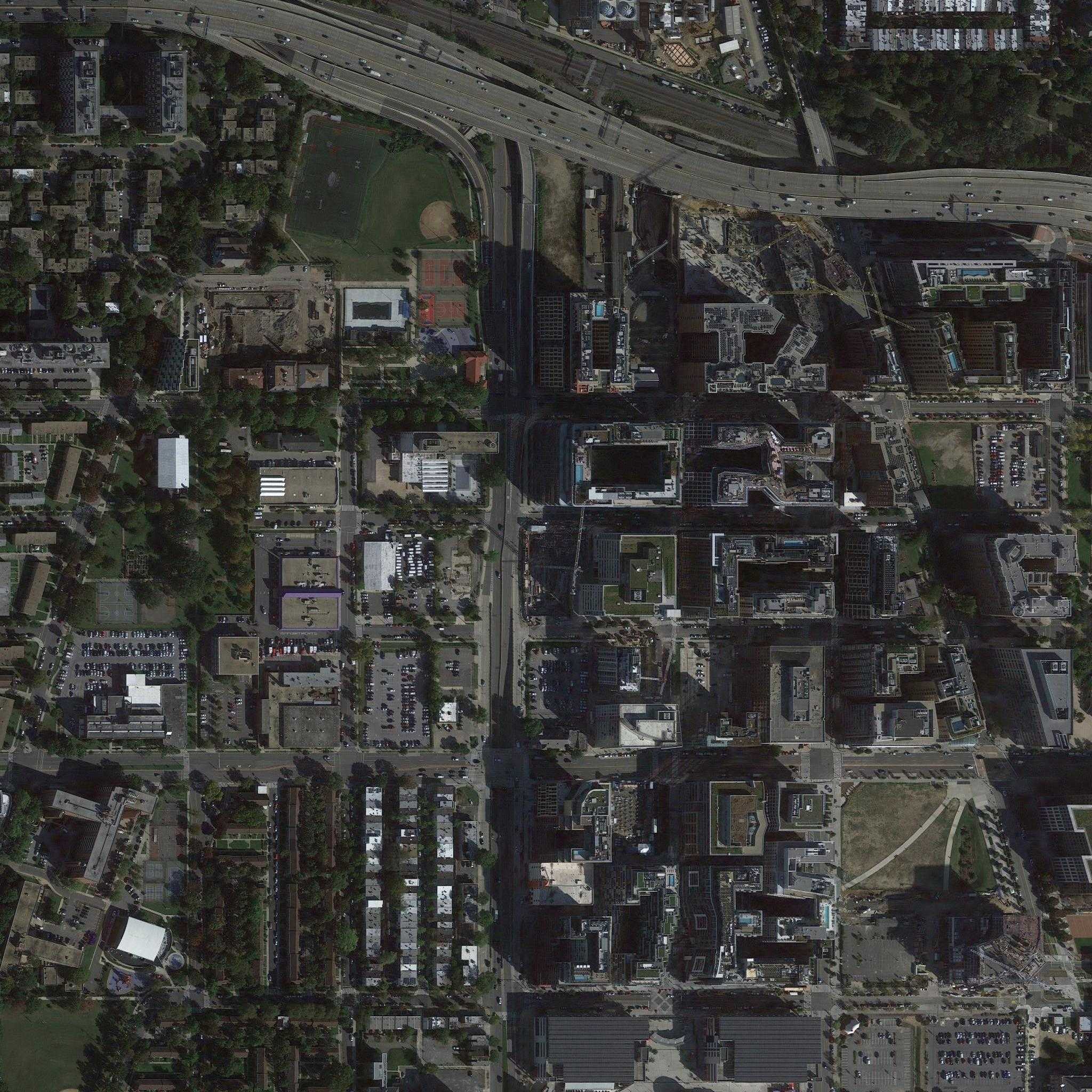}\hspace{-3mm}
					&\includegraphics[width=3.01cm, angle=0]{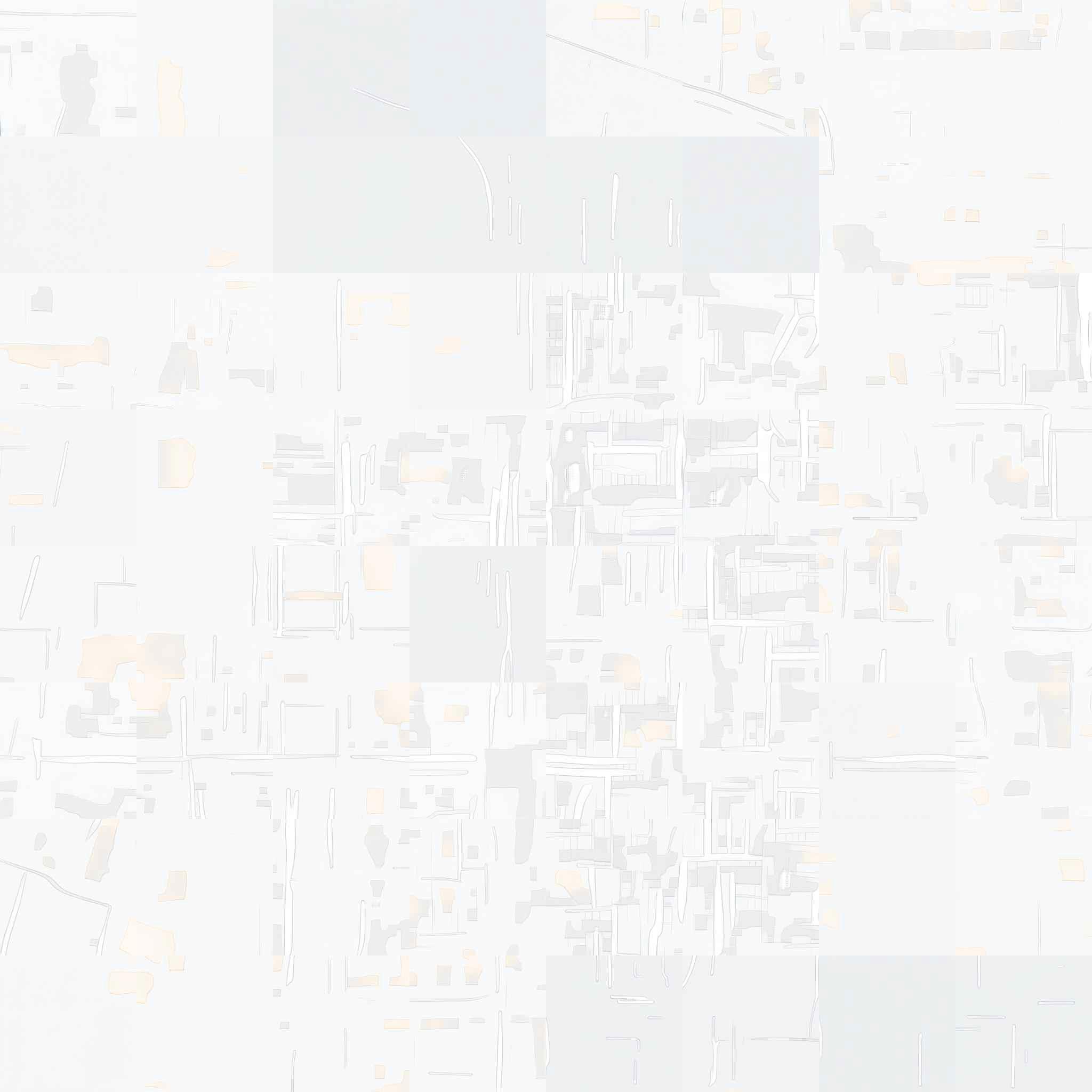}\hspace{-3mm}
					&\includegraphics[width=3.01cm, angle=0]{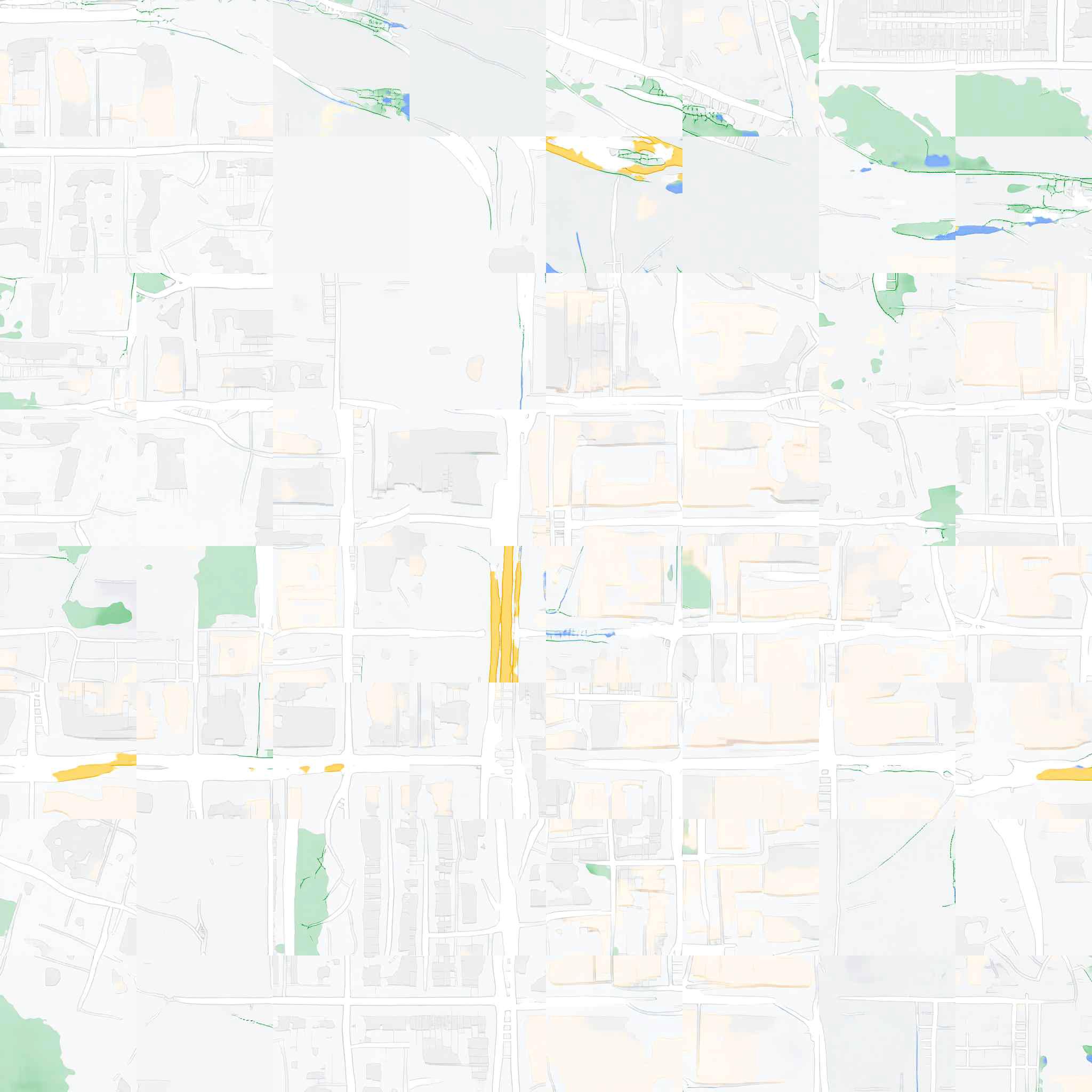}\hspace{-3mm}
					&\includegraphics[width=3.01cm, angle=0]{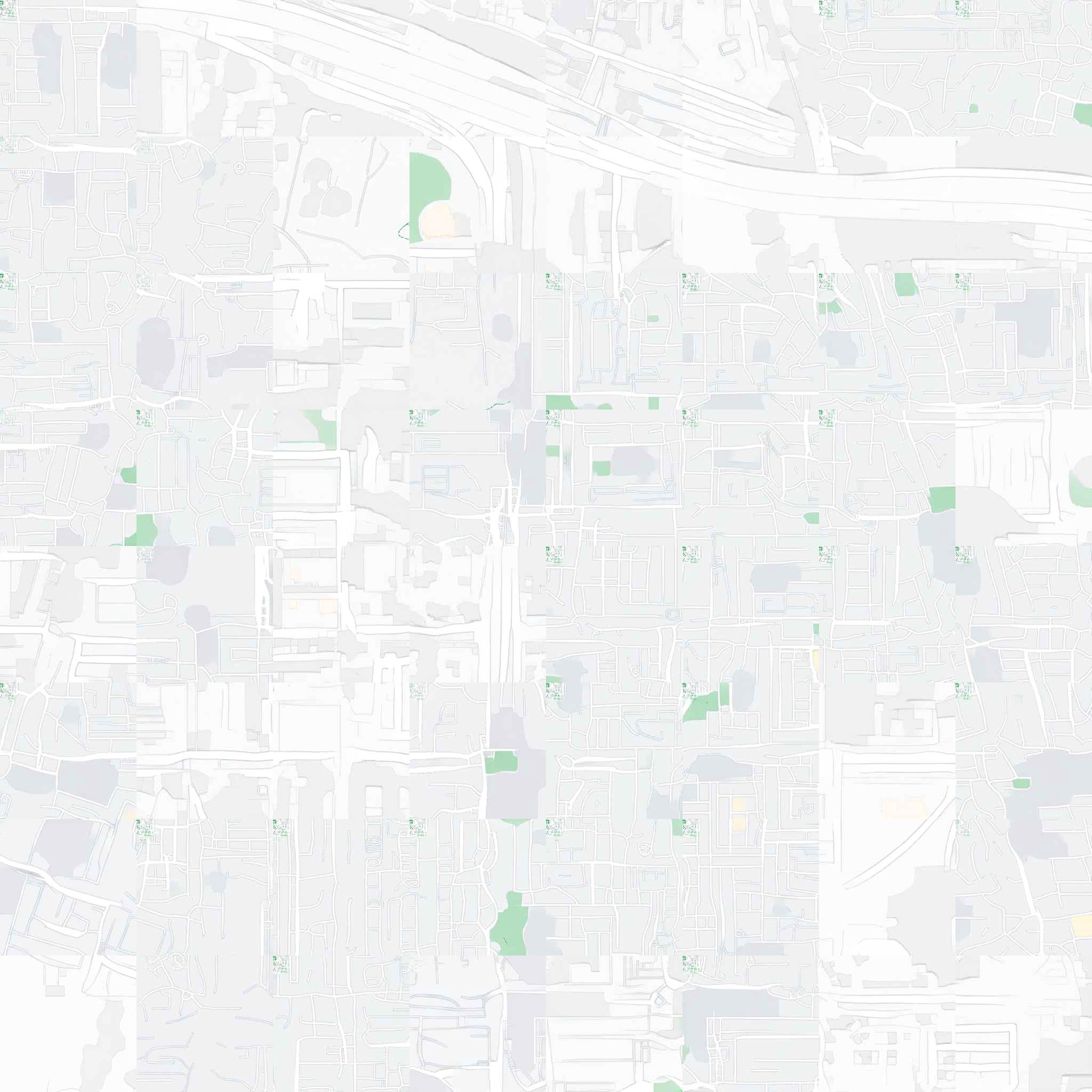}\hspace{-3mm}
					&\includegraphics[width=3.01cm, angle=0]{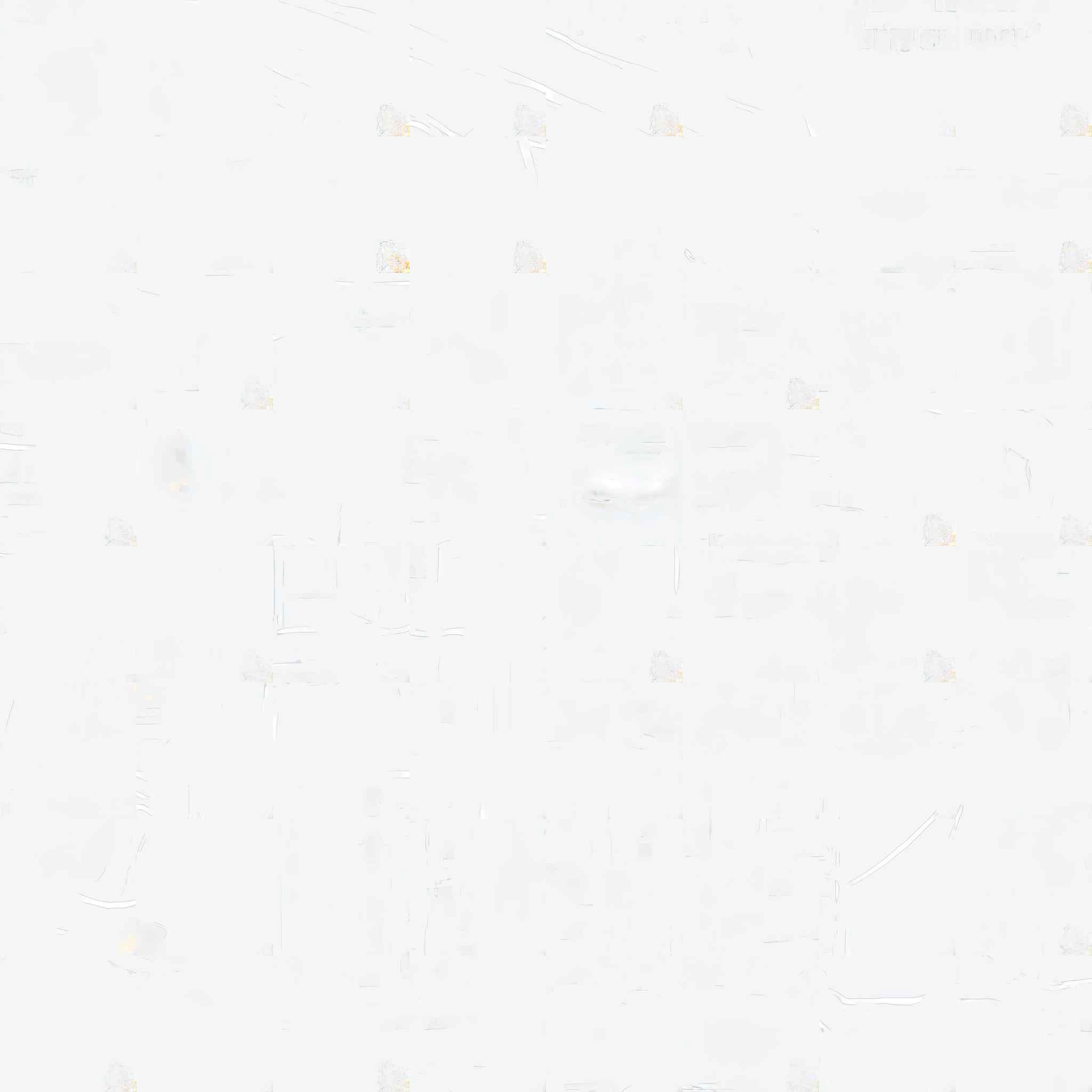}\hspace{-3mm}
					&\includegraphics[width=3.01cm, angle=0]{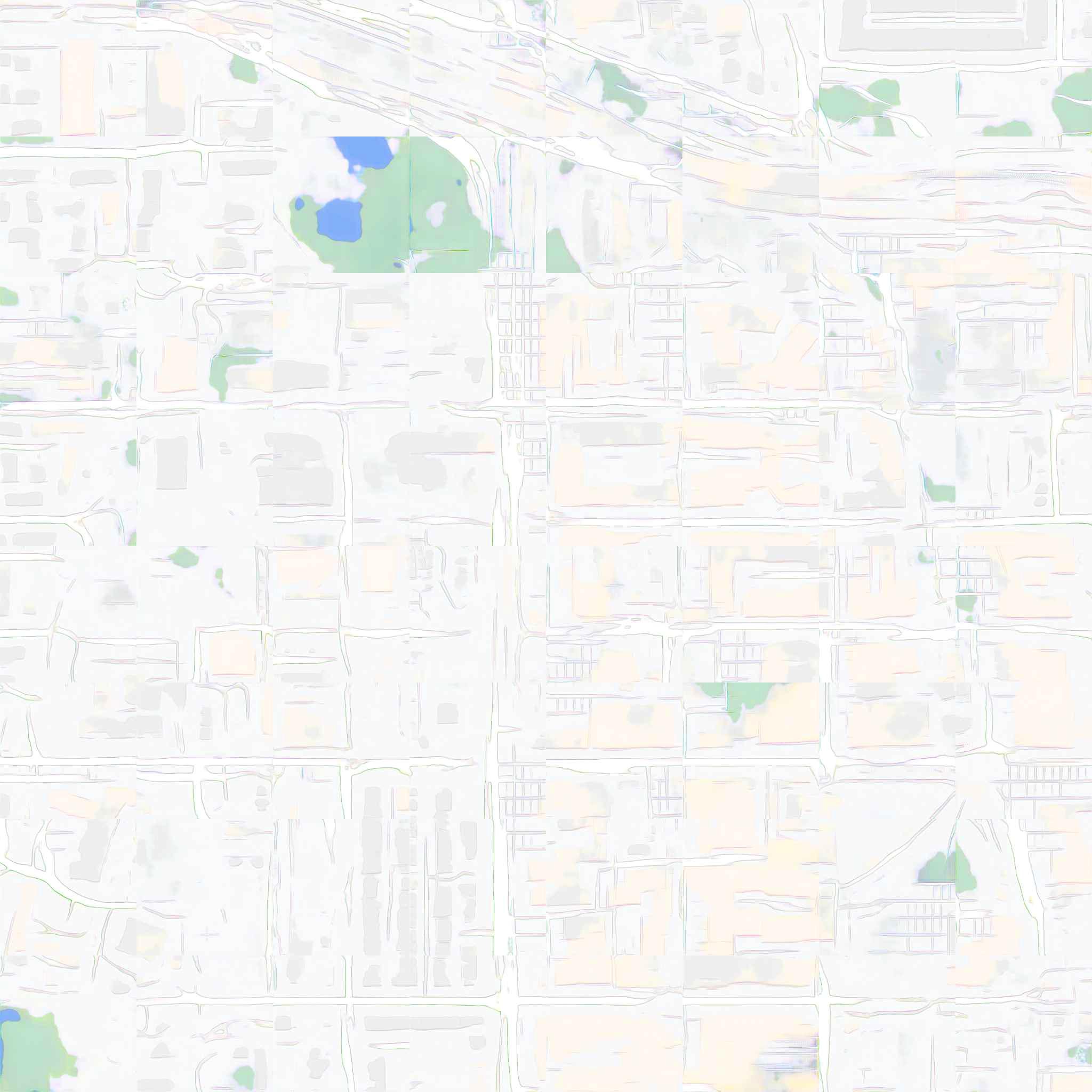}\hspace{-3mm}\quad
					\begin{sideways}\qquad $2048\times 2048$\end{sideways}
					\\
					%\fbox{\rule{0pt}{2in} \rule{.9\linewidth}{0pt}}
					(a) RS image & (b) Pix2Pix \cite{pix2pix}  & (c) Pix2PixHD \cite{pix2pixhd}
					& (d) CycleGAN \cite{cycleGAN} & (e) SPADE \cite{spade} 
					& (f) SelectionGAN \cite{selectiongan}\\
					\begin{sideways}\qquad 15-th\ level\end{sideways}
					\includegraphics[width=3.01cm, angle=0]{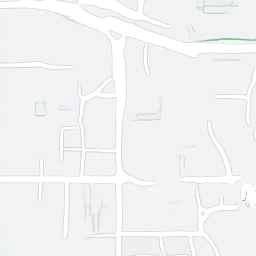}\hspace{-3mm}
					&\includegraphics[width=3.01cm, angle=0]{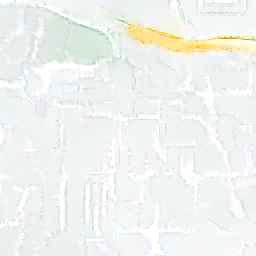}\hspace{-3mm}
					&\includegraphics[width=3.01cm, angle=0]{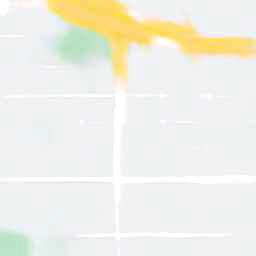}\hspace{-3mm}
					&\includegraphics[width=3.01cm, angle=0]{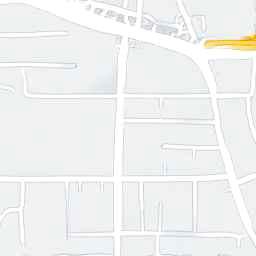}\hspace{-3mm}
					&\includegraphics[width=3.01cm, angle=0]{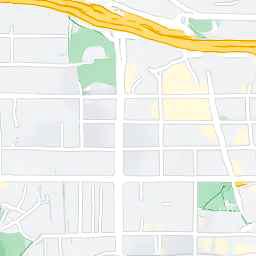}\hspace{-3mm}
					&\includegraphics[width=3.01cm, angle=0]{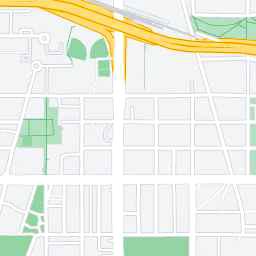}\hspace{-3mm}\quad
					\begin{sideways}\qquad $256\times 256$\end{sideways}
					\\
					\begin{sideways}\qquad 16-th\ level\end{sideways}
					\includegraphics[width=3.01cm, angle=0]{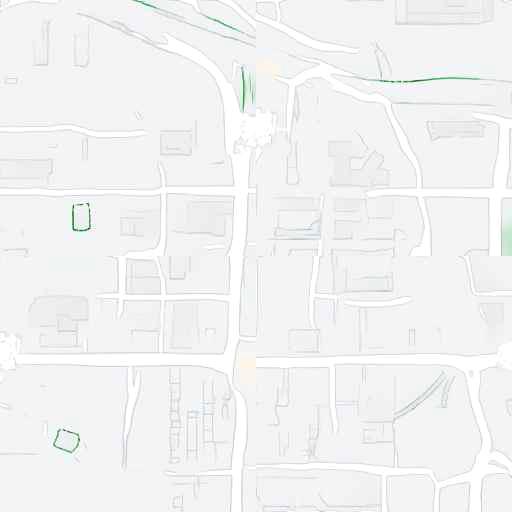}\hspace{-3mm}
					&\includegraphics[width=3.01cm, angle=0]{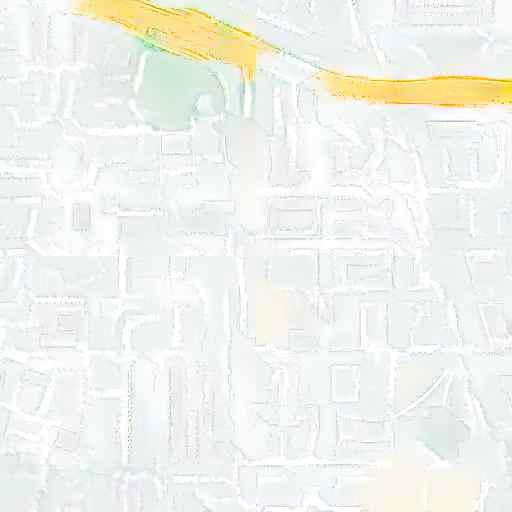}\hspace{-3mm}
					&\includegraphics[width=3.01cm, angle=0]{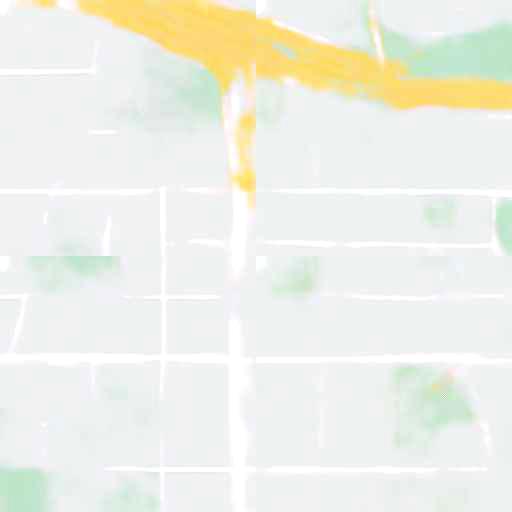}\hspace{-3mm}
					&\includegraphics[width=3.01cm, angle=0]{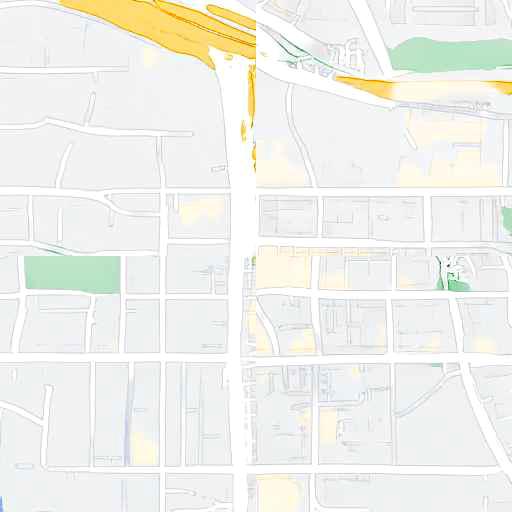}\hspace{-3mm}
					&\includegraphics[width=3.01cm, angle=0]{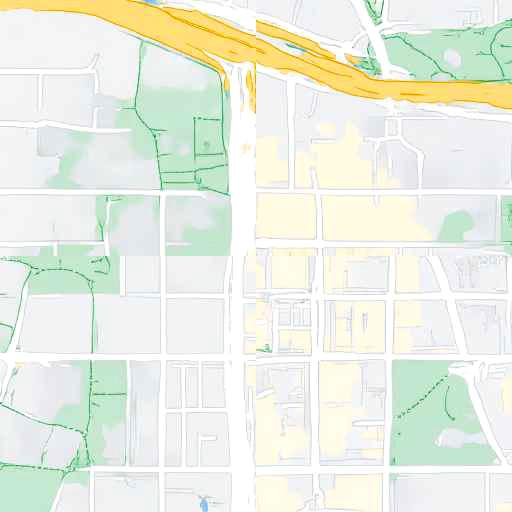}\hspace{-3mm}
					&\includegraphics[width=3.01cm, angle=0]{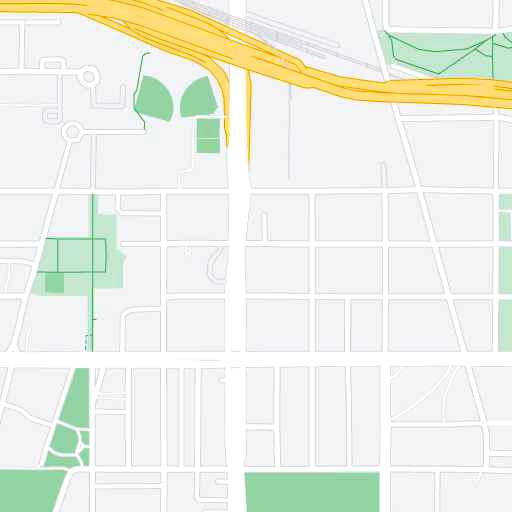}\hspace{-3mm}\quad
					\begin{sideways}\qquad $512\times 512$\end{sideways}
					\\
					\begin{sideways}\qquad 17-th\ level\end{sideways}
					\includegraphics[width=3.01cm, angle=0]{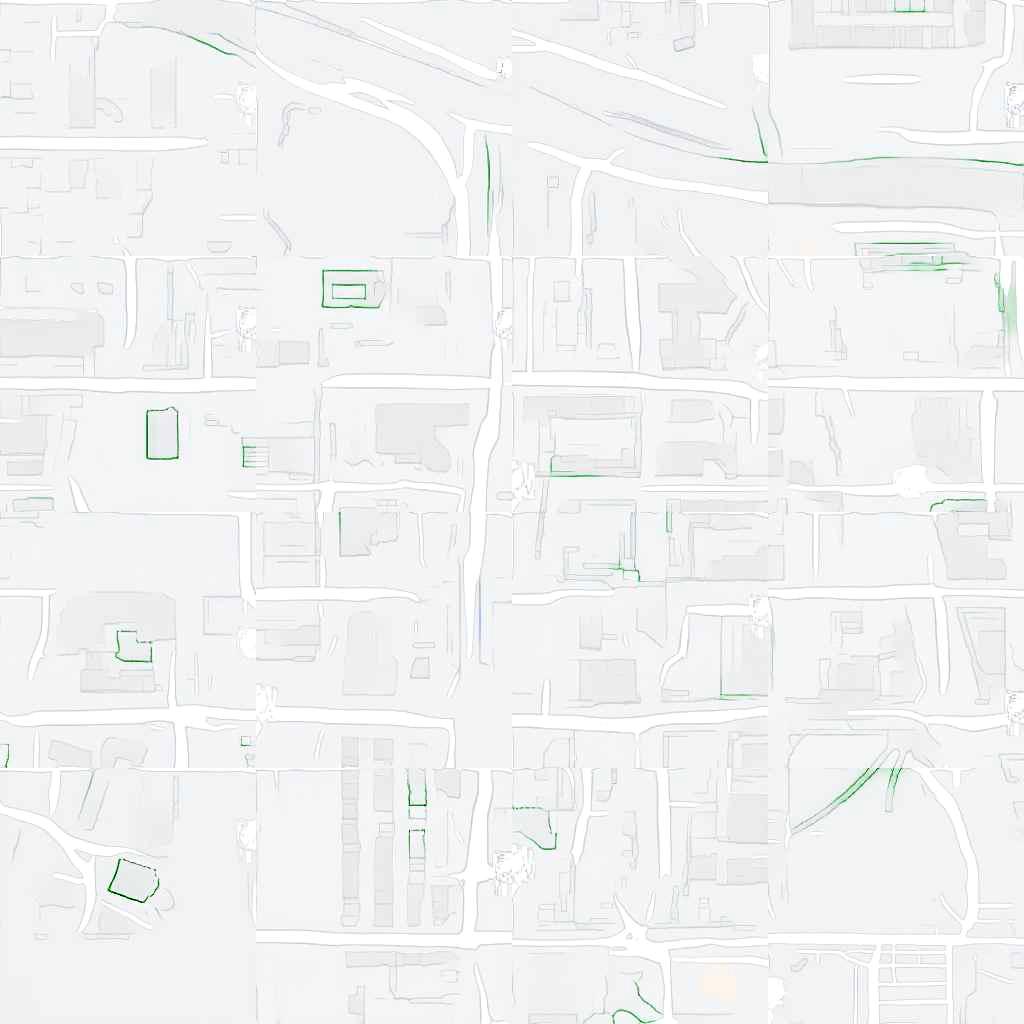}\hspace{-3mm}
					&\includegraphics[width=3.01cm, angle=0]{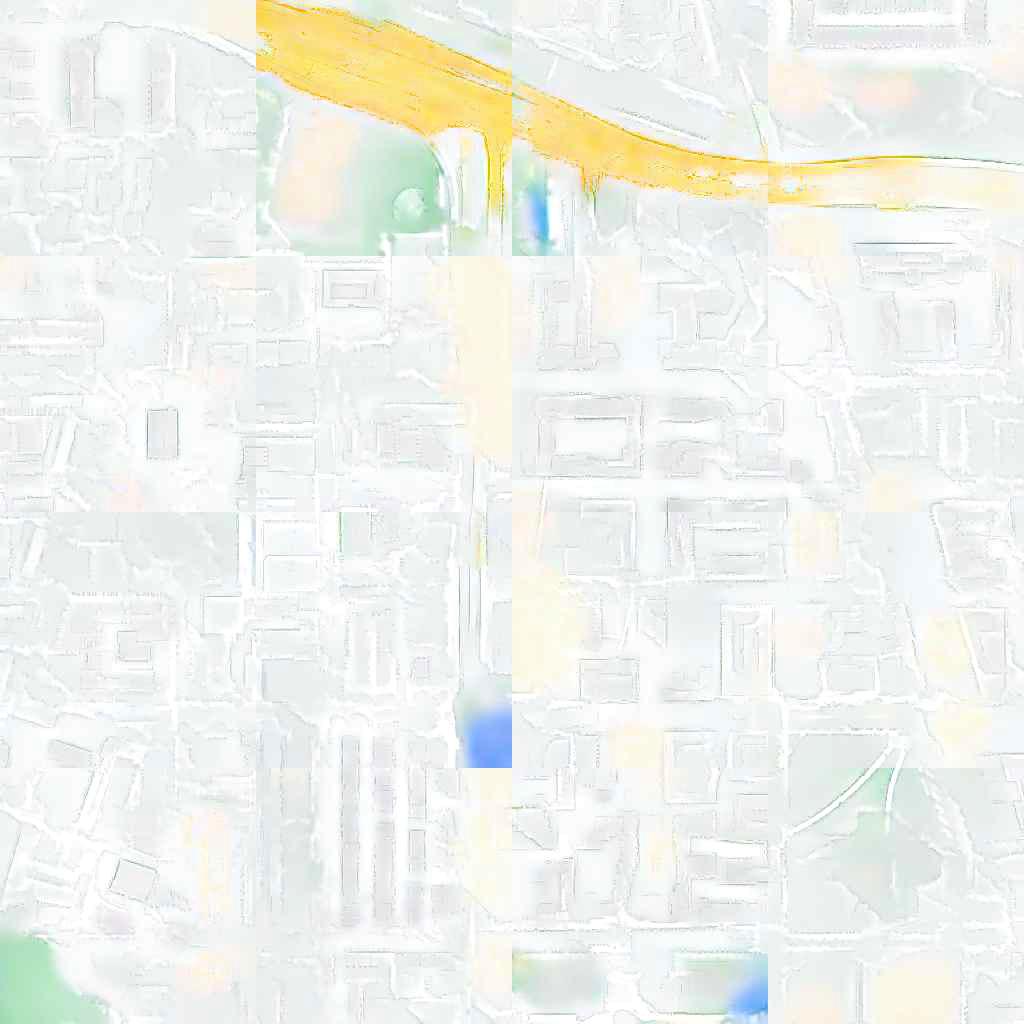}\hspace{-3mm}
					&\includegraphics[width=3.01cm, angle=0]{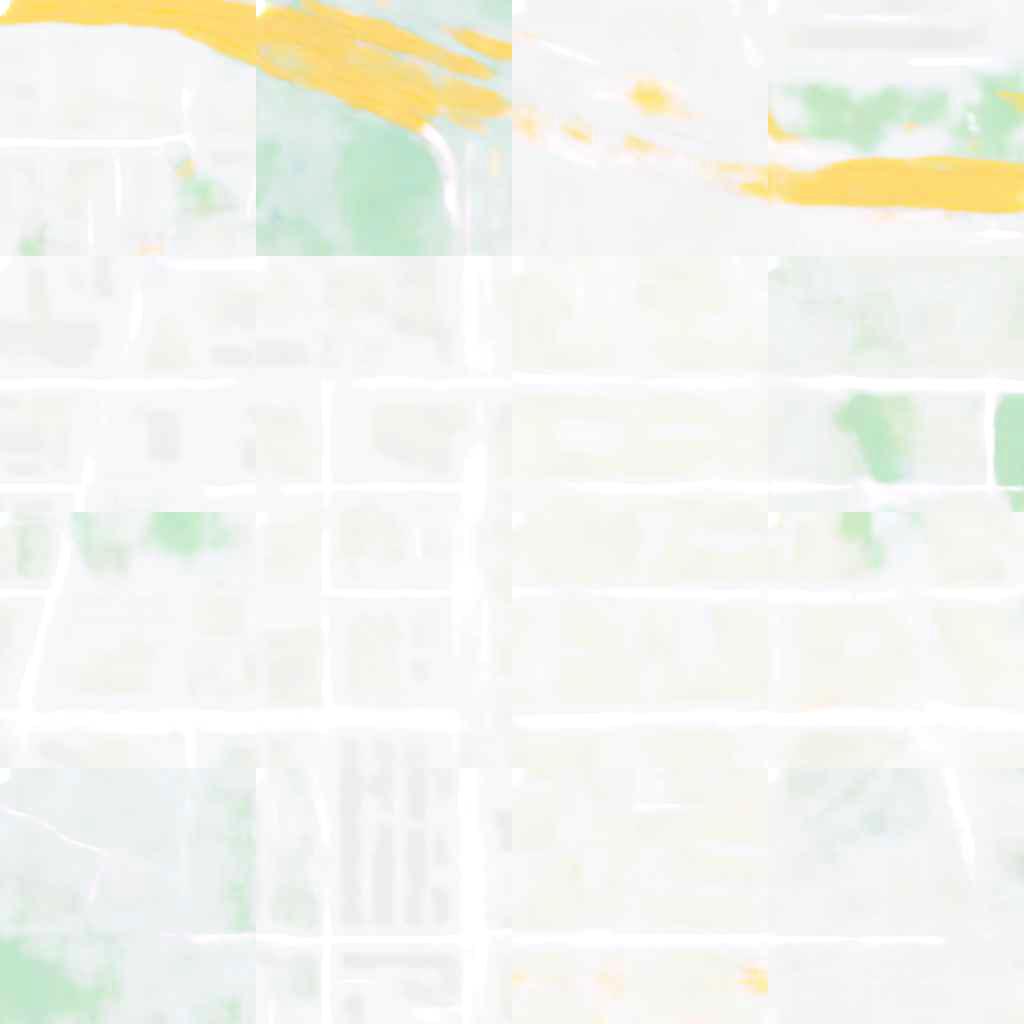}\hspace{-3mm}
					&\includegraphics[width=3.01cm, angle=0]{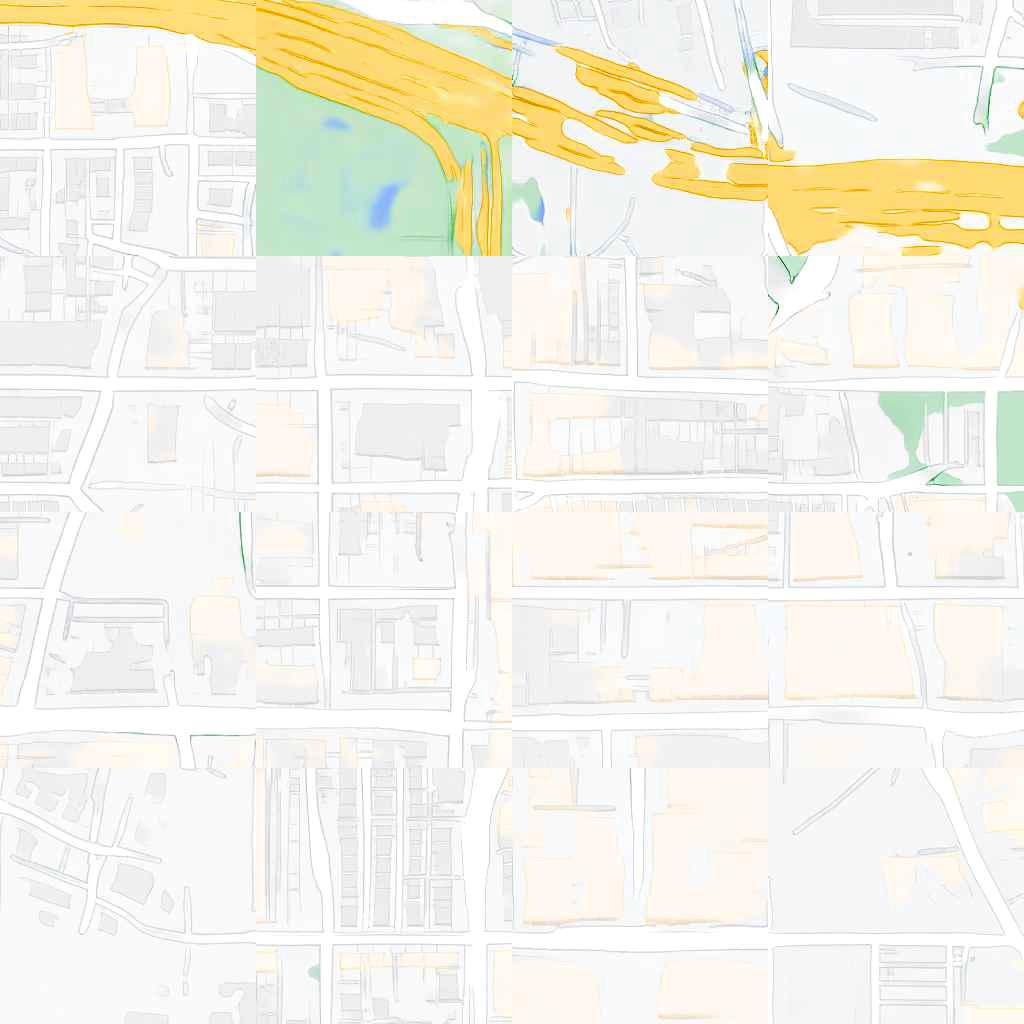}\hspace{-3mm}
					&\includegraphics[width=3.01cm, angle=0]{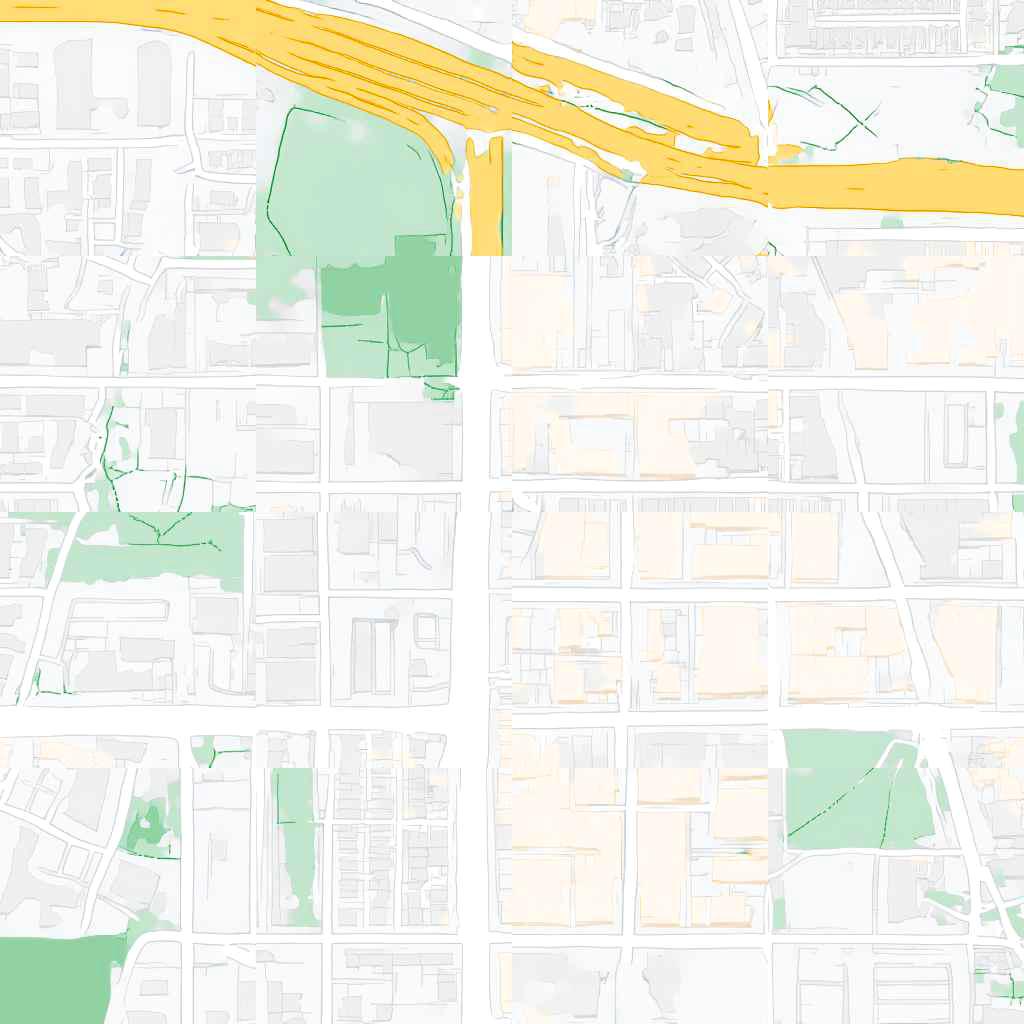}\hspace{-3mm}
					&\includegraphics[width=3.01cm, angle=0]{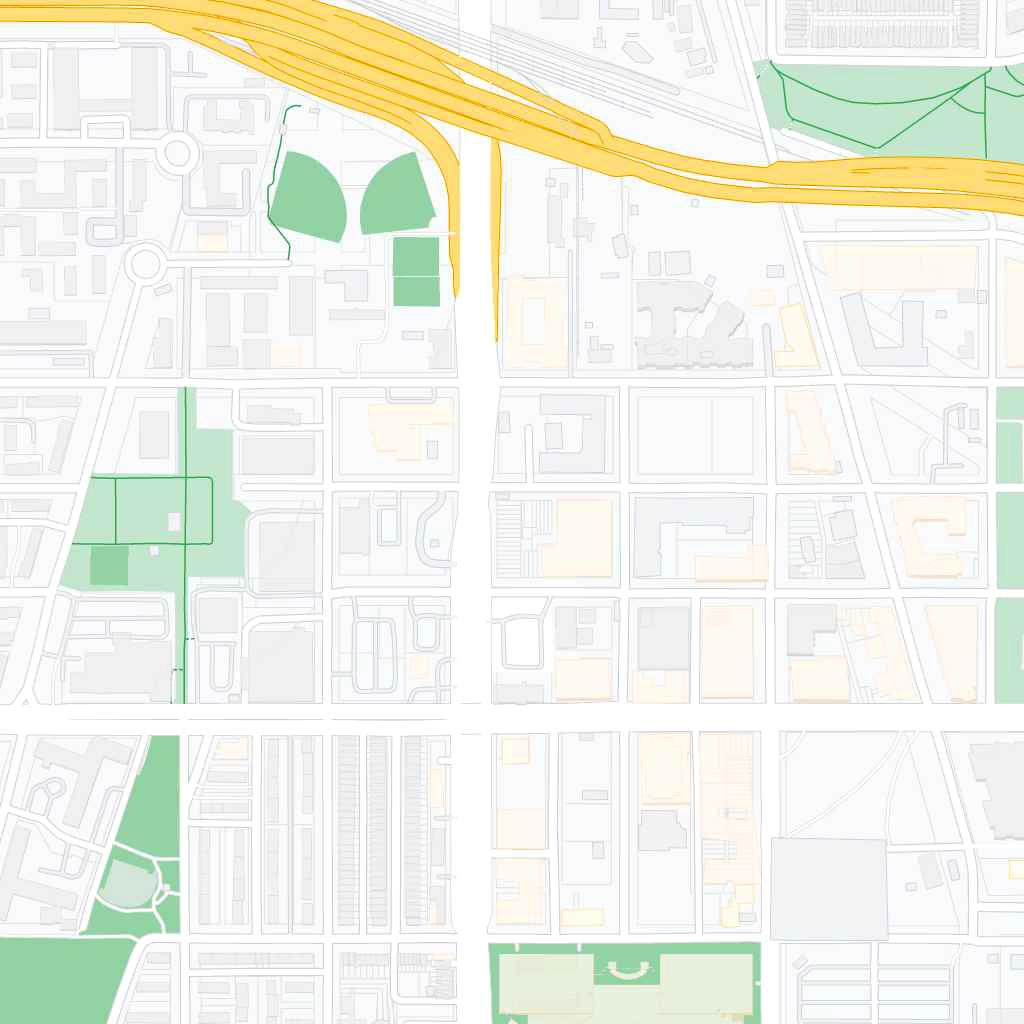}\hspace{-3mm}\quad
					\begin{sideways}\qquad $1024\times 1024$\end{sideways}
					\\
					\begin{sideways}\qquad 18-th\ level\end{sideways}
					\includegraphics[width=3.01cm, angle=0]{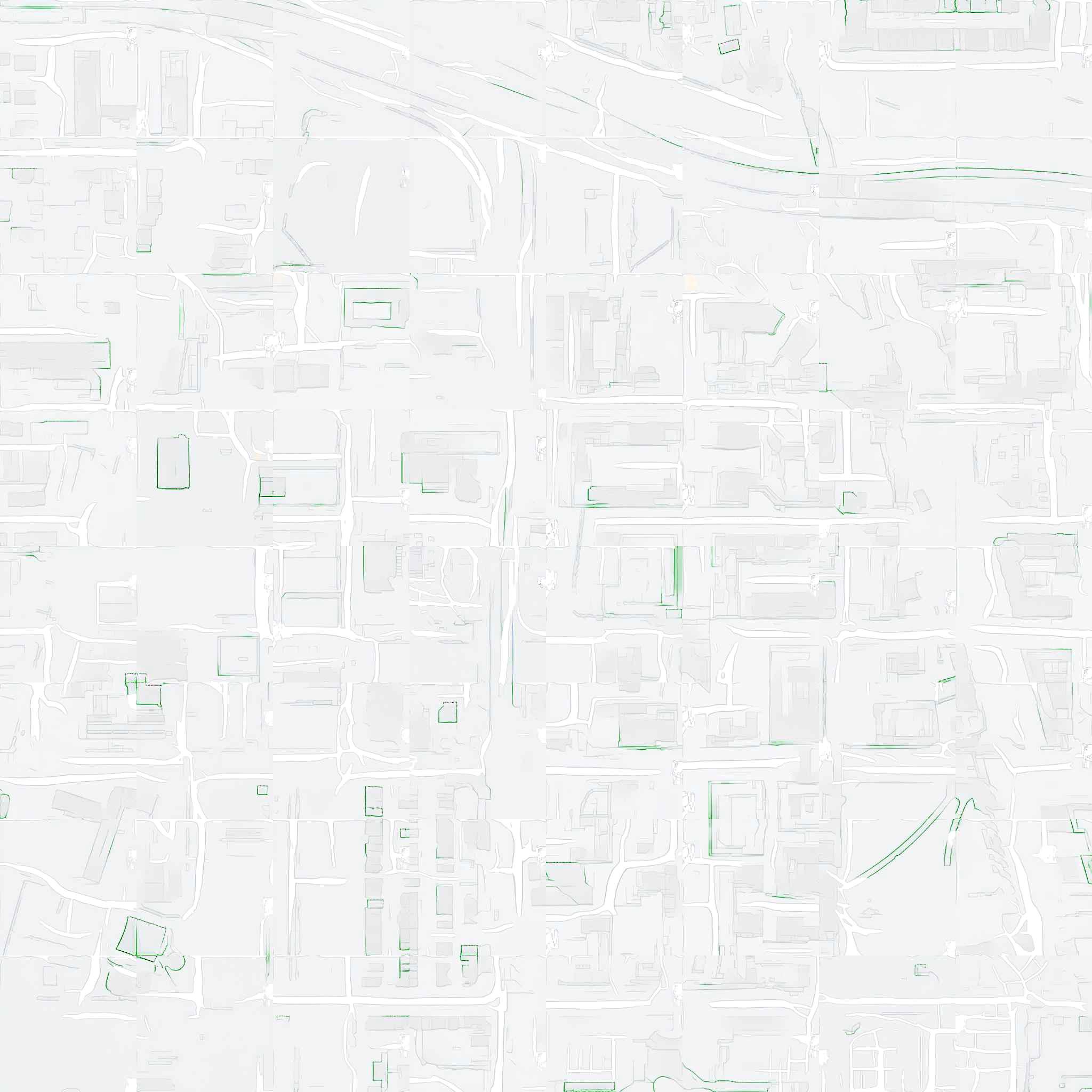}\hspace{-3mm}
					&\includegraphics[width=3.01cm, angle=0]{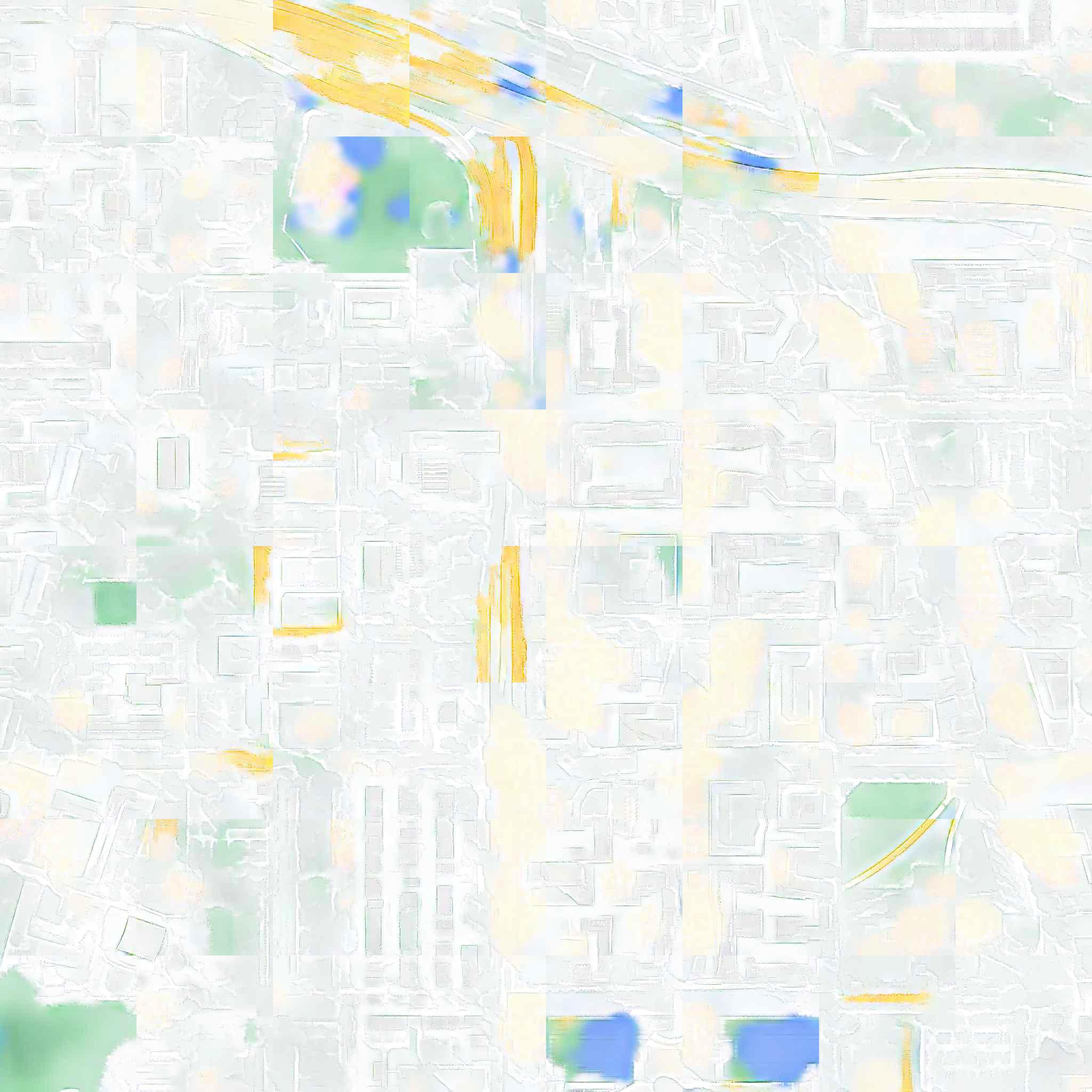}\hspace{-3mm}
					&\includegraphics[width=3.01cm, angle=0]{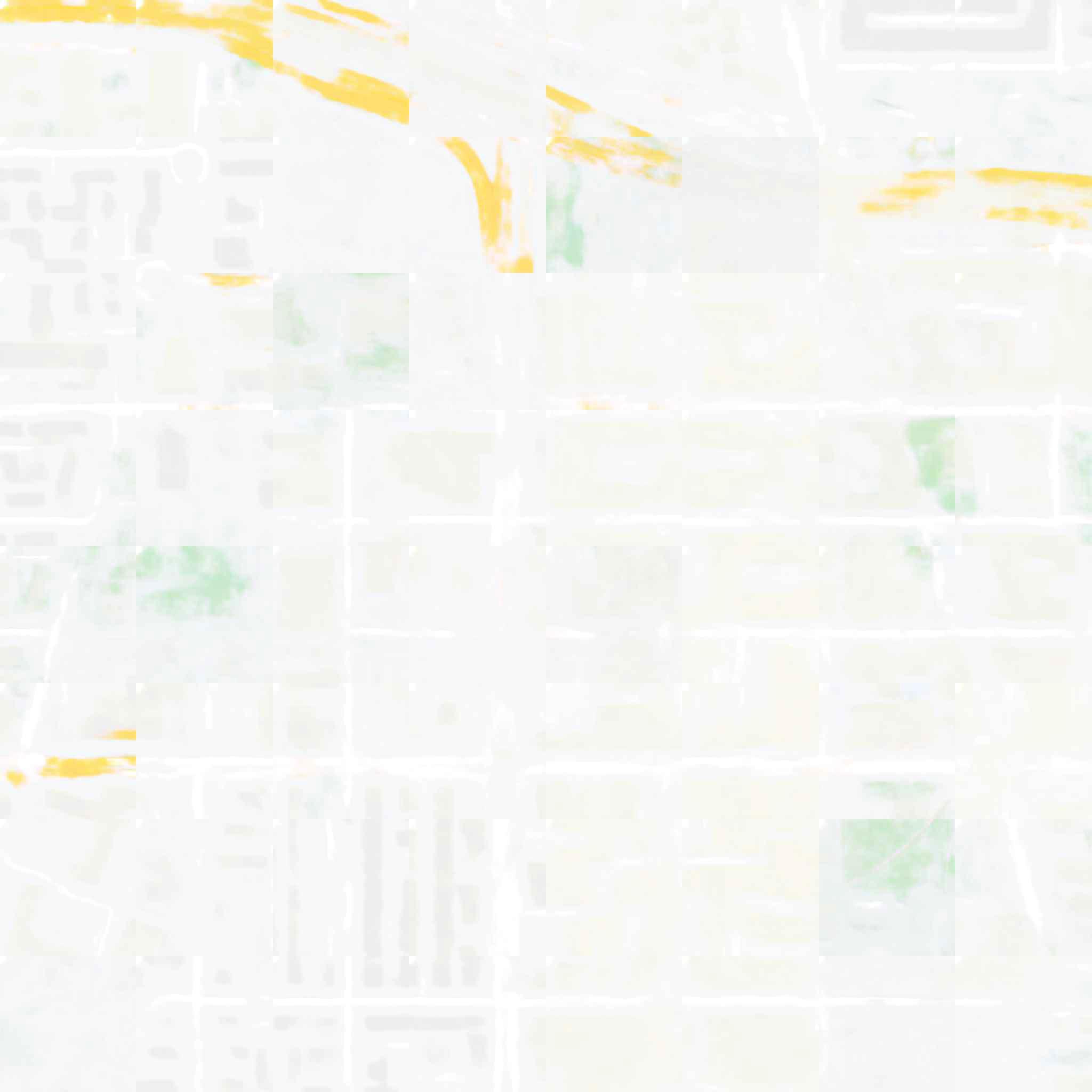}\hspace{-3mm}
					&\includegraphics[width=3.01cm, angle=0]{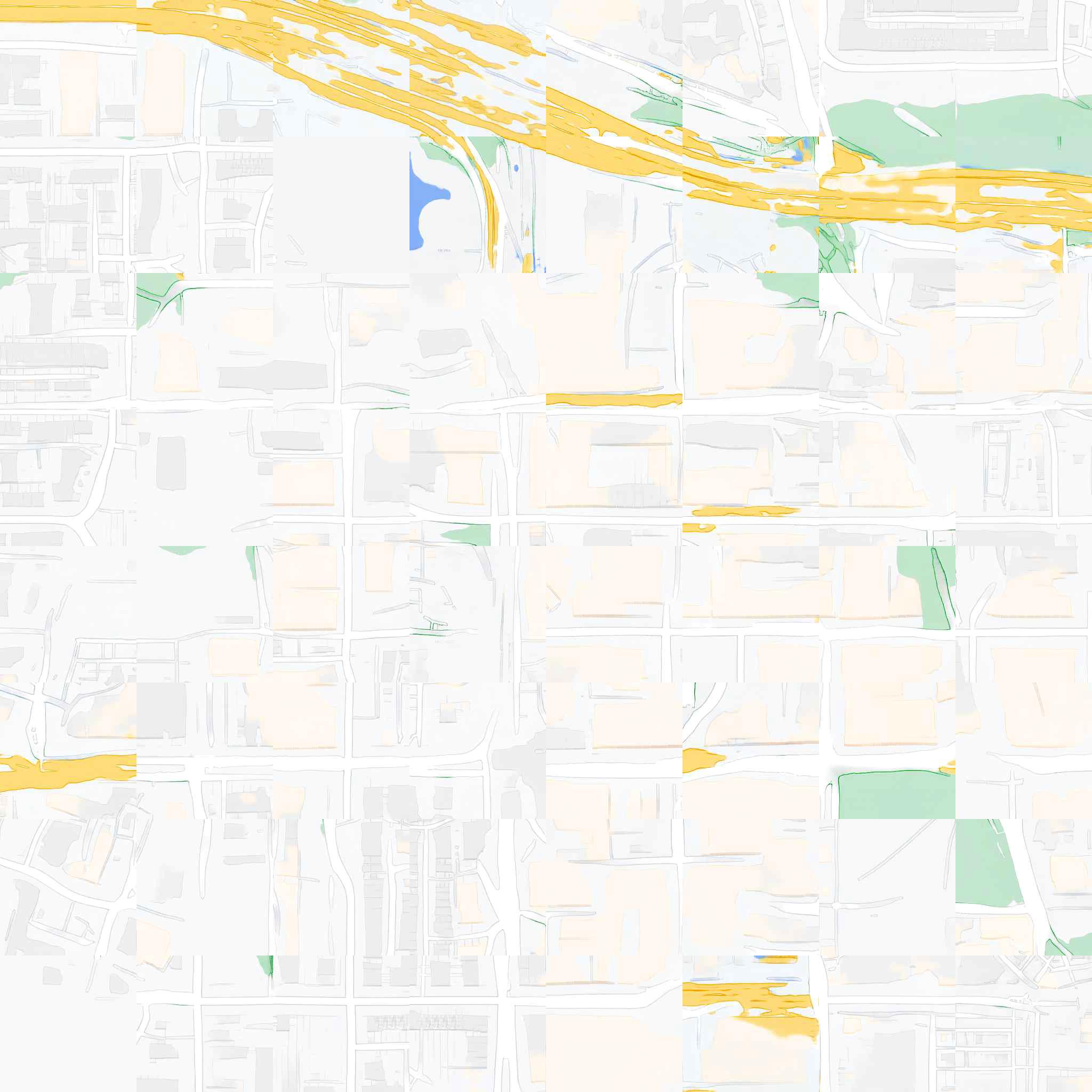}\hspace{-3mm}
					&\includegraphics[width=3.01cm, angle=0]{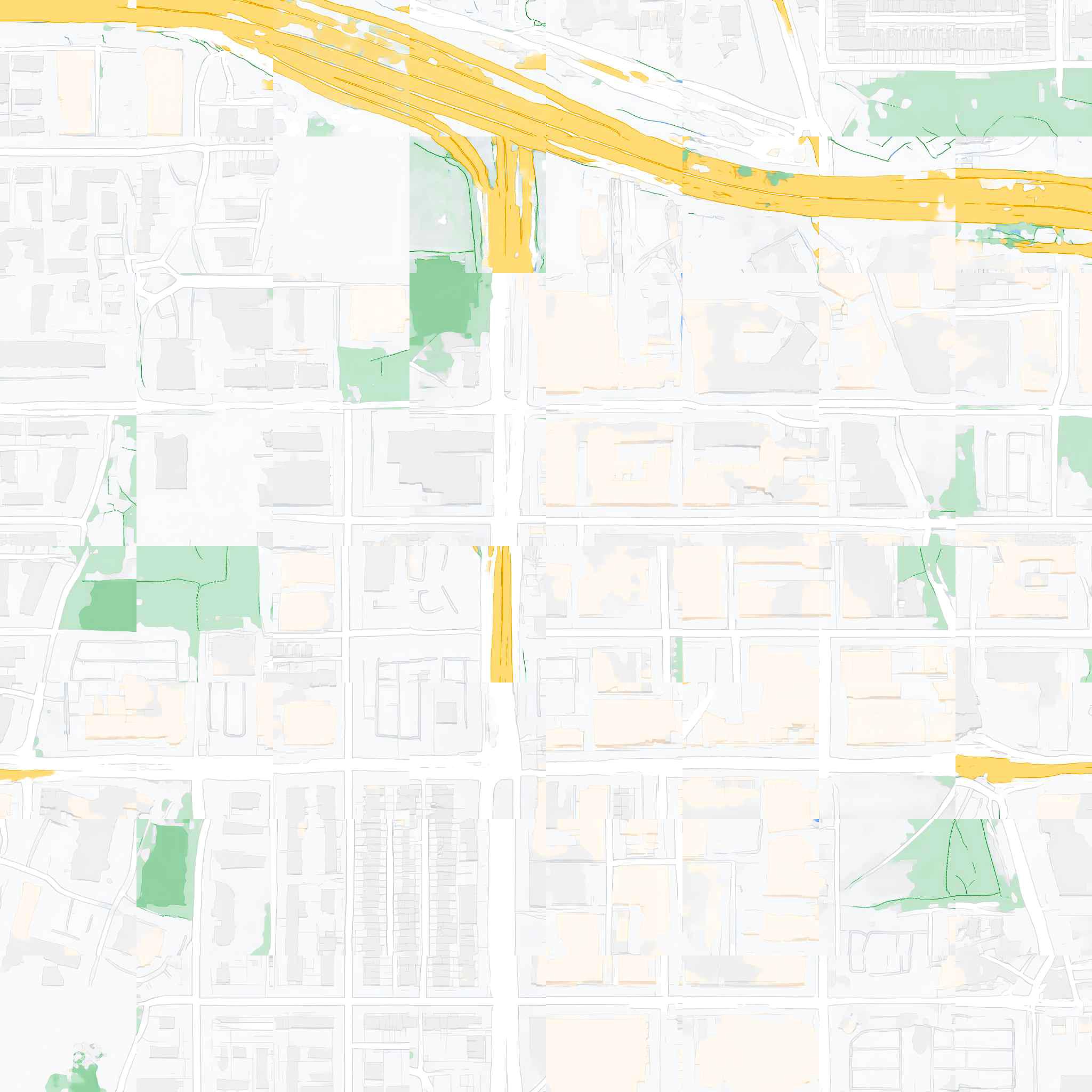}\hspace{-3mm}
					&\includegraphics[width=3.01cm, angle=0]{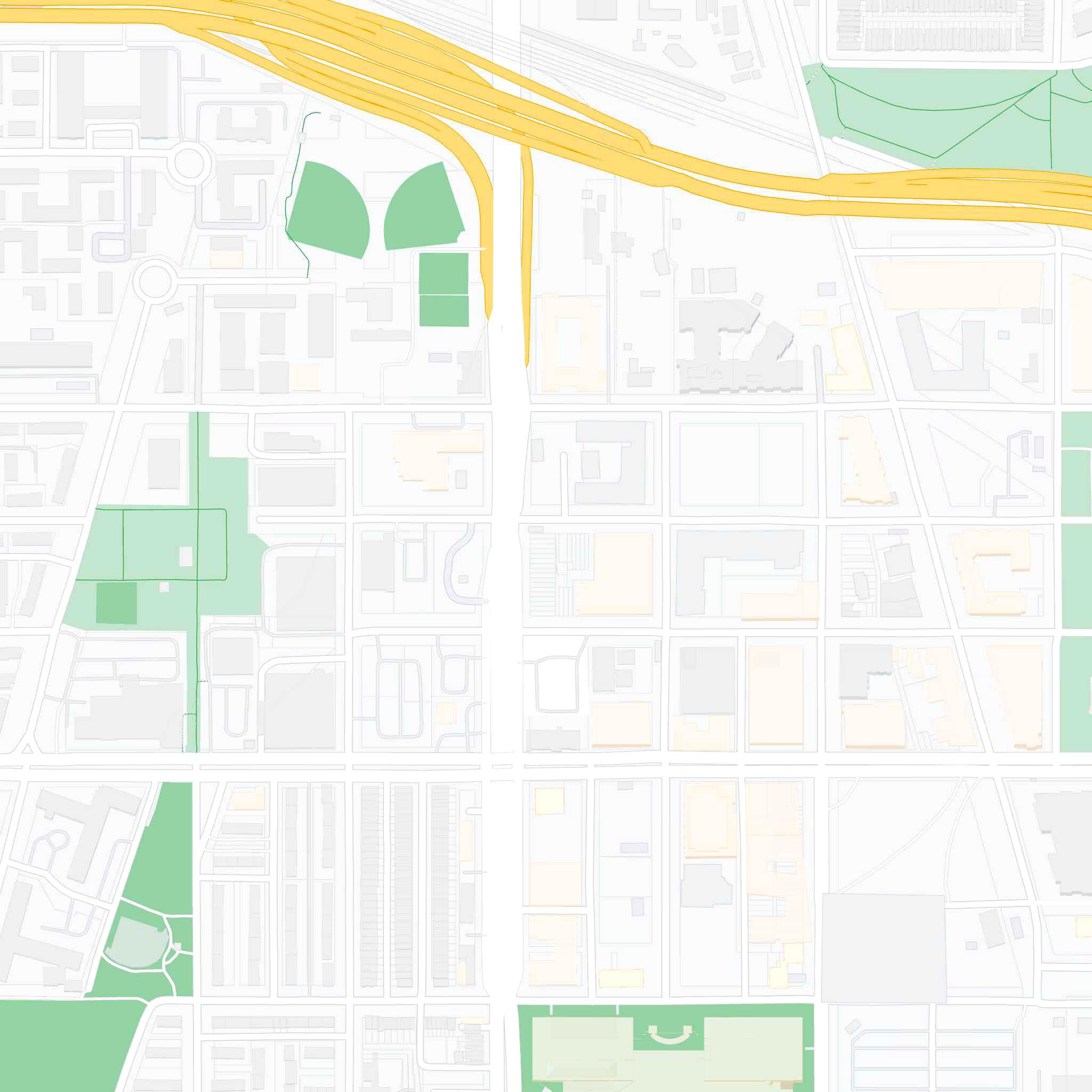}\hspace{-3mm}\quad
					\begin{sideways}\qquad $2048\times 2048$\end{sideways}
					\\
					%\fbox{\rule{0pt}{2in} \rule{.9\linewidth}{0pt}}
					(g) TSIT \cite{tsit}& (h) LPTN \cite{lptn}  & (i) SMAPGAN \cite{smapgan}
					& (j) CreativeGAN \cite{fuying}& (k) Ours
					& (l) GT\\

			\end{tabular}}
		\end{center}
		\vspace{-0mm}
		\caption{Visualized results of MLMG-US generated by our method and counterparts. 
			%			\linwei{scale the size}.
		}
		\vspace{+2mm}
		\label{fig:visual1}
	\end{figure*}
	%%%%%%%%%%%%%%%%%%%%%%%%%%%%%%%%%%%
	
	%%%%%%%%%%%%%%%%%%%%%%%%%%%%%%%%%%%
	\begin{figure*}[tb!]
		\begin{center}
			\scalebox{0.86}{
				\begin{tabular}{cccccccc}
					\begin{sideways}\qquad 15-th\ level\end{sideways}
					\includegraphics[width=3.01cm, angle=0]{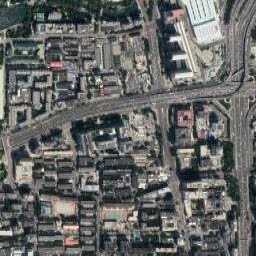}\hspace{-3mm}
					&\includegraphics[width=3.01cm, angle=0]{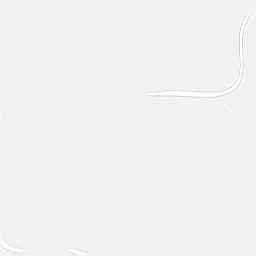}\hspace{-3mm}
					&\includegraphics[width=3.01cm, angle=0]{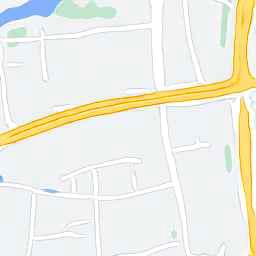}\hspace{-3mm}
					&\includegraphics[width=3.01cm, angle=0]{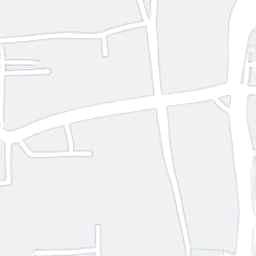}\hspace{-3mm}
					&\includegraphics[width=3.01cm, angle=0]{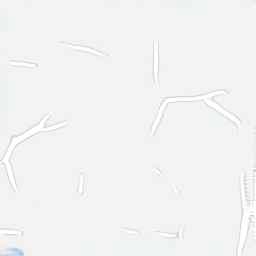}\hspace{-3mm}
					&\includegraphics[width=3.01cm, angle=0]{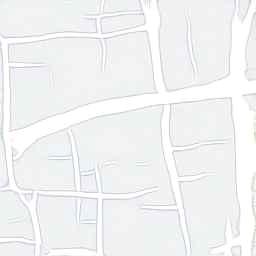}\hspace{-3mm}\quad
					\begin{sideways}\qquad $256\times 256$\end{sideways}
					\\
					\begin{sideways}\qquad 16-th\ level\end{sideways}
					\includegraphics[width=3.01cm, angle=0]{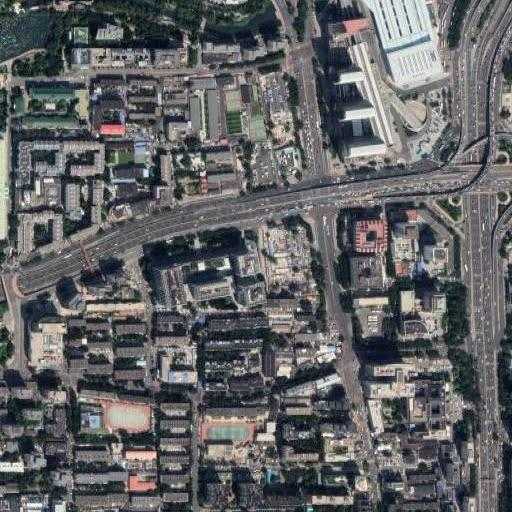}\hspace{-3mm}
					&\includegraphics[width=3.01cm, angle=0]{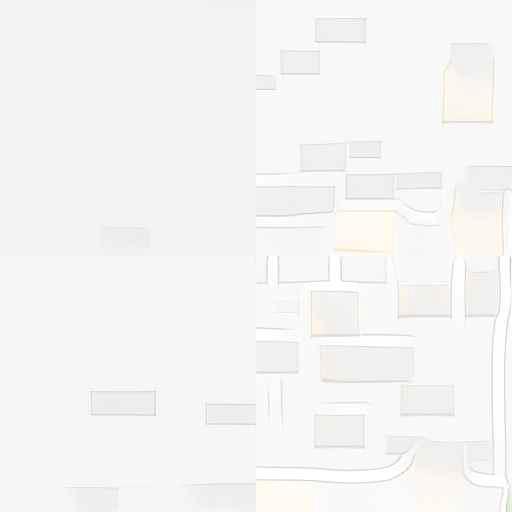}\hspace{-3mm}
					&\includegraphics[width=3.01cm, angle=0]{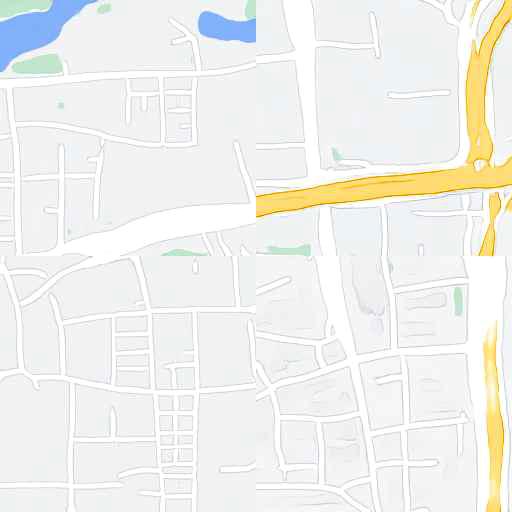}\hspace{-3mm}
					&\includegraphics[width=3.01cm, angle=0]{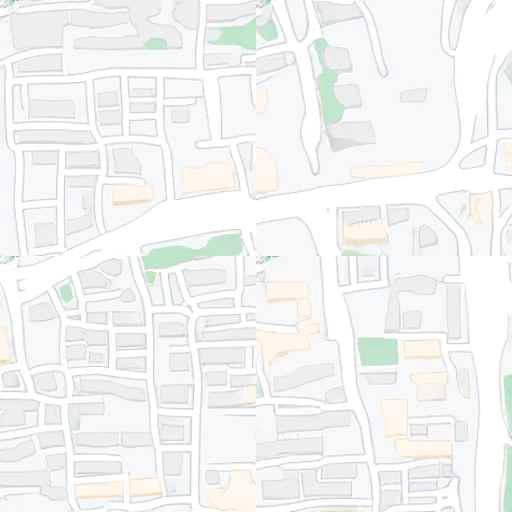}\hspace{-3mm}
					&\includegraphics[width=3.01cm, angle=0]{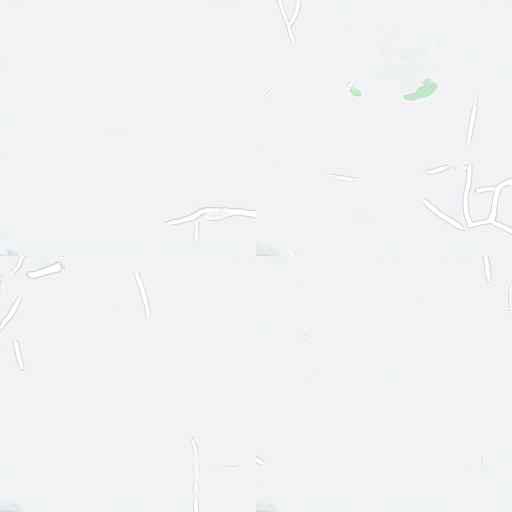}\hspace{-3mm}
					&\includegraphics[width=3.01cm, angle=0]{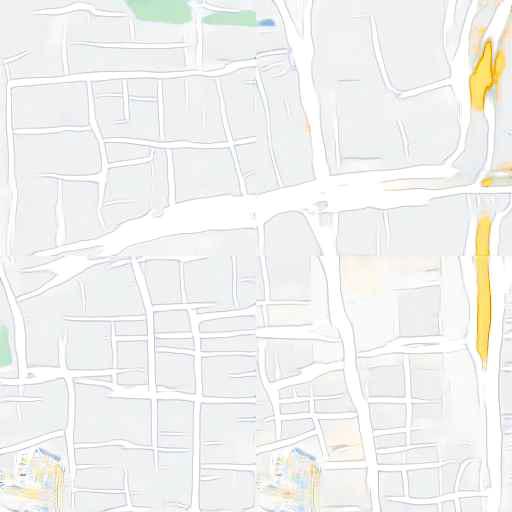}\hspace{-3mm}\quad
					\begin{sideways}\qquad $512\times 512$\end{sideways}
					\\
					\begin{sideways}\qquad 17-th\ level\end{sideways}
					\includegraphics[width=3.01cm, angle=0]{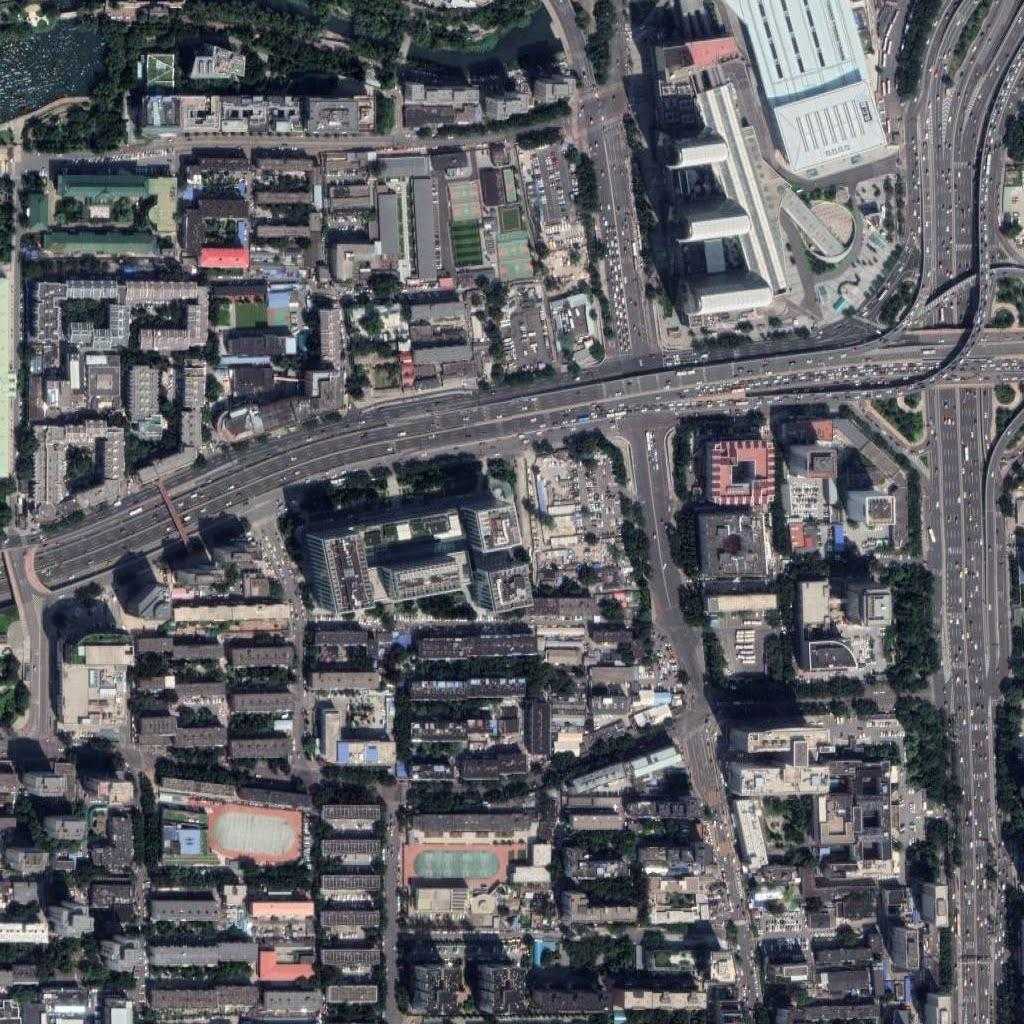}\hspace{-3mm}
					&\includegraphics[width=3.01cm, angle=0]{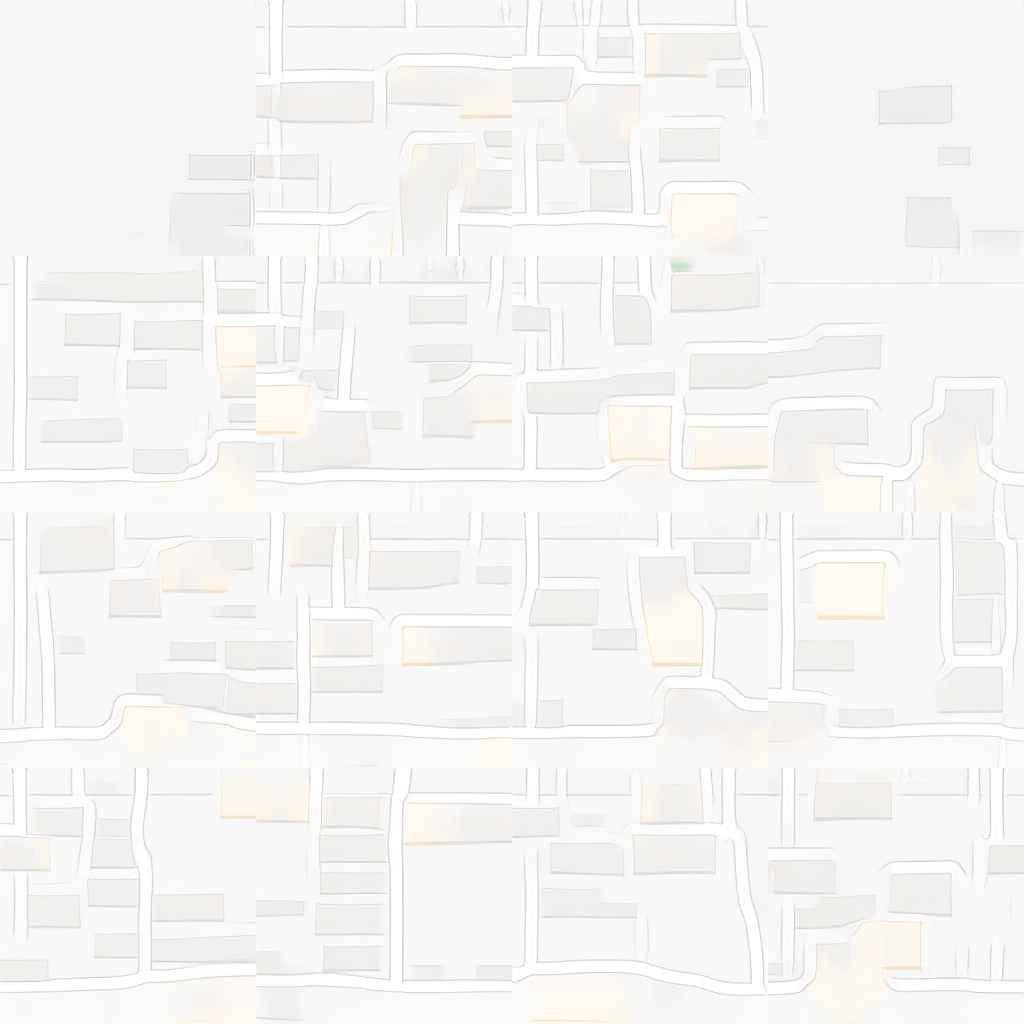}\hspace{-3mm}
					&\includegraphics[width=3.01cm, angle=0]{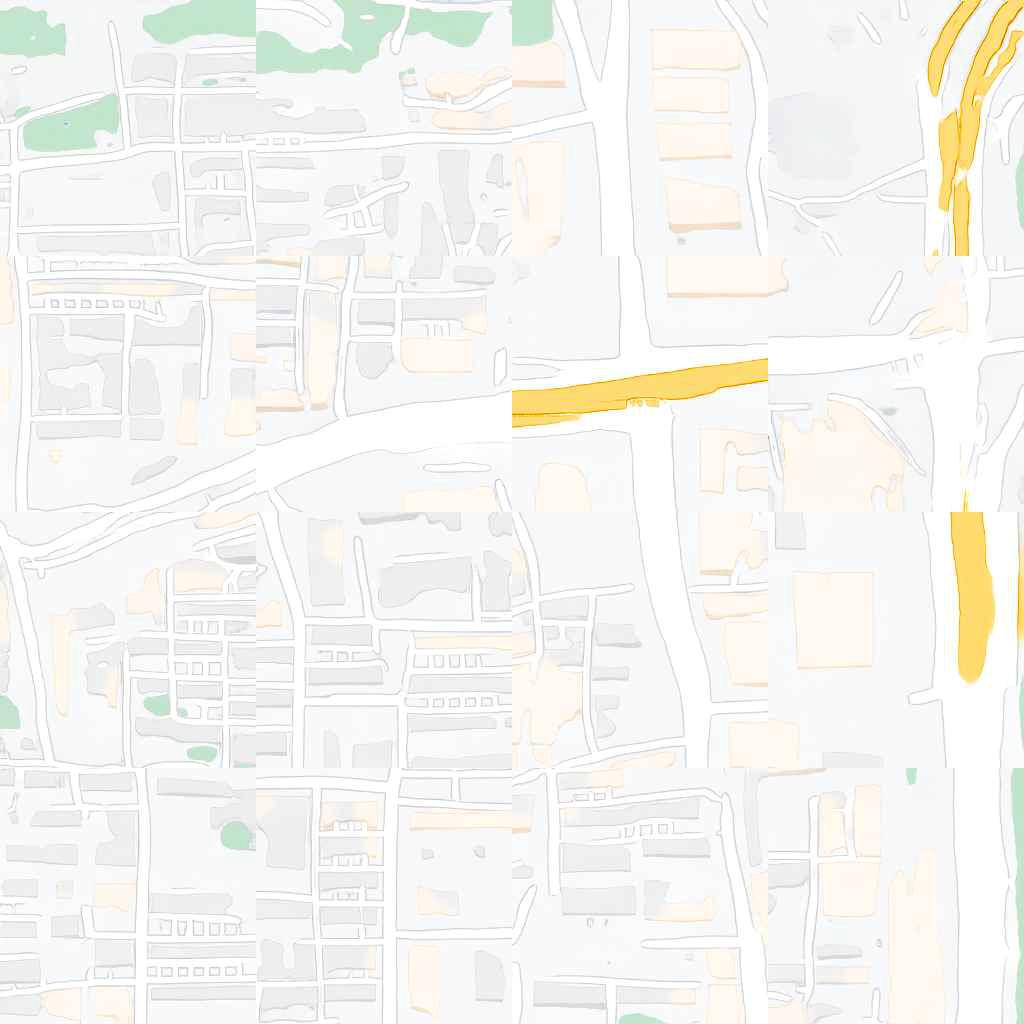}\hspace{-3mm}
					&\includegraphics[width=3.01cm, angle=0]{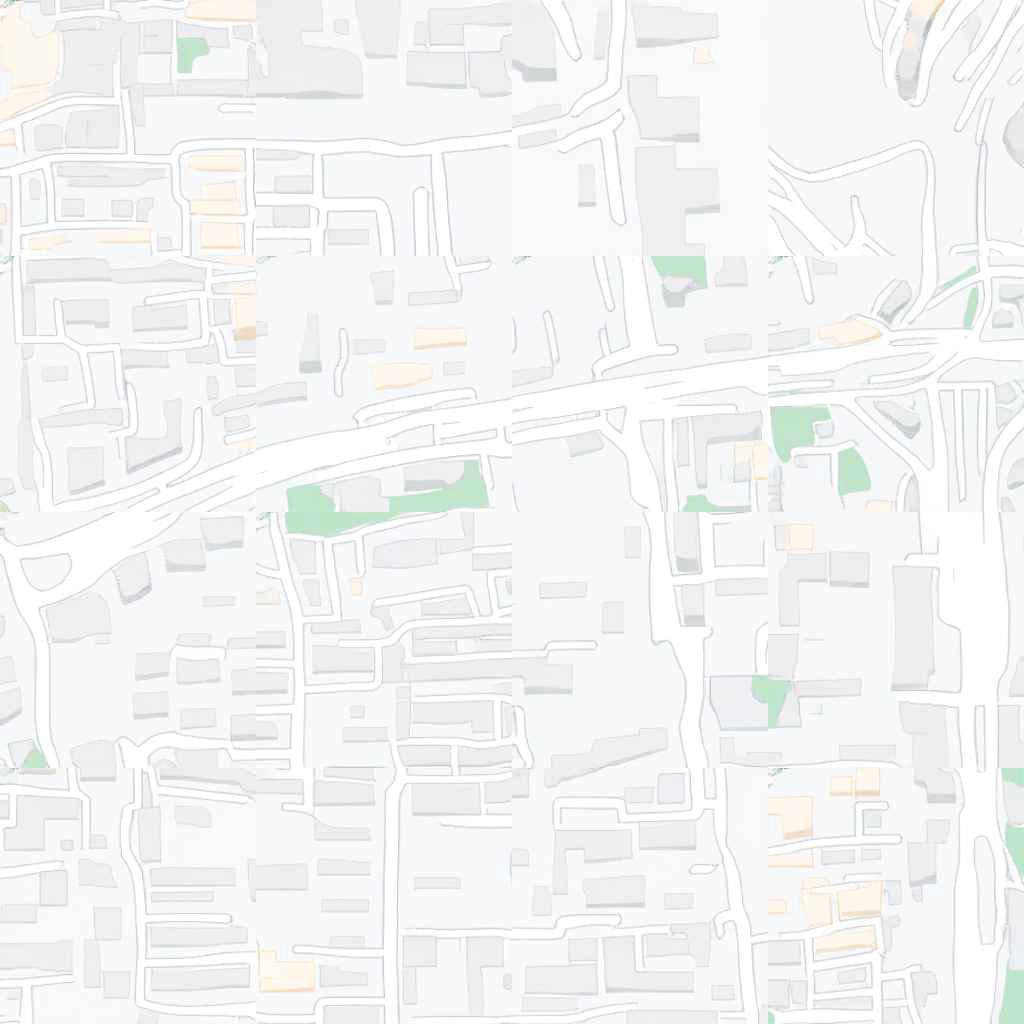}\hspace{-3mm}
					&\includegraphics[width=3.01cm, angle=0]{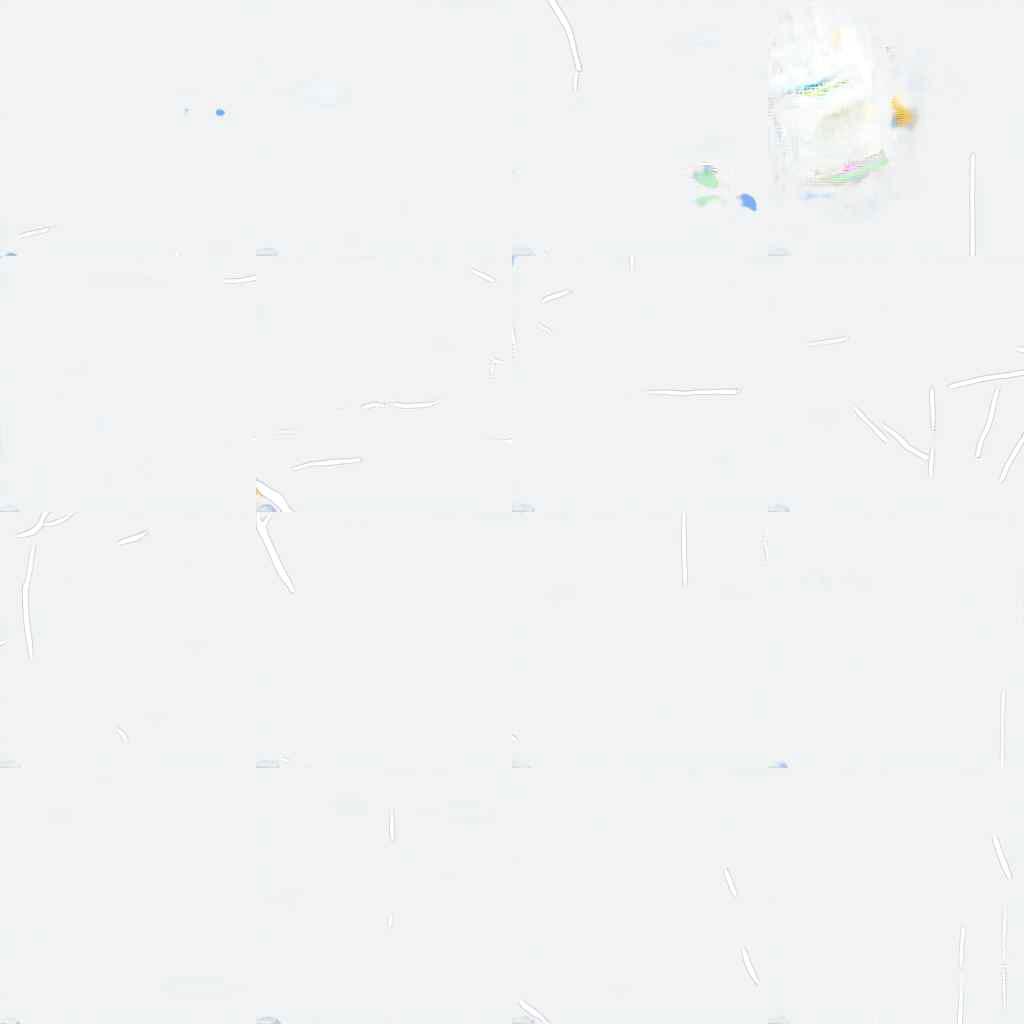}\hspace{-3mm}
					&\includegraphics[width=3.01cm, angle=0]{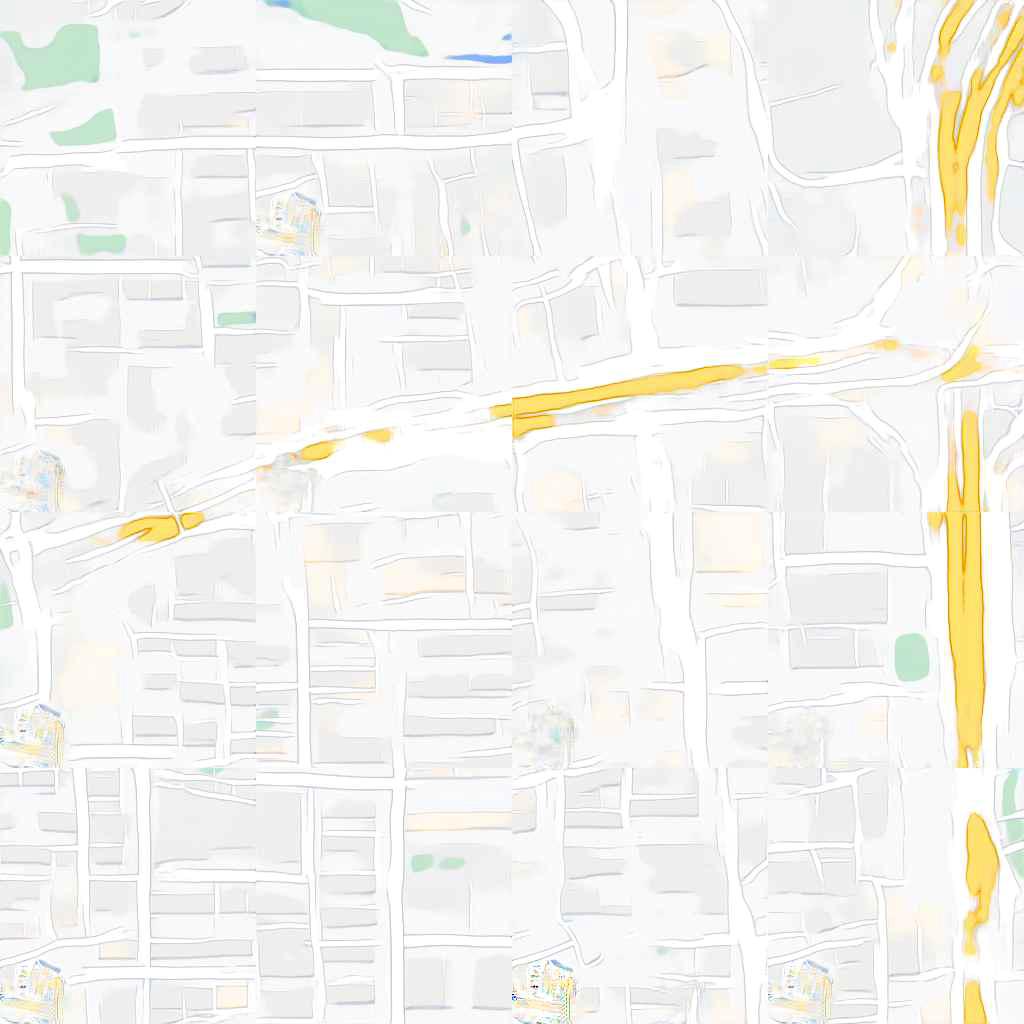}\hspace{-3mm}\quad
					\begin{sideways}\qquad $1024\times 1024$\end{sideways}
					\\
					
					\begin{sideways}\qquad 18-th\ level\end{sideways}
					\includegraphics[width=3.01cm, angle=0]{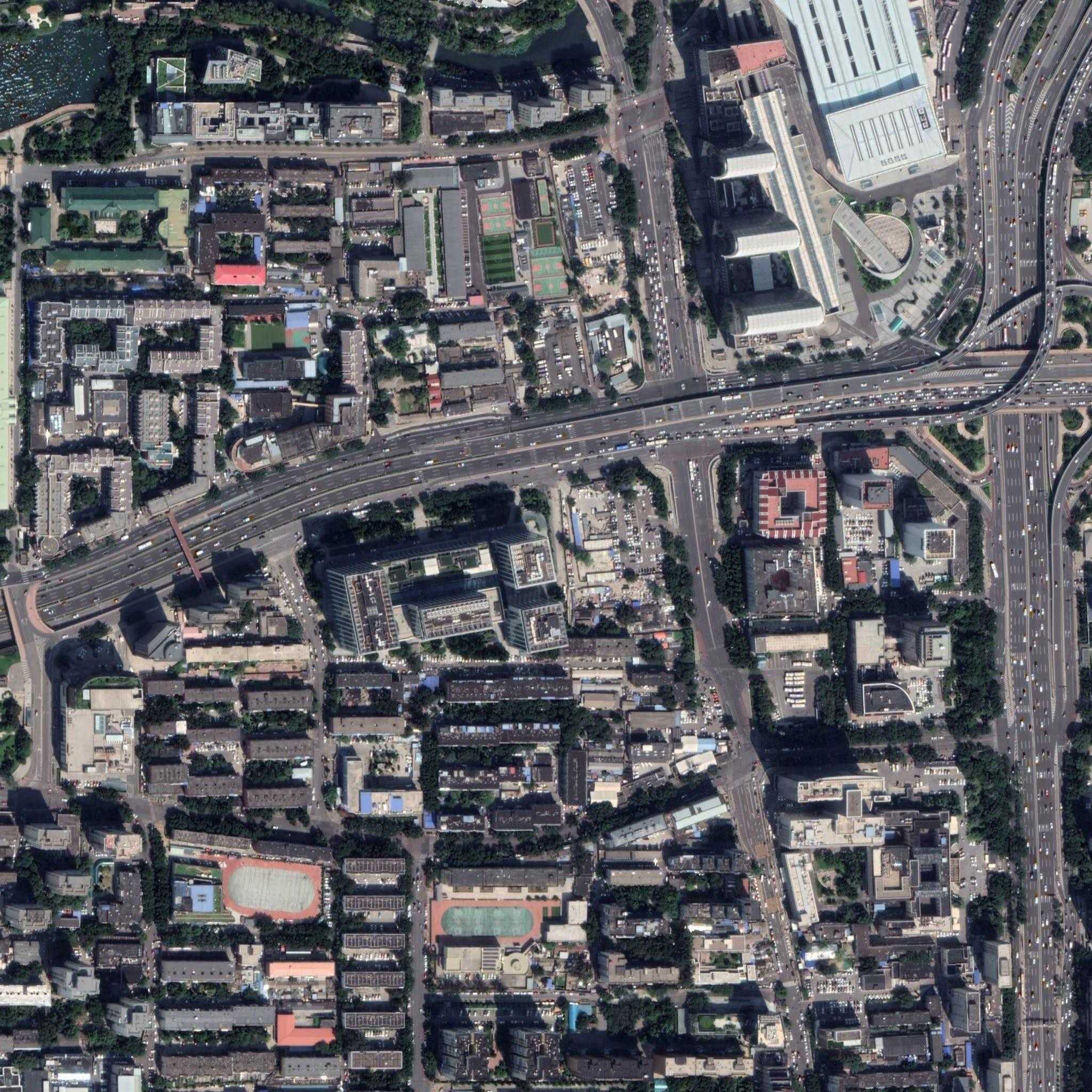}\hspace{-3mm}
					&\includegraphics[width=3.01cm, angle=0]{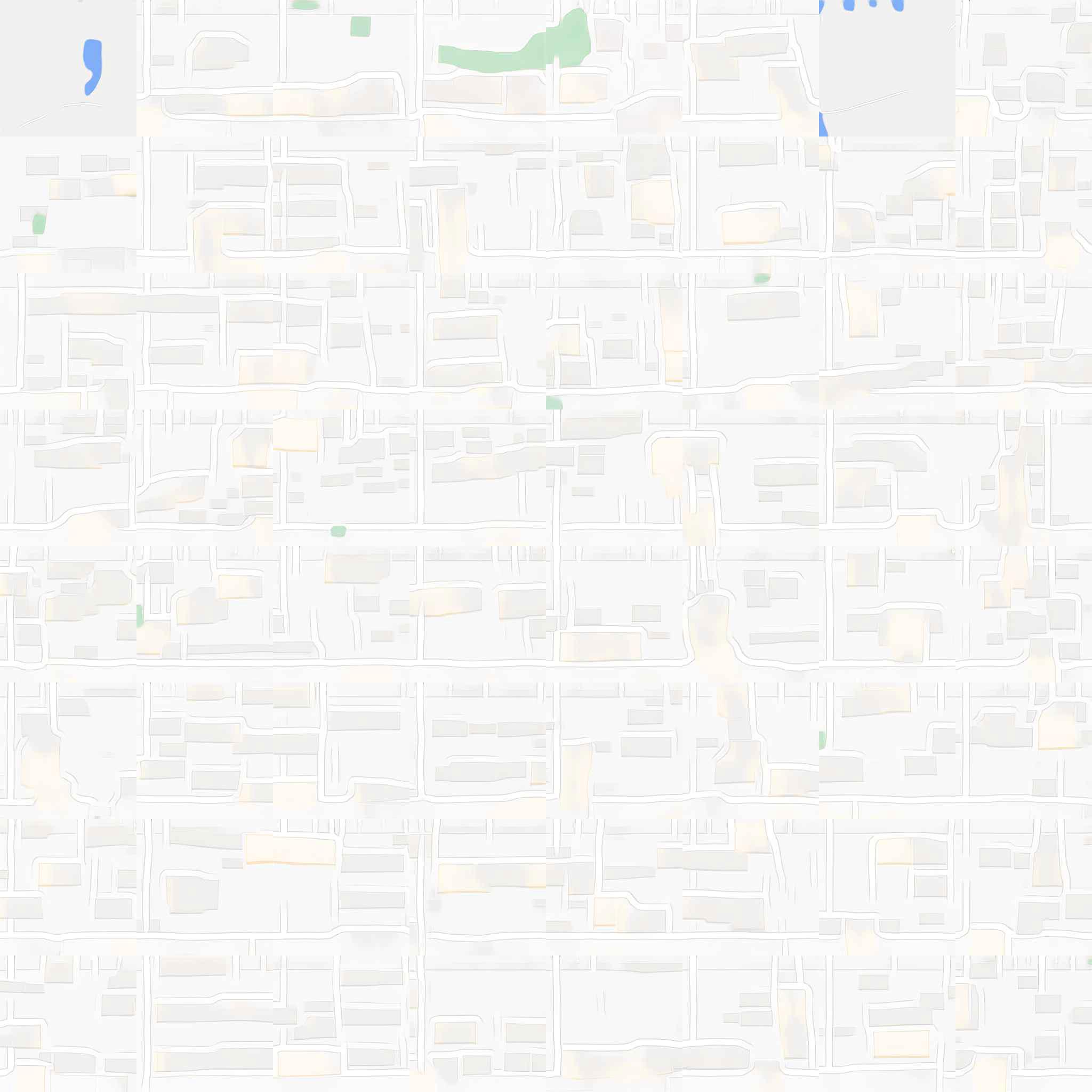}\hspace{-3mm}
					&\includegraphics[width=3.01cm, angle=0]{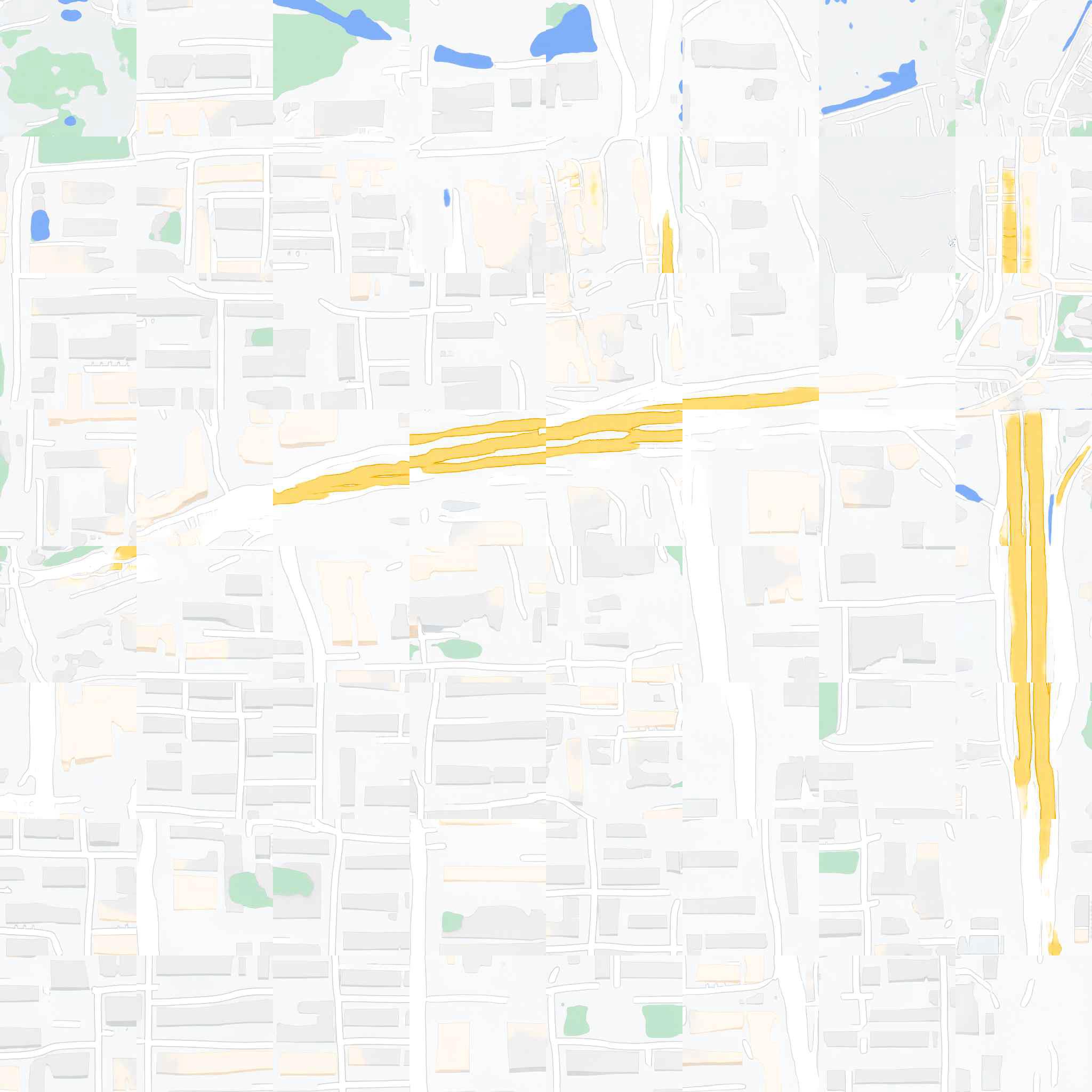}\hspace{-3mm}
					&\includegraphics[width=3.01cm, angle=0]{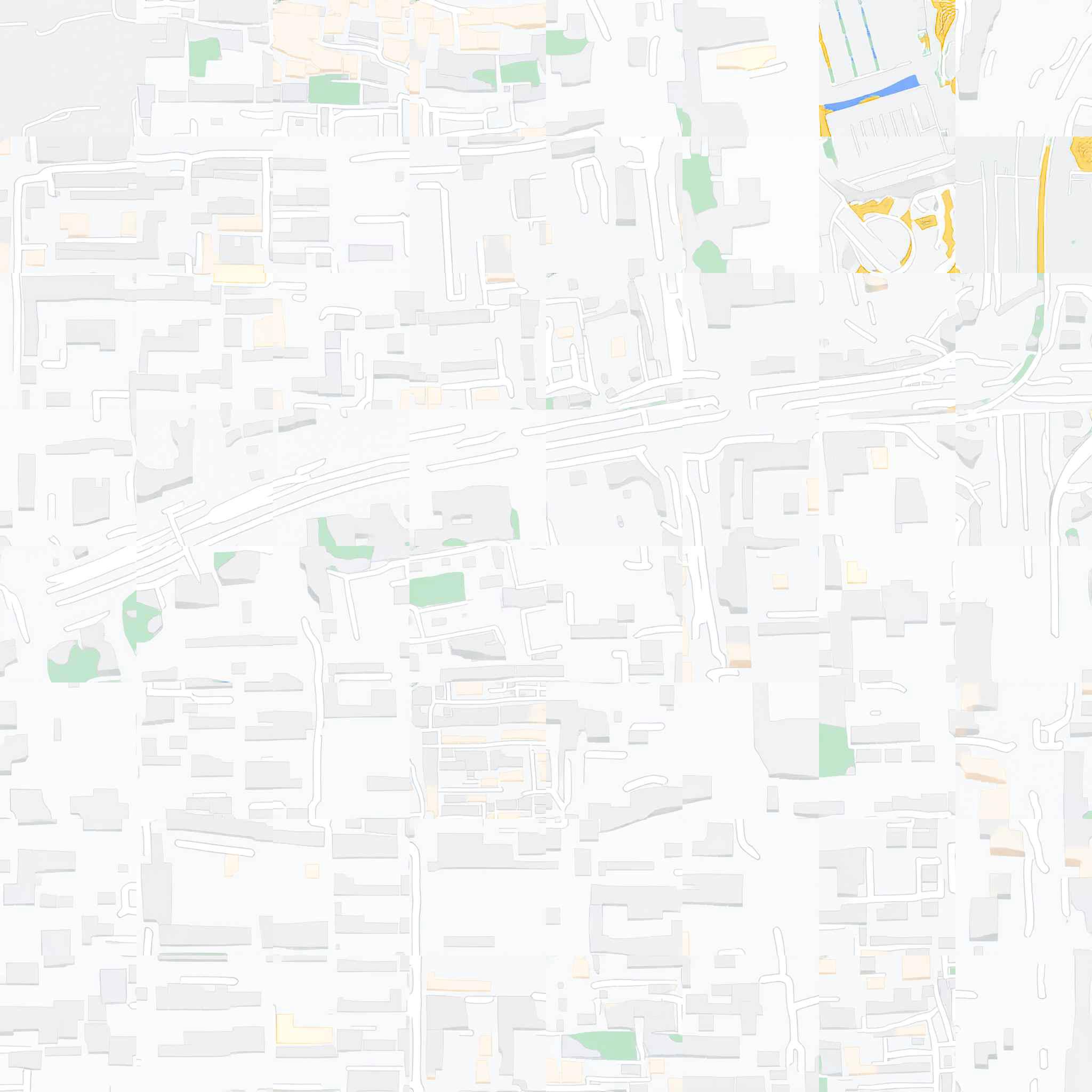}\hspace{-3mm}
					&\includegraphics[width=3.01cm, angle=0]{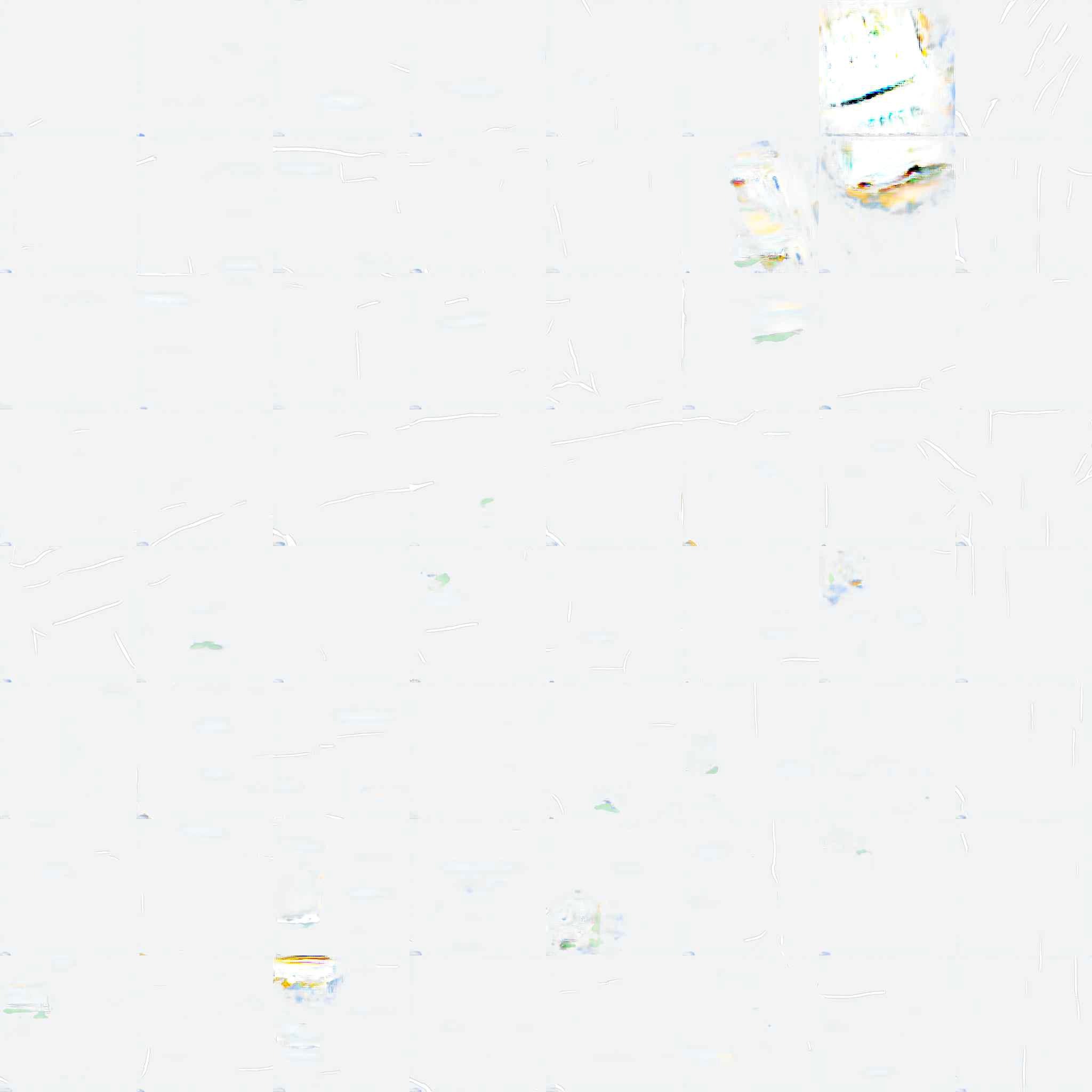}\hspace{-3mm}
					&\includegraphics[width=3.01cm, angle=0]{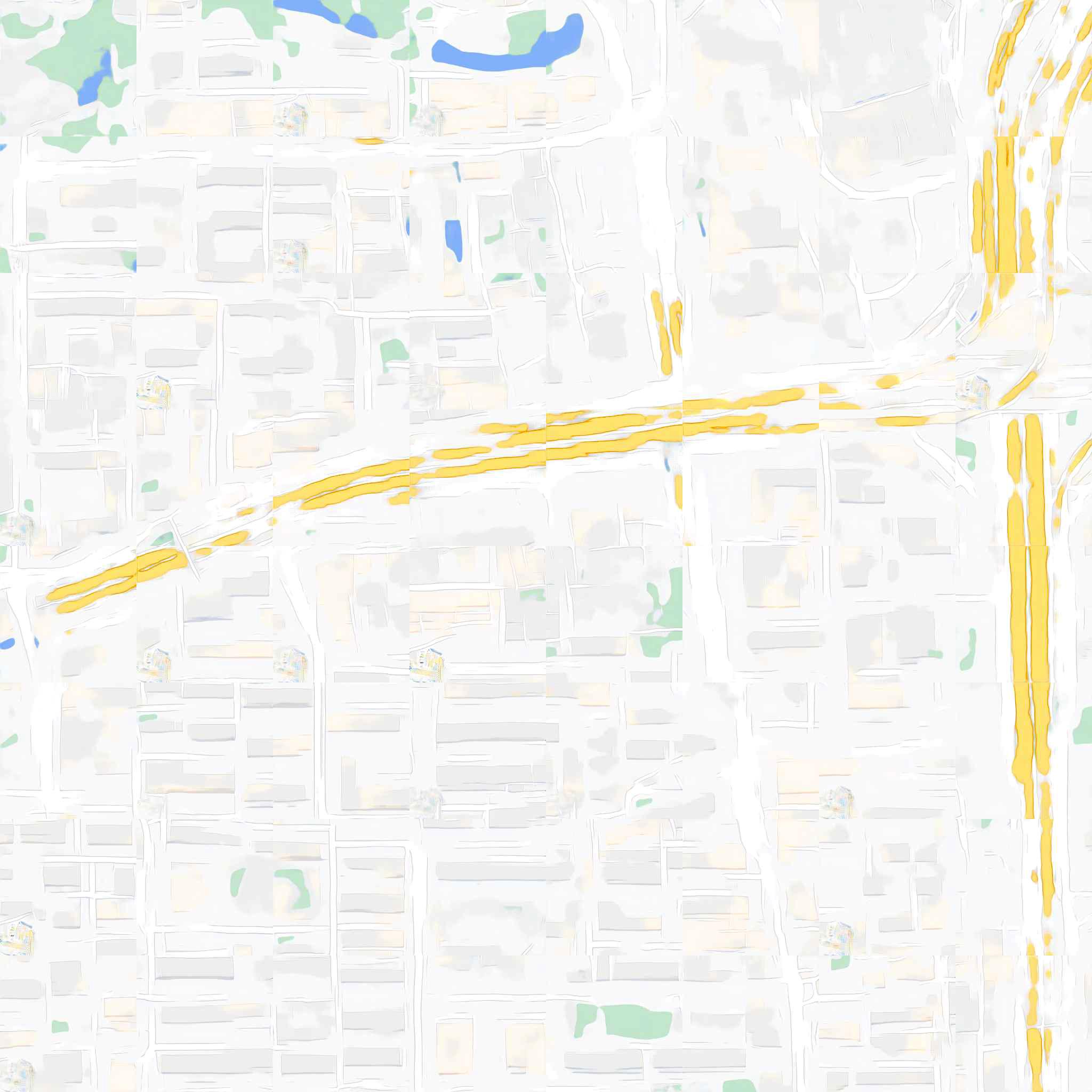}\hspace{-3mm}\quad
					\begin{sideways}\qquad $2048\times 2048$\end{sideways}
					\\
					%\fbox{\rule{0pt}{2in} \rule{.9\linewidth}{0pt}}
					(a) RS image & (b) Pix2Pix \cite{pix2pix}  & (c) Pix2PixHD \cite{pix2pixhd}
					& (d) CycleGAN \cite{cycleGAN} & (e) SPADE \cite{spade} 
					& (f) SelectionGAN \cite{selectiongan}\\
					\begin{sideways}\qquad 15-th\ level\end{sideways}
					\includegraphics[width=3.01cm, angle=0]{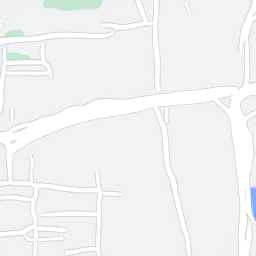}\hspace{-3mm}
					&\includegraphics[width=3.01cm, angle=0]{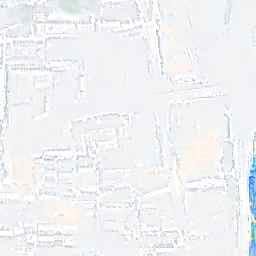}\hspace{-3mm}
					&\includegraphics[width=3.01cm, angle=0]{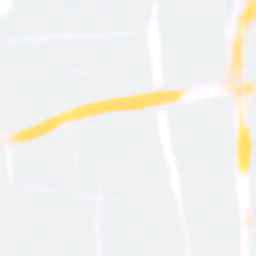}\hspace{-3mm}
					&\includegraphics[width=3.01cm, angle=0]{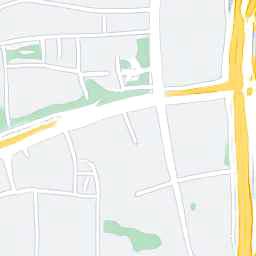}\hspace{-3mm}
					&\includegraphics[width=3.01cm, angle=0]{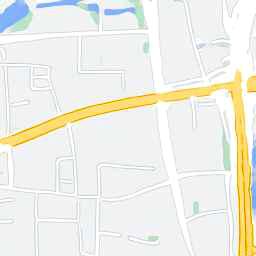}\hspace{-3mm}
					&\includegraphics[width=3.01cm, angle=0]{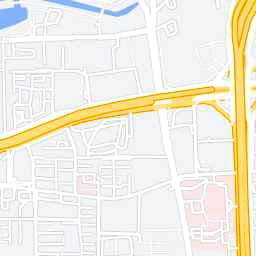}\hspace{-3mm}\quad
					\begin{sideways}\qquad $256\times 256$\end{sideways}
					\\
					\begin{sideways}\qquad 16-th\ level\end{sideways}
					\includegraphics[width=3.01cm, angle=0]{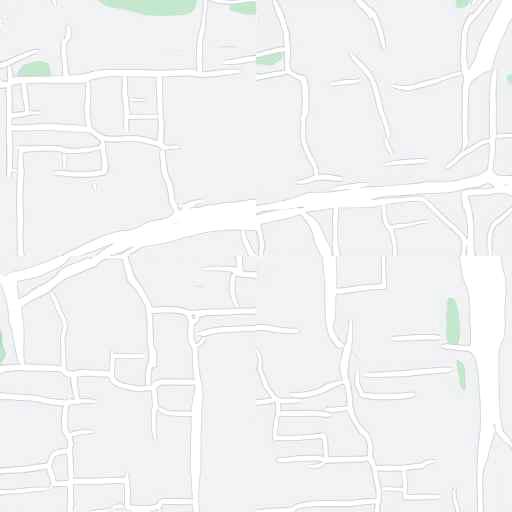}\hspace{-3mm}
					&\includegraphics[width=3.01cm, angle=0]{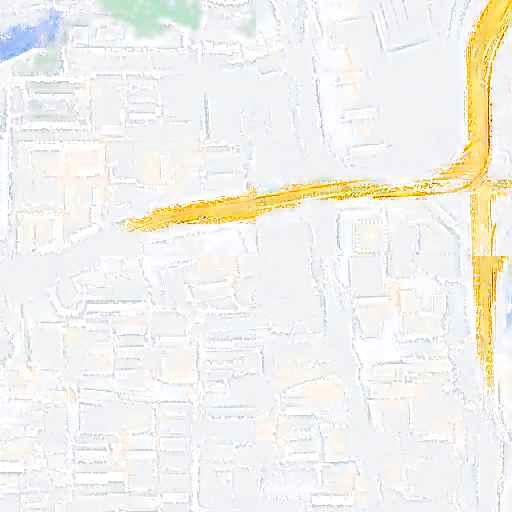}\hspace{-3mm}
					&\includegraphics[width=3.01cm, angle=0]{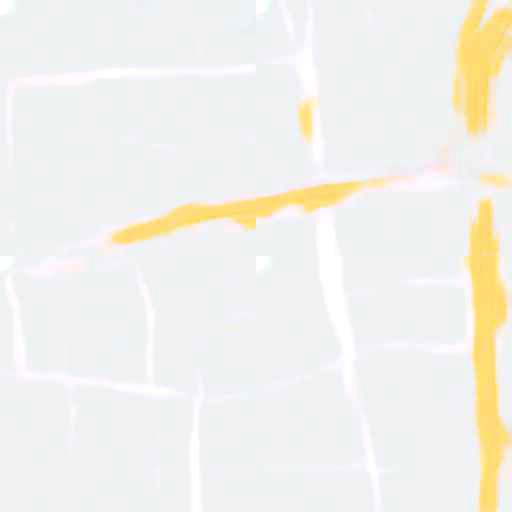}\hspace{-3mm}
					&\includegraphics[width=3.01cm, angle=0]{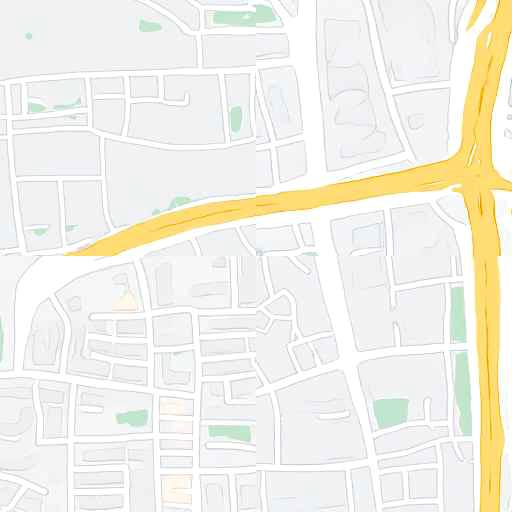}\hspace{-3mm}
					&\includegraphics[width=3.01cm, angle=0]{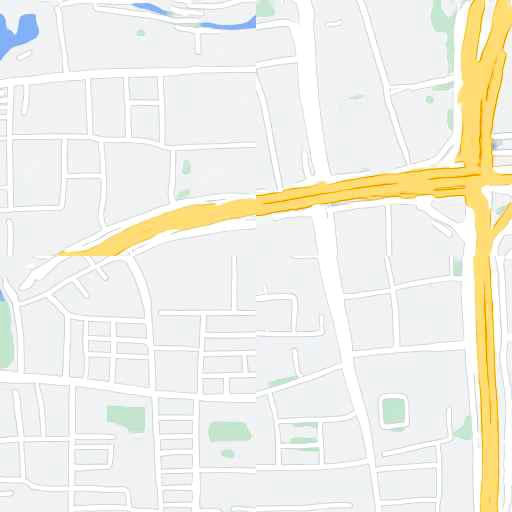}\hspace{-3mm}
					&\includegraphics[width=3.01cm, angle=0]{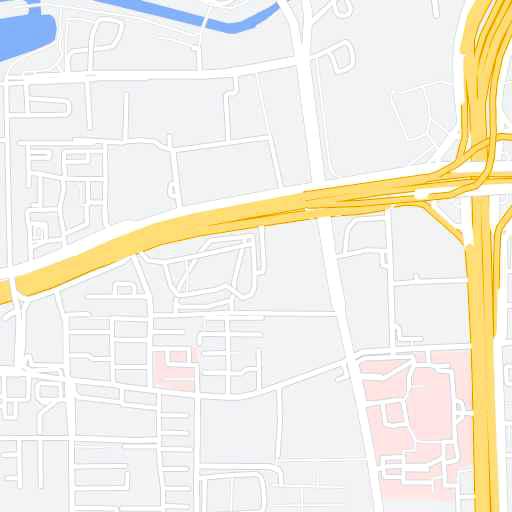}\hspace{-3mm}\quad
					\begin{sideways}\qquad $512\times 512$\end{sideways}
					\\
					\begin{sideways}\qquad 17-th\ level\end{sideways}
					\includegraphics[width=3.01cm, angle=0]{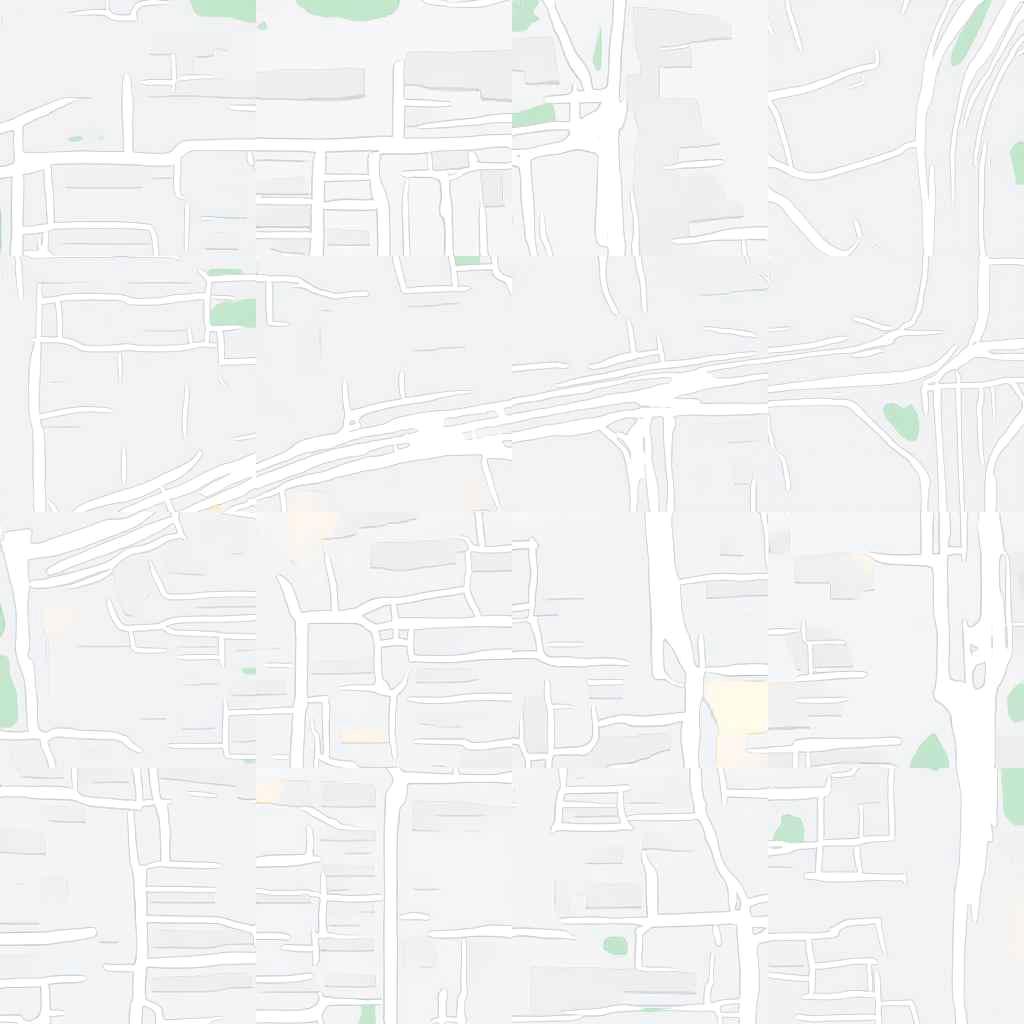}\hspace{-3mm}
					&\includegraphics[width=3.01cm, angle=0]{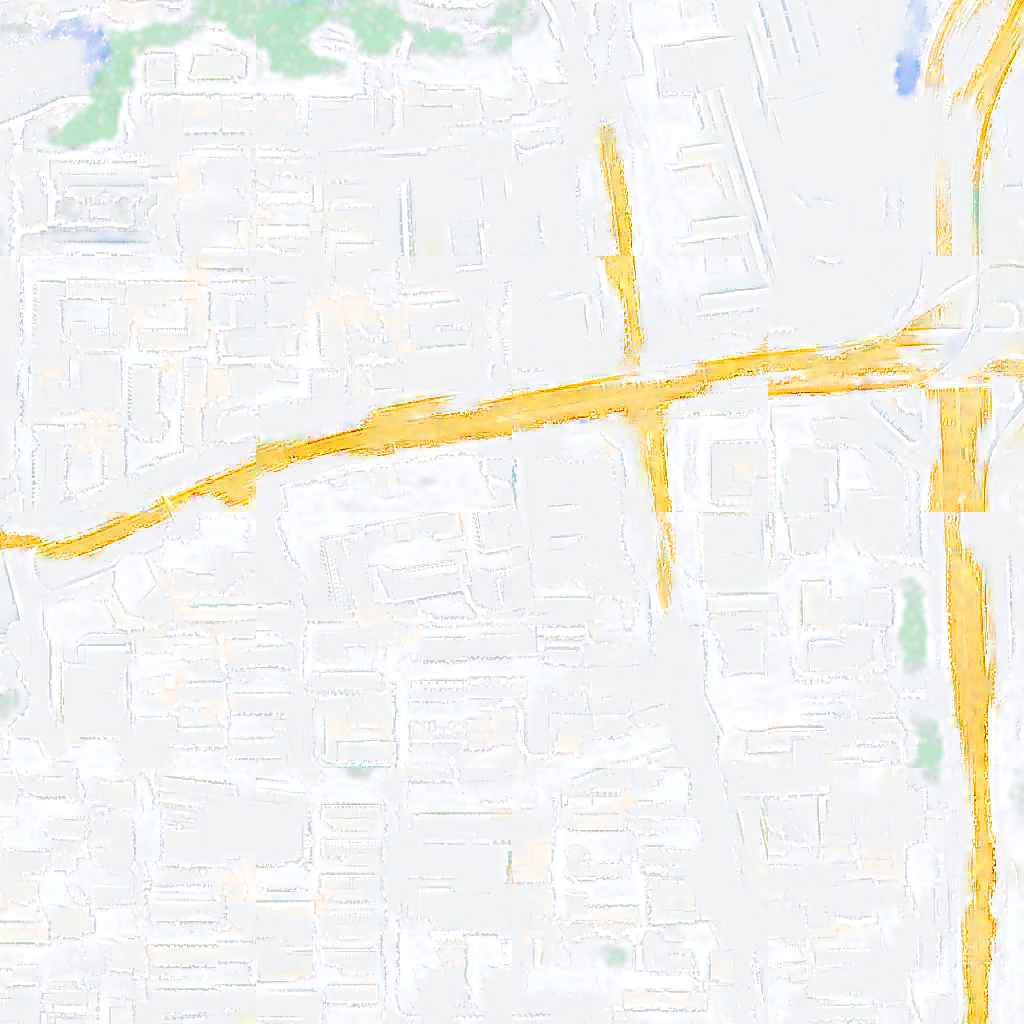}\hspace{-3mm}
					&\includegraphics[width=3.01cm, angle=0]{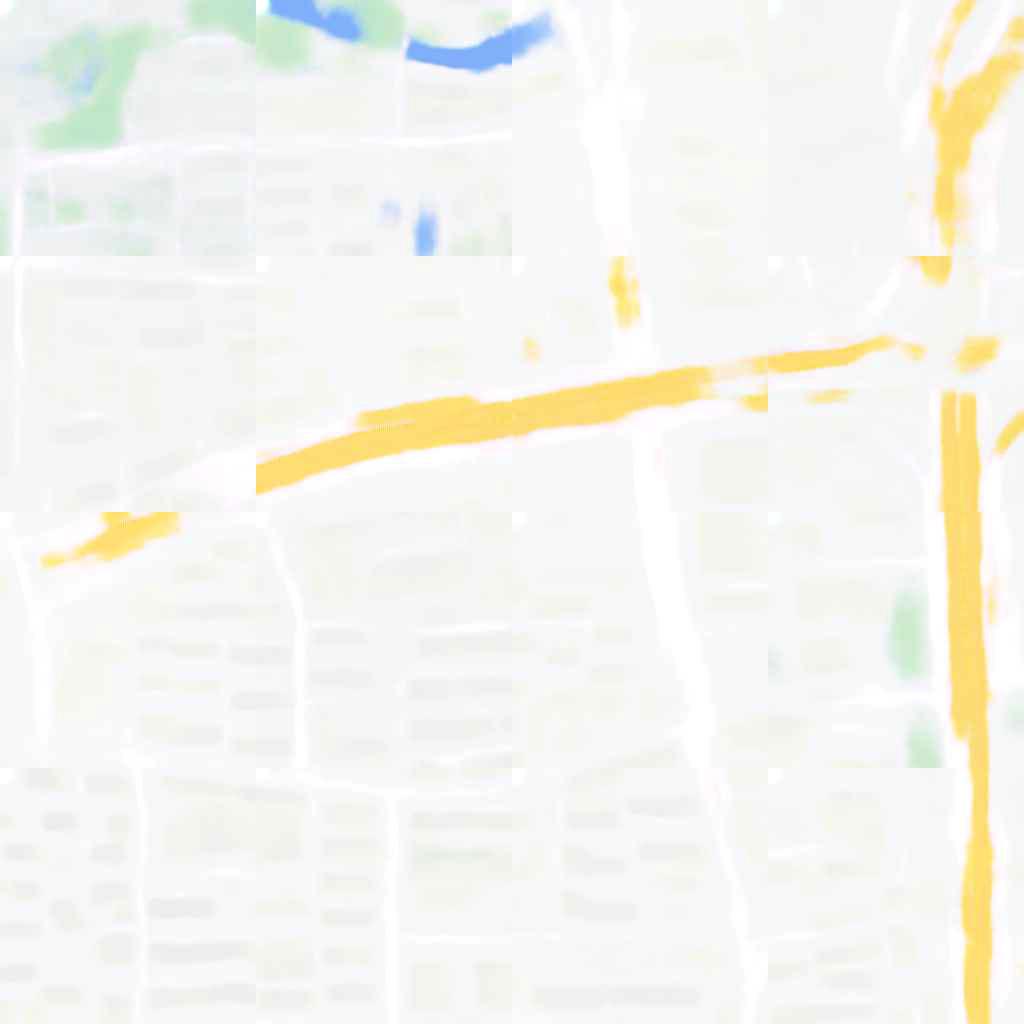}\hspace{-3mm}
					&\includegraphics[width=3.01cm, angle=0]{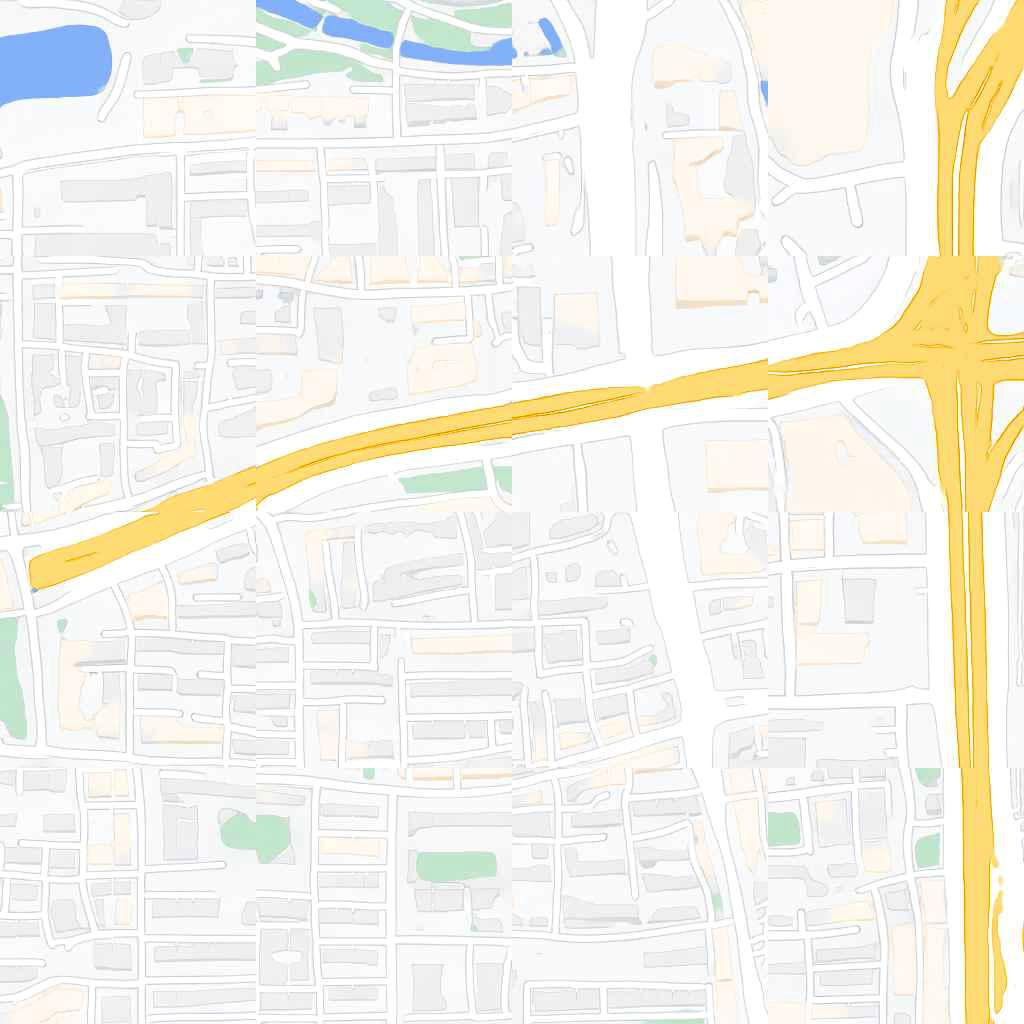}\hspace{-3mm}
					&\includegraphics[width=3.01cm, angle=0]{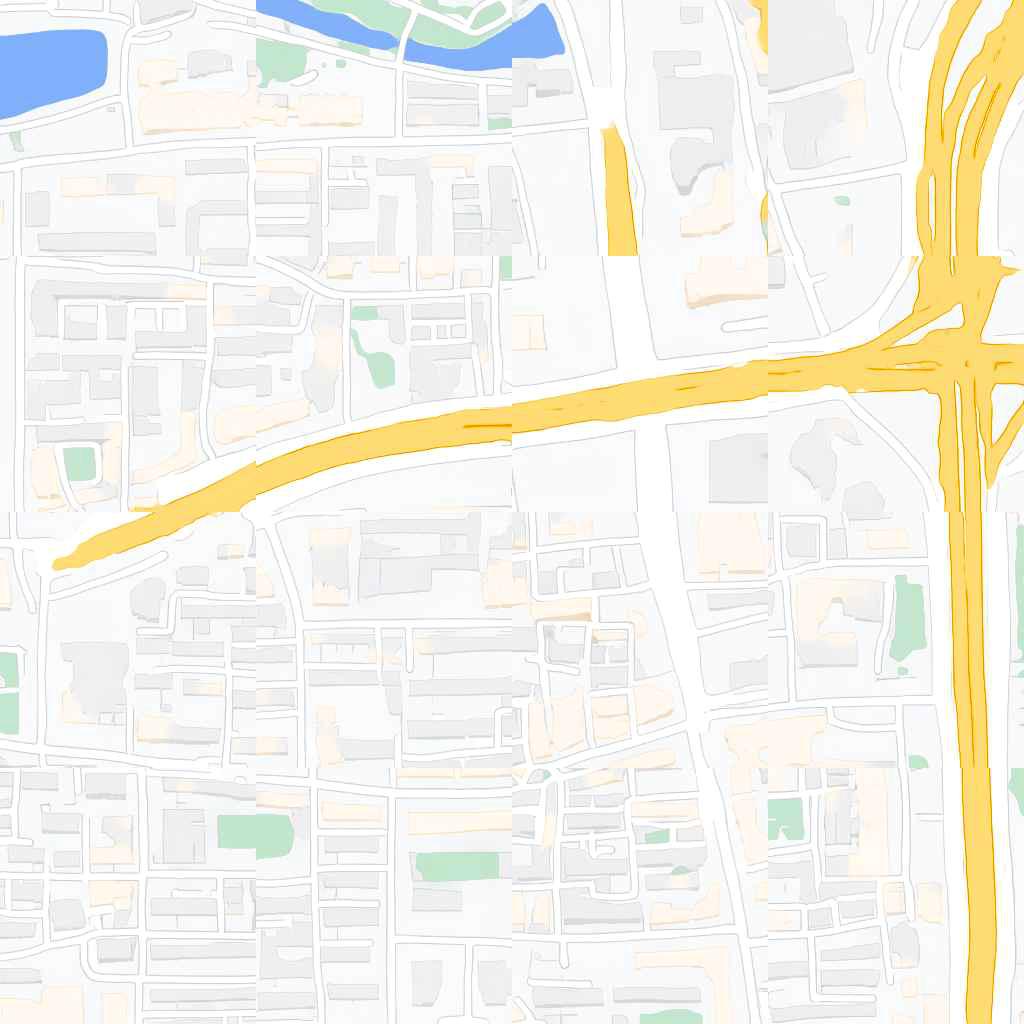}\hspace{-3mm}
					&\includegraphics[width=3.01cm, angle=0]{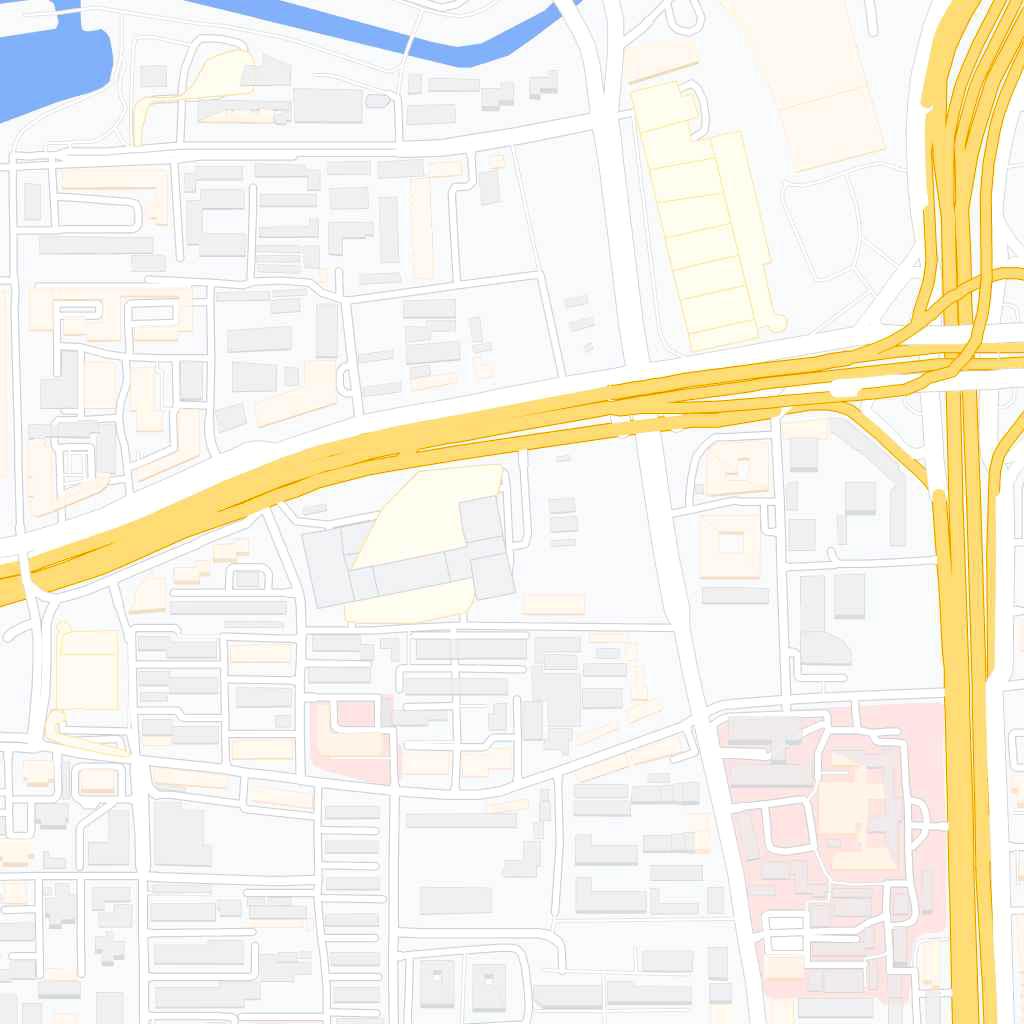}\hspace{-3mm}\quad
					\begin{sideways}\qquad $1024\times 1024$\end{sideways}
					\\
					\begin{sideways}\qquad 18-th\ level\end{sideways}
					\includegraphics[width=3.01cm, angle=0]{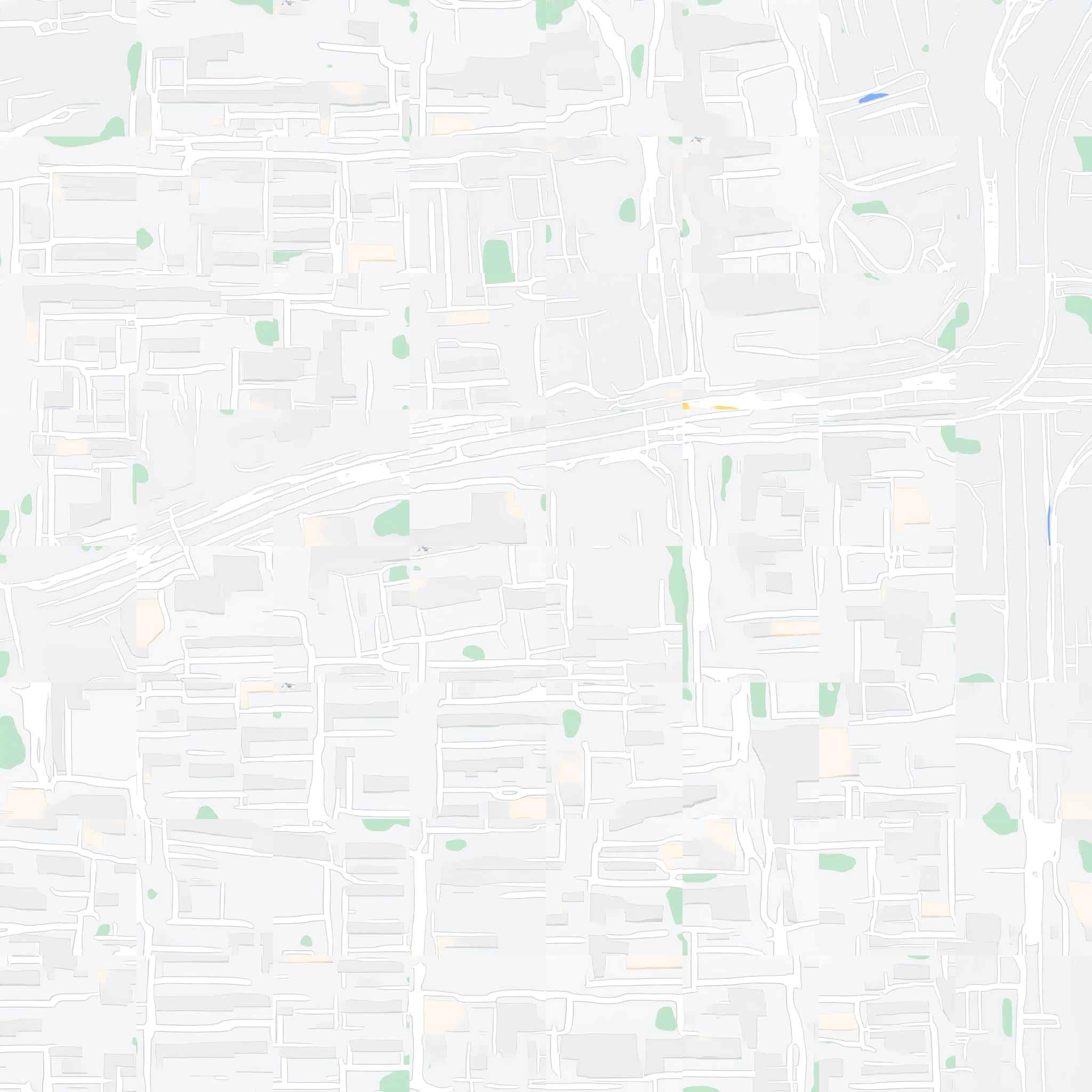}\hspace{-3mm}
					&\includegraphics[width=3.01cm, angle=0]{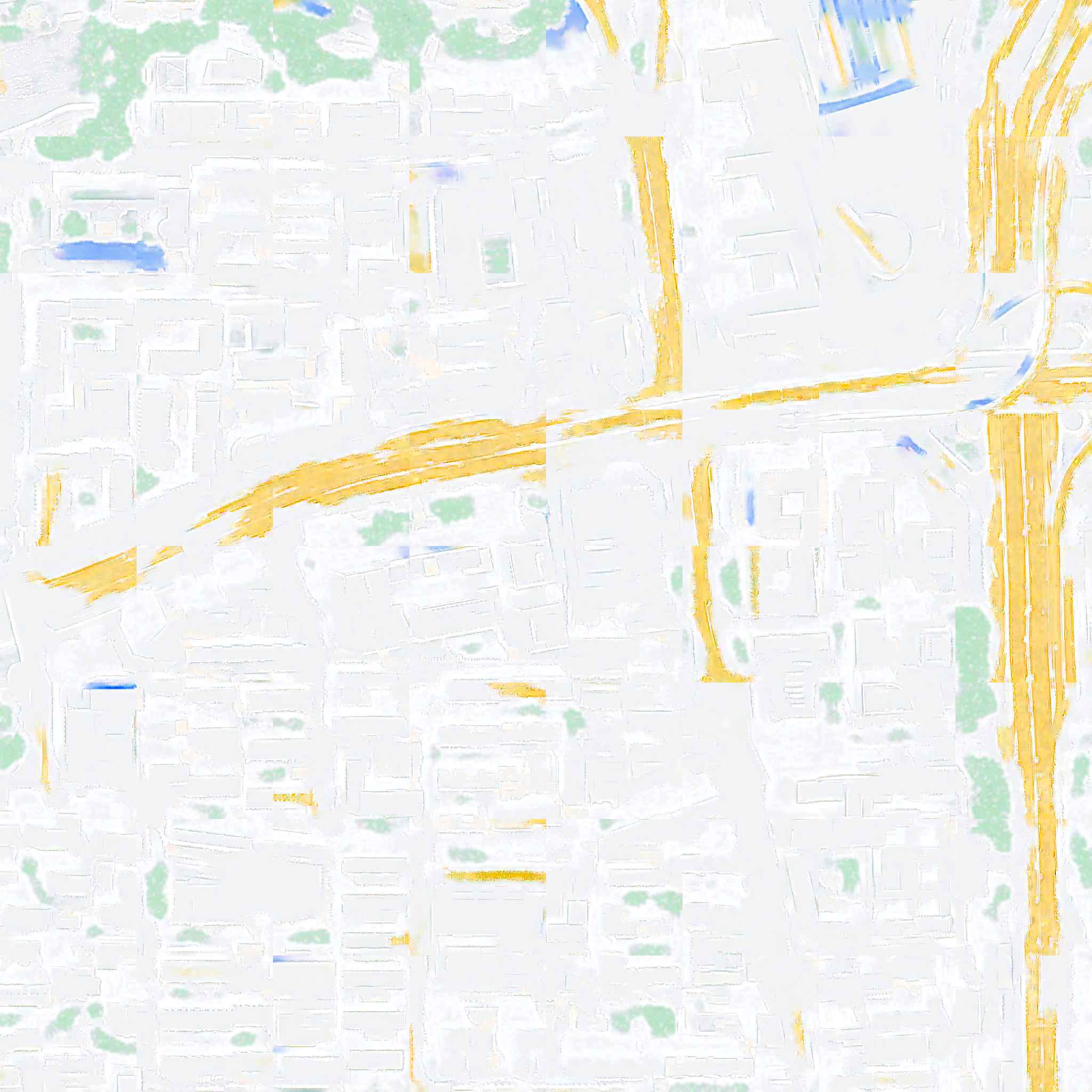}\hspace{-3mm}
					&\includegraphics[width=3.01cm, angle=0]{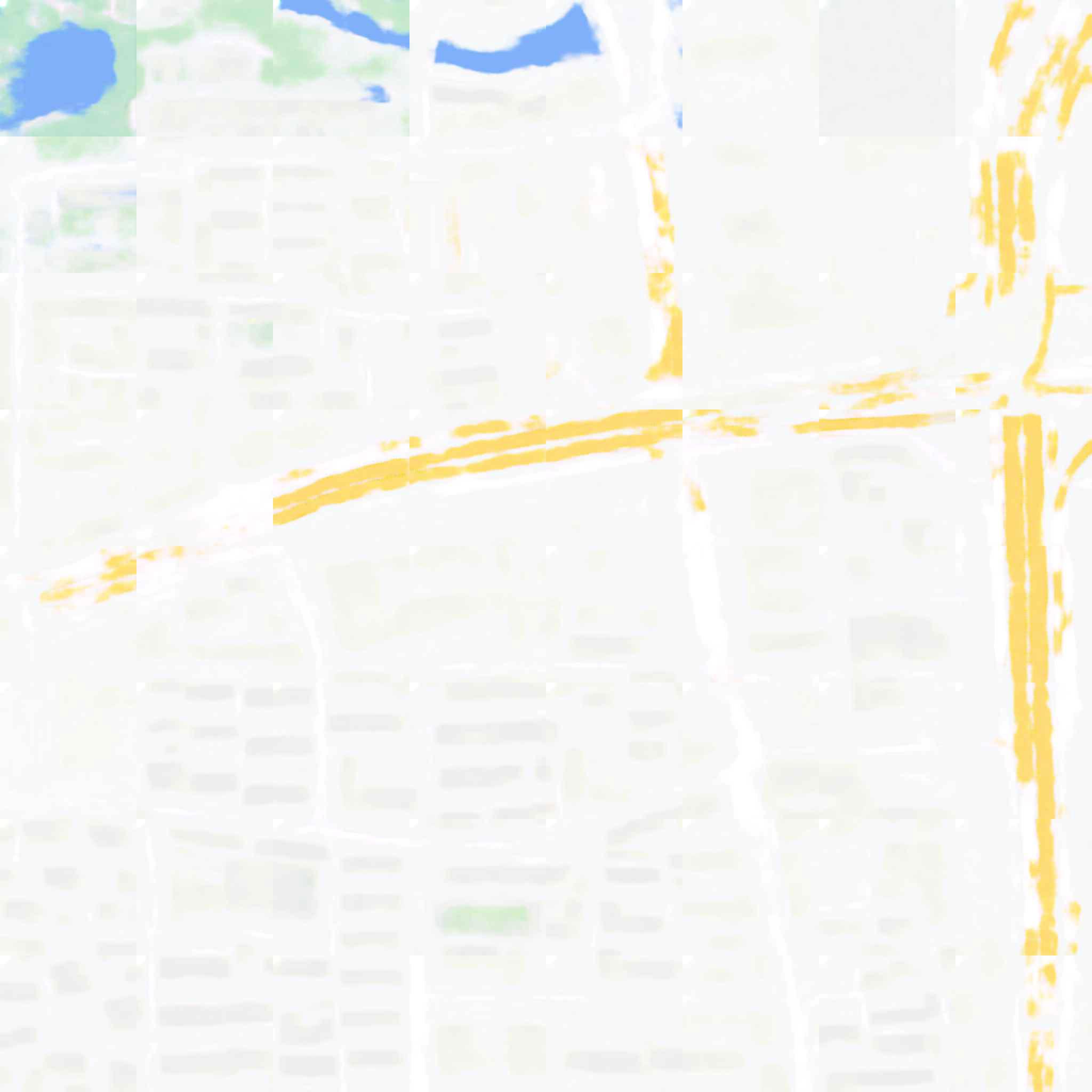}\hspace{-3mm}
					&\includegraphics[width=3.01cm, angle=0]{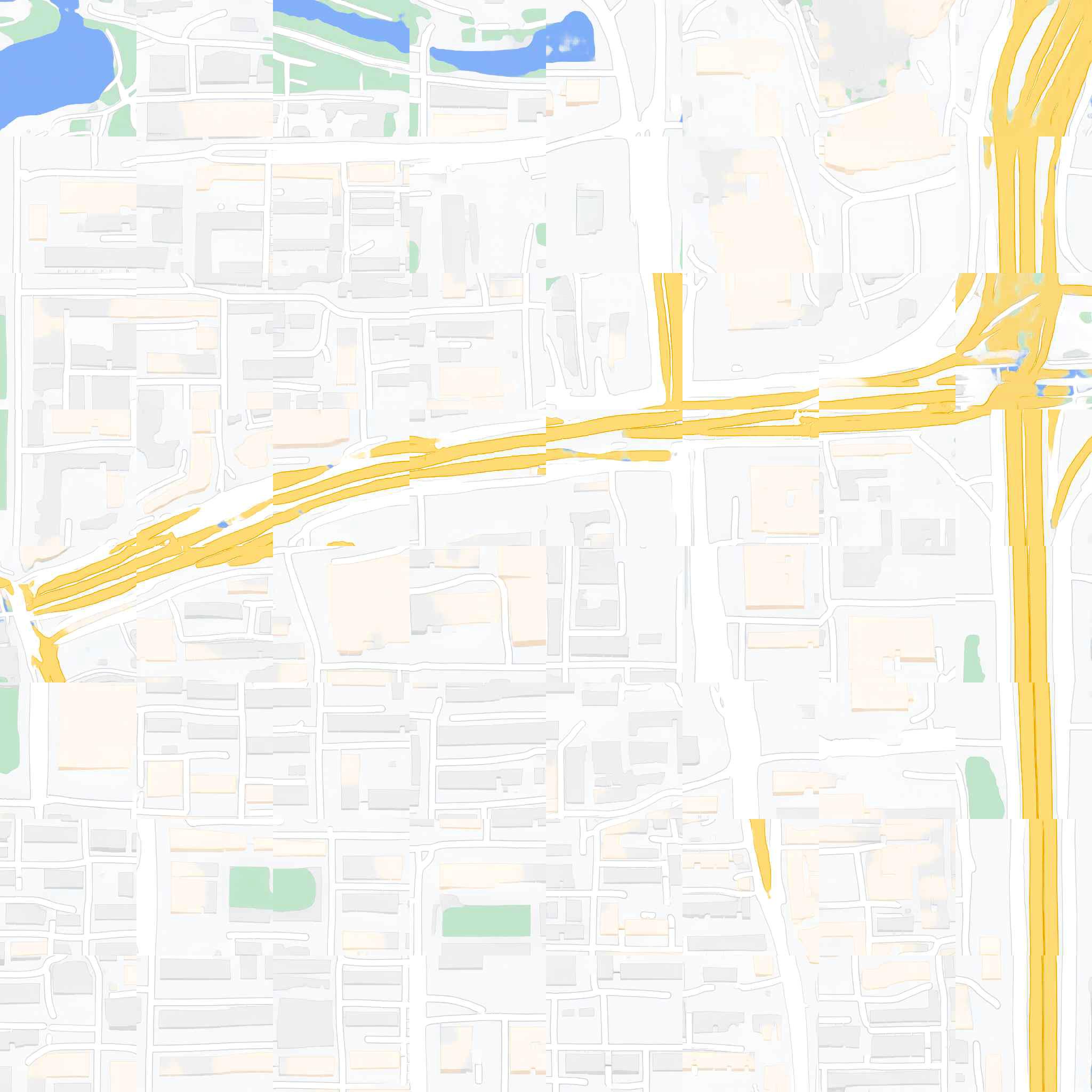}\hspace{-3mm}
					&\includegraphics[width=3.01cm, angle=0]{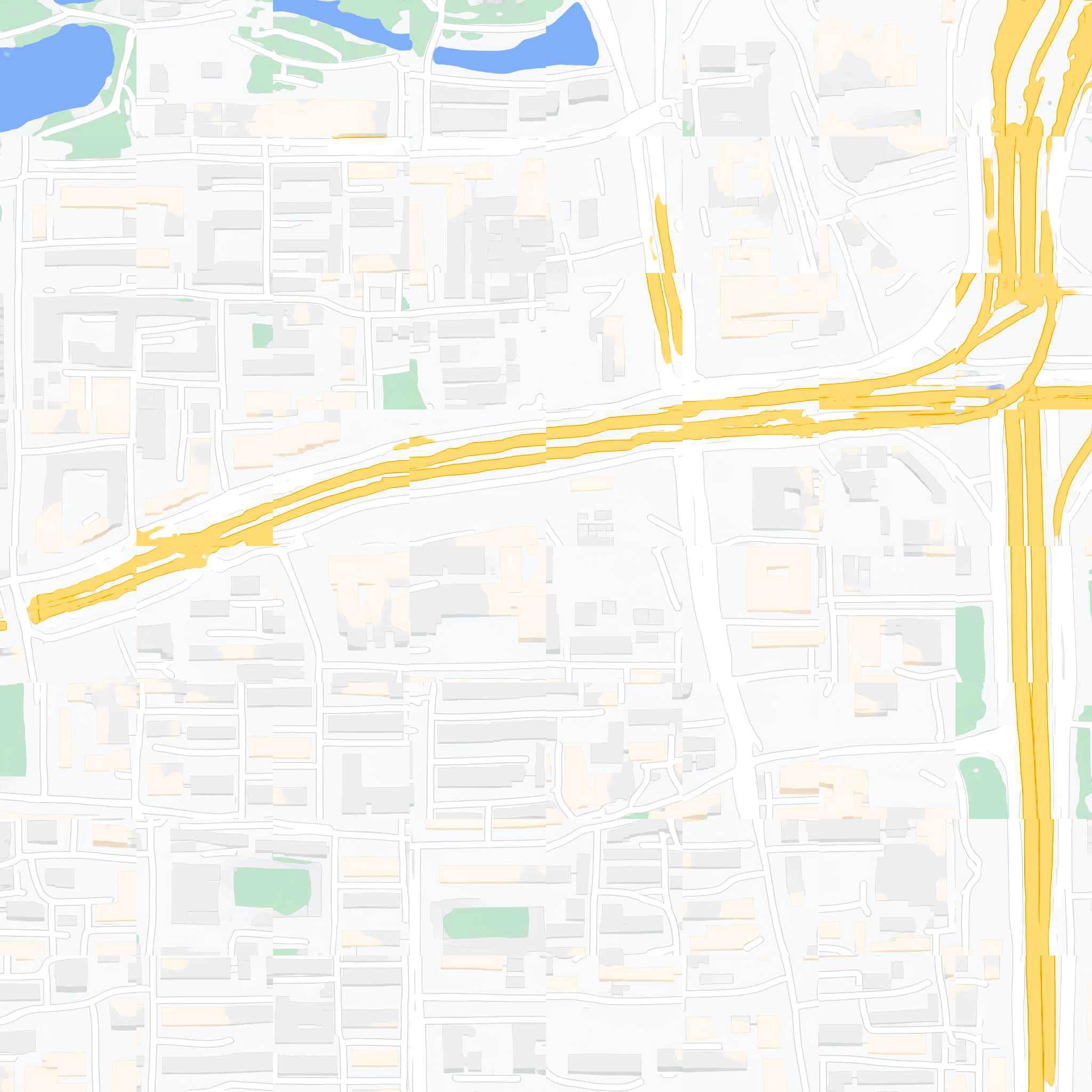}\hspace{-3mm}
					&\includegraphics[width=3.01cm, angle=0]{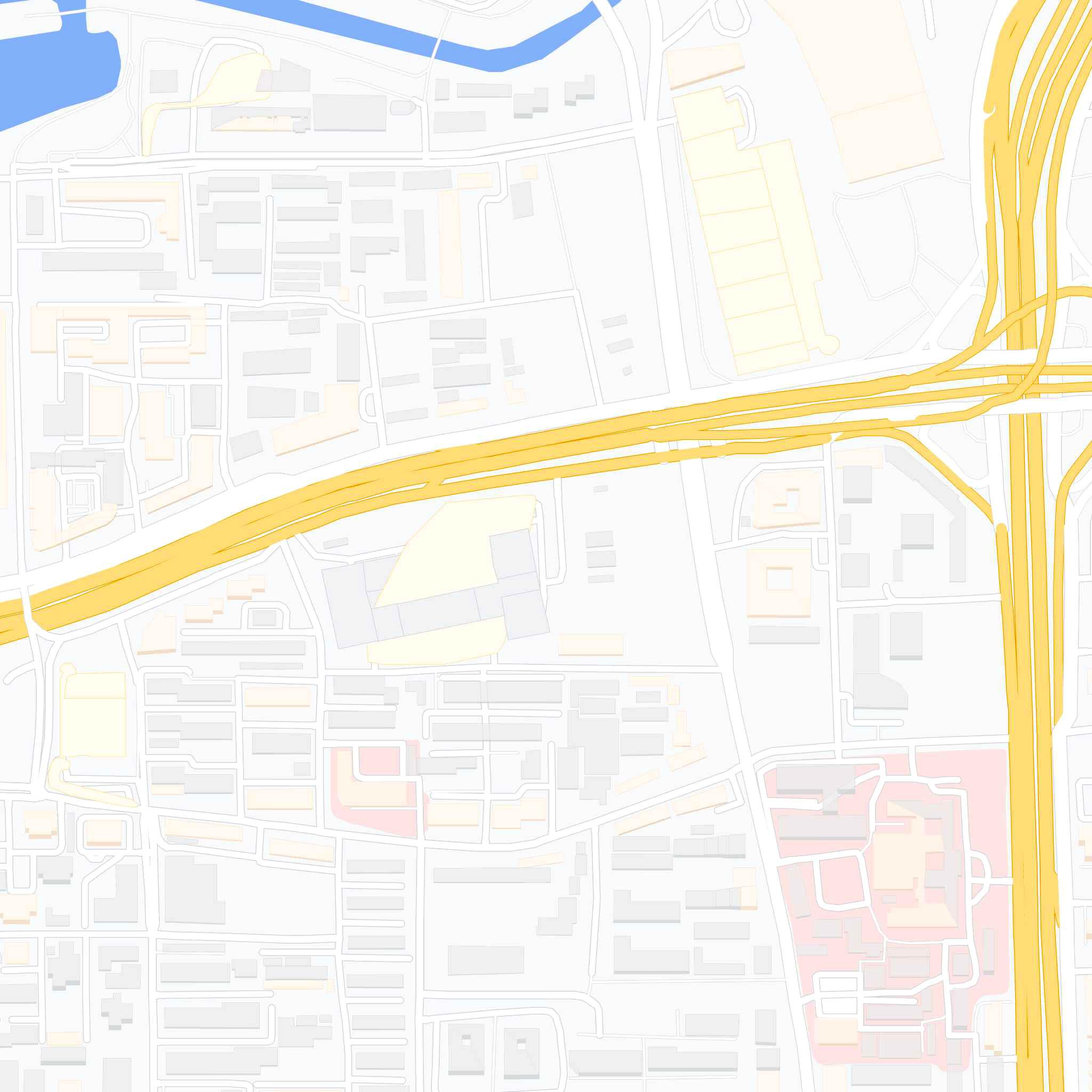}\hspace{-3mm}\quad
					\begin{sideways}\qquad $2048\times 2048$\end{sideways}
					\\
					%\fbox{\rule{0pt}{2in} \rule{.9\linewidth}{0pt}}
					(g) TSIT \cite{tsit}& (h) LPTN \cite{lptn} & (i) SMAPGAN \cite{smapgan}
					& (j) CreativeGAN \cite{fuying} & (k) Ours
					& (l) GT\\

			\end{tabular}}
		\end{center}
		\vspace{-0mm}
		\caption{Visualized results of MLMG-CN generated by our method and counterparts. 
			%			\linwei{scale the size}.
		}
		%		\vspace{+2mm}
		\vspace{+2mm}
		\label{fig:visual2}
	\end{figure*}
	%%%%%%%%%%%%%%%%%%%%%%%%%%%%%%%%%%%
	
	\section{Experiment}
	The proposed method is systematically evaluated on our MLMG dataset.
	In this section, we first provide our evaluation metrics and experimental details.
	Then, we compare and evaluate the existing methods.
	Subsequently, we perform ablation experiments to demonstrate the role of each component of the model and analyze the generated results.
	Finally, we analyze the results of the RS based single-level map generation to demonstrate the generalizability of our method.
	\subsection{Evaluation Metrics}
	To quantitatively evaluate the generative effect of the model, we use Fr{\'e}chet Inception Distance (FID)\cite{FID}, Kernel Maximum Mean Discrepancy (KMMD)\cite{KMMD} and Wasserstein Distance (WD)\cite{WassersteinGAN} as metrics.
	These metrics are often used to evaluate GAN generation results and these metrics work well in terms of discriminability, robustness, and efficiency\cite{metric_evaluation}.
	
	In addition, we also use the classical evaluation metric, Peak Signal to Noise Ratio (PSNR)\cite{PSNR}, as one of our metrics. 
	Some researchers\cite{srgan} have found that this metric does not match the visuals, but it still has a certain reference value for ablation experiments.
	%	However, it still have a certain reference value, such as for ablation experiments, images with small visual gaps, etc.
	The lower FID, KMMD, WD, and higher PSNR indicate better results.

	%%%%%%%%%%%%%%%%%%%%%%%%%%%%
	
	\begin{table*}[tb]
		\begin{center}
			
			\caption{Quantitative results of our method on MLMG-US dataset for ablation study.}
			\label{tab:ablations1}
			\scalebox{1.1}{
				\begin{tabular}{c|c|c|c|c|c|c|c|c|c}
					\hline
					\multirow{2}{*}{Level} & \multirow{2}{*}{Baseline}  &
					\multirow{2}{*}{+Level Classifier}  &
					\multirow{2}{*}{+ME Generator}  &
					\multicolumn{2}{c|}{+MCF Generator} & 
					\multirow{2}{*}{FID$\downarrow$}& \multirow{2}{*}{KMMD$\downarrow$}& \multirow{2}{*}{WD$\downarrow$}&
					\multirow{2}{*}{PSNR$\uparrow$}  \\
					
					\cline{5-6} 
					&  &  & &w/o $(k-1)$-th &w/ $(k-1)$-th &&& \\	
					\hline
					\multirow{5}{*}{Avg.}
					&$\surd$ & $\times$ & $\times$ & $\times$& $\times$  & 195.48 & 0.28525 & 12.342 & 23.044  \\
					\cline{2-10} 
					&$\surd$ & $\surd$& $\times$ & $\times$& $\times$  & 188.65 & 0.28144 & 12.250 & 23.104  \\
					\cline{2-10} 
					&$\surd$ & $\surd$ & $\surd$ & $\times$& $\times$  & 160.08 & 0.20580 & 10.815 & 23.654 \\
					\cline{2-10} 
					&$\surd$ & $\surd$&  $\surd$ &  $\surd$& $\times$  & 135.72 & 0.18697 & 10.414 & 23.747 \\
					\cline{2-10}
					&$\surd$ & $\surd$&  $\surd$ &  $\times$& $\surd$  & \bf{134.05} & \bf{0.18593} & \bf{10.292} & \bf{23.876} \\
					\hline
			\end{tabular}}
		\end{center}
		\vspace{3mm}
		
		\vspace{-1mm}
		
	\end{table*}
	%%%%%%%%%%%%%%%%%%%%%%%%%%%%

	%%%%%%%%%%%%%%%%%%%%%%%%%%%%%%%%%%%
	\begin{figure*}[tb]
		\begin{center}
			\scalebox{0.78}{
				\begin{tabular}{ccccccccccc}
					\begin{sideways}\qquad 15-th\ level\end{sideways}
					\includegraphics[width=3.01cm, angle=0]{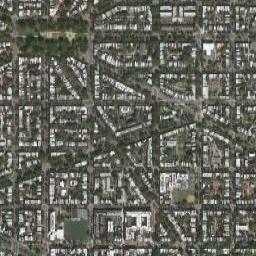}\hspace{-3mm}
					&\includegraphics[width=3.01cm, angle=0]{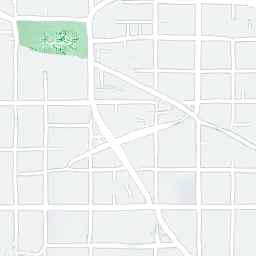}\hspace{-3mm}
					&\includegraphics[width=3.01cm, angle=0]{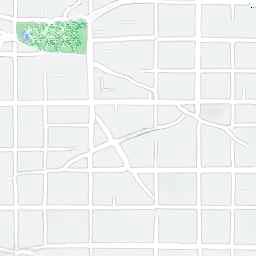}\hspace{-3mm}
					&\includegraphics[width=3.01cm, angle=0]{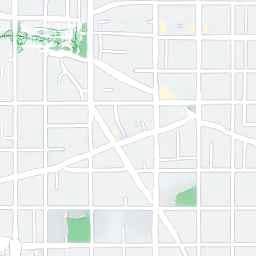}\hspace{-3mm}
					&\includegraphics[width=3.01cm, angle=0]{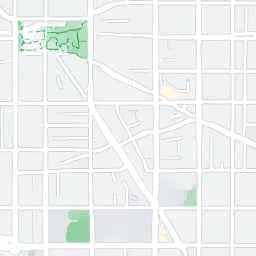}\hspace{-3mm}
					&\includegraphics[width=3.01cm, angle=0]{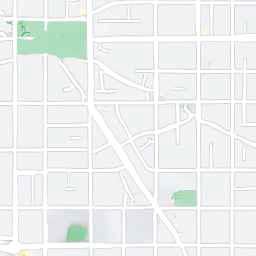}\hspace{-3mm}
					&\includegraphics[width=3.01cm, angle=0]{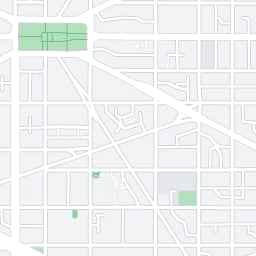}
					\begin{sideways}\qquad $256\times 256$\end{sideways}
					\\
					\begin{sideways}\qquad 16-th\ level\end{sideways}
					\includegraphics[width=3.01cm, angle=0]{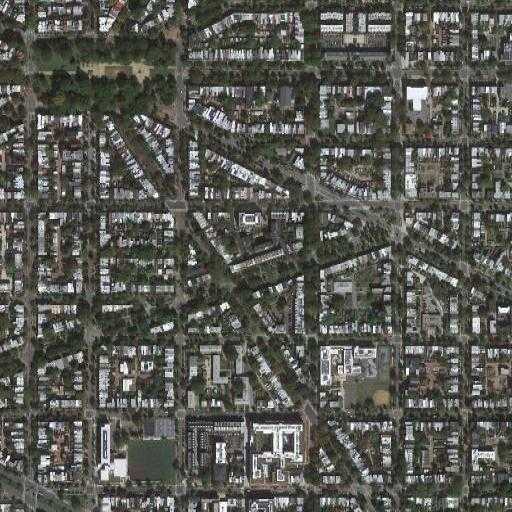}\hspace{-3mm}
					&\includegraphics[width=3.01cm, angle=0]{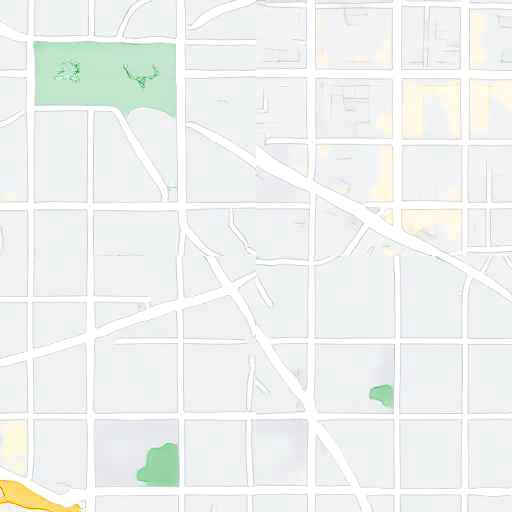}\hspace{-3mm}
					&\includegraphics[width=3.01cm, angle=0]{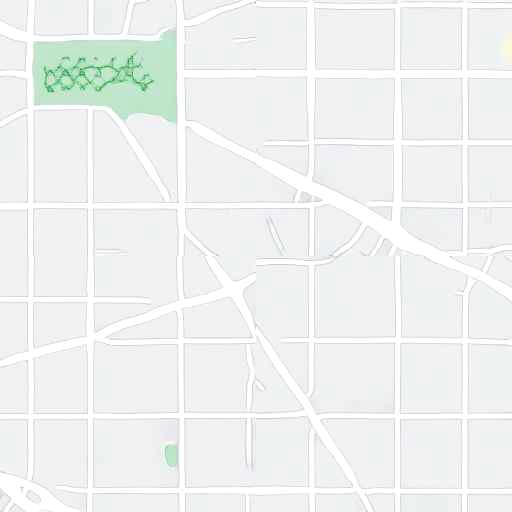}\hspace{-3mm}
					&\includegraphics[width=3.01cm, angle=0]{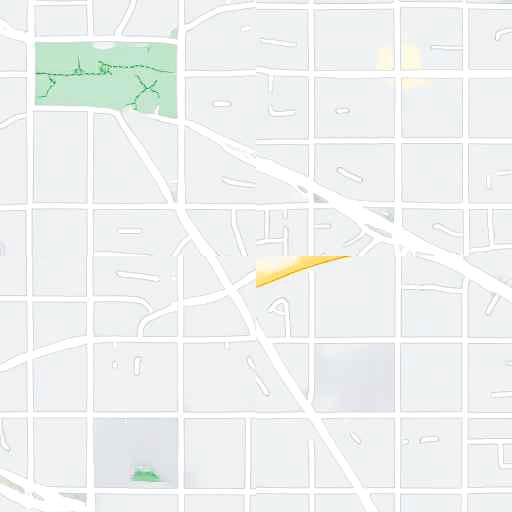}\hspace{-3mm}
					&\includegraphics[width=3.01cm, angle=0]{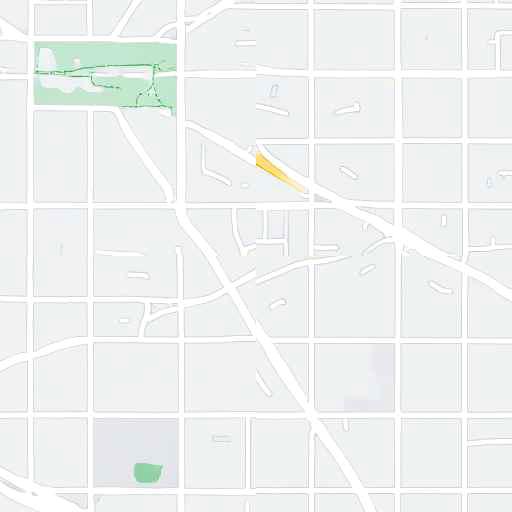}\hspace{-3mm}
					&\includegraphics[width=3.01cm, angle=0]{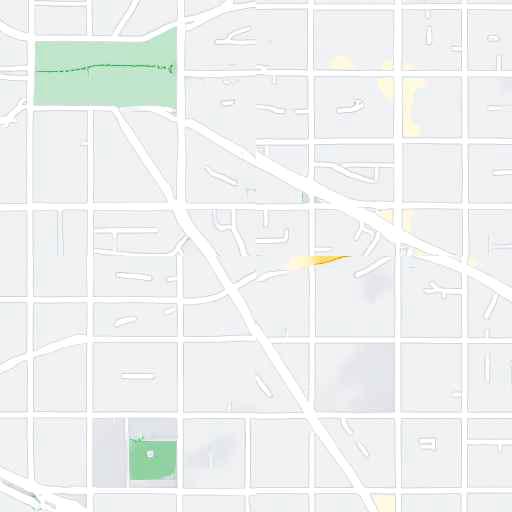}\hspace{-3mm}
					&\includegraphics[width=3.01cm, angle=0]{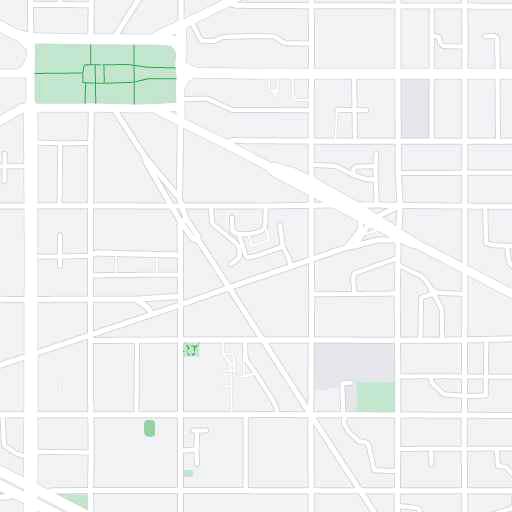}
					\begin{sideways}\qquad $512\times 512$\end{sideways}
					\\
					\begin{sideways}\qquad 17-th\ level\end{sideways}
					\includegraphics[width=3.01cm, angle=0]{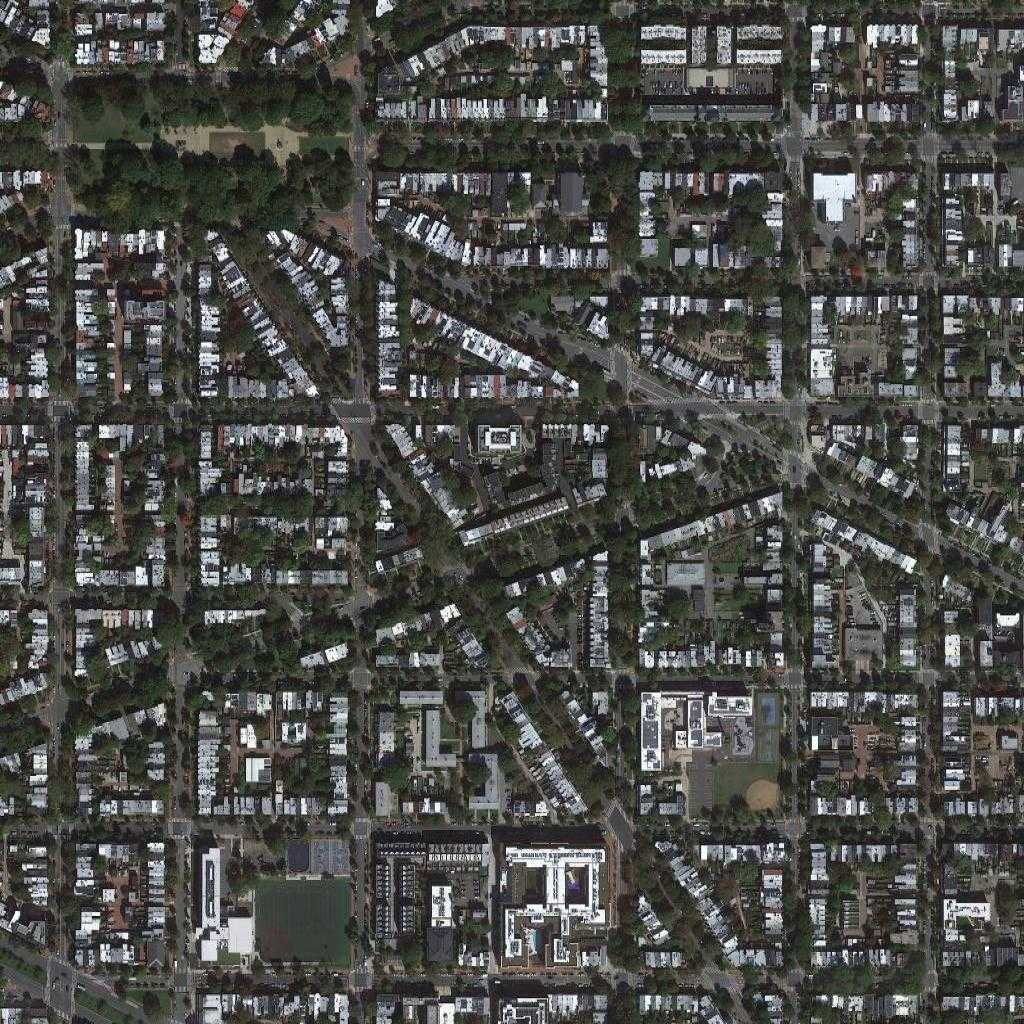}\hspace{-3mm}
					&\includegraphics[width=3.01cm, angle=0]{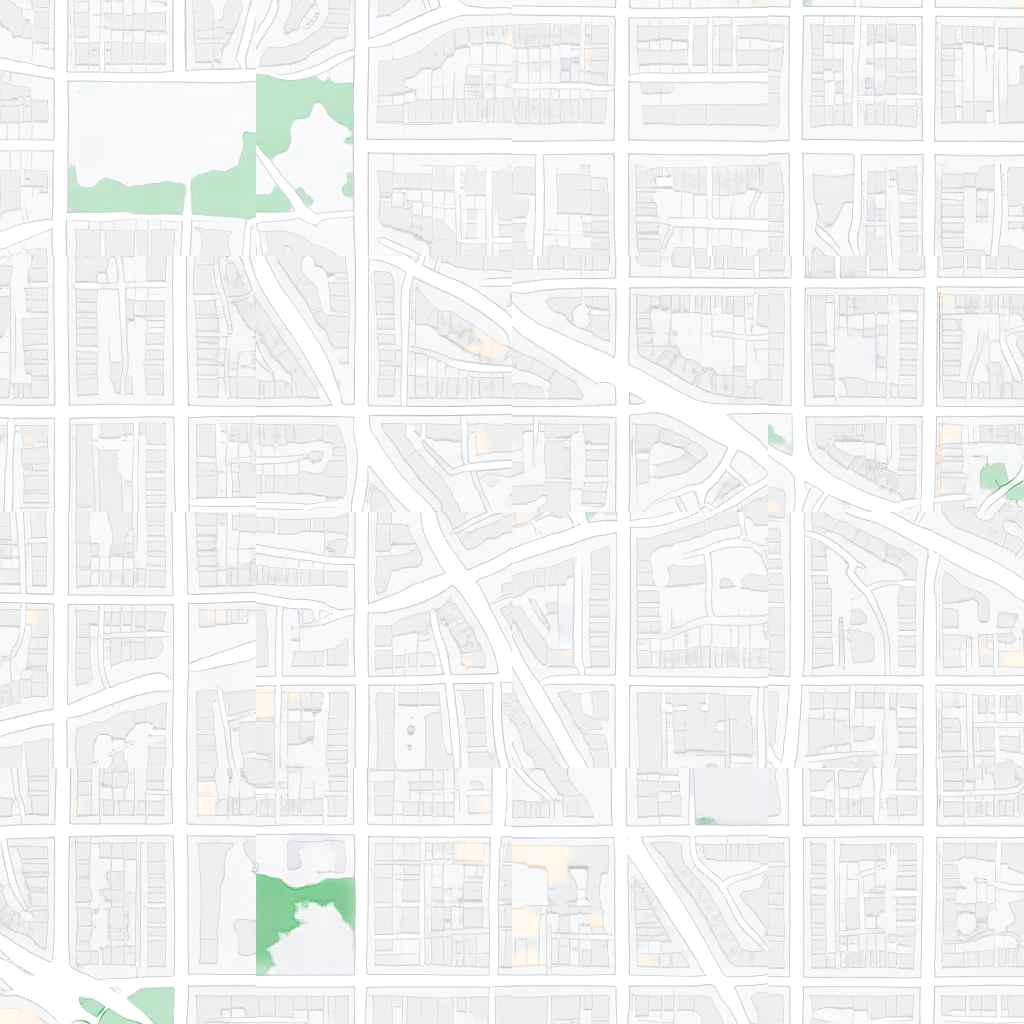}\hspace{-3mm}
					&\includegraphics[width=3.01cm, angle=0]{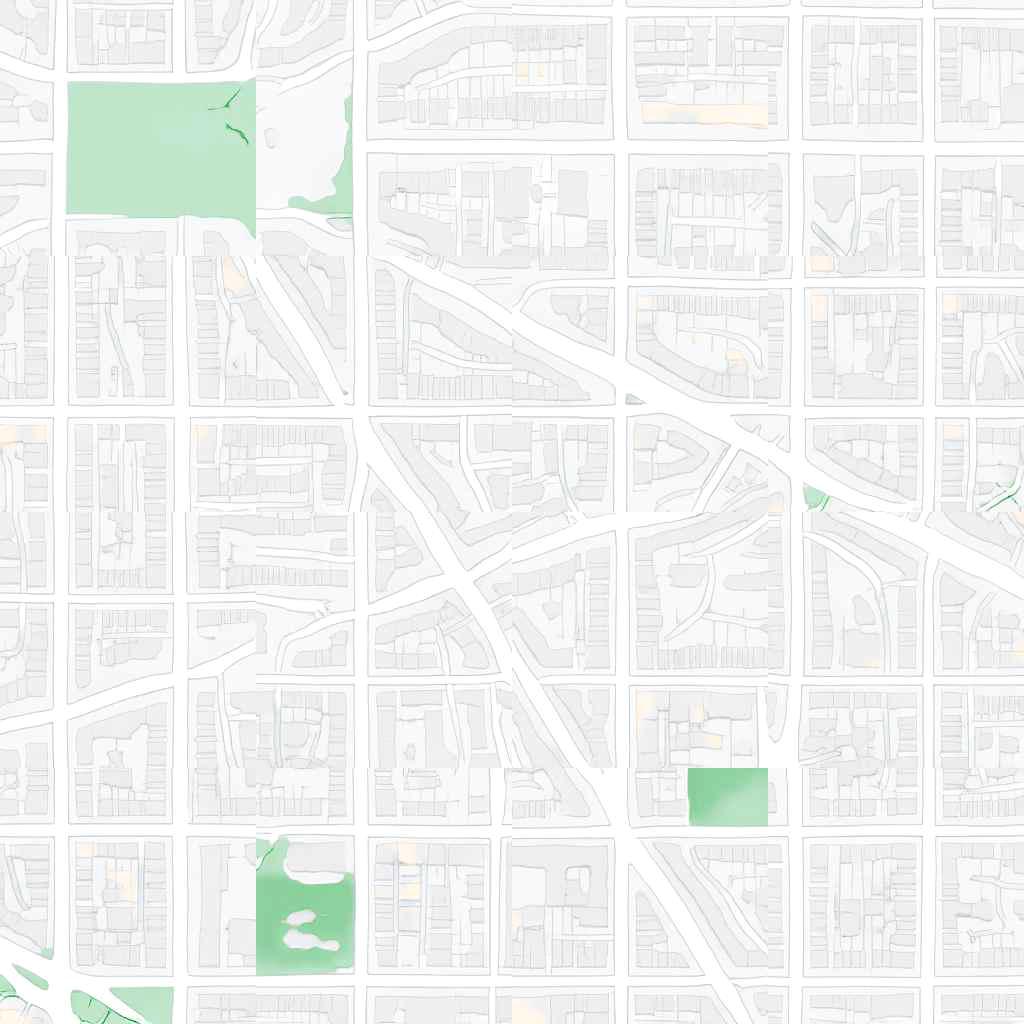}\hspace{-3mm}
					&\includegraphics[width=3.01cm, angle=0]{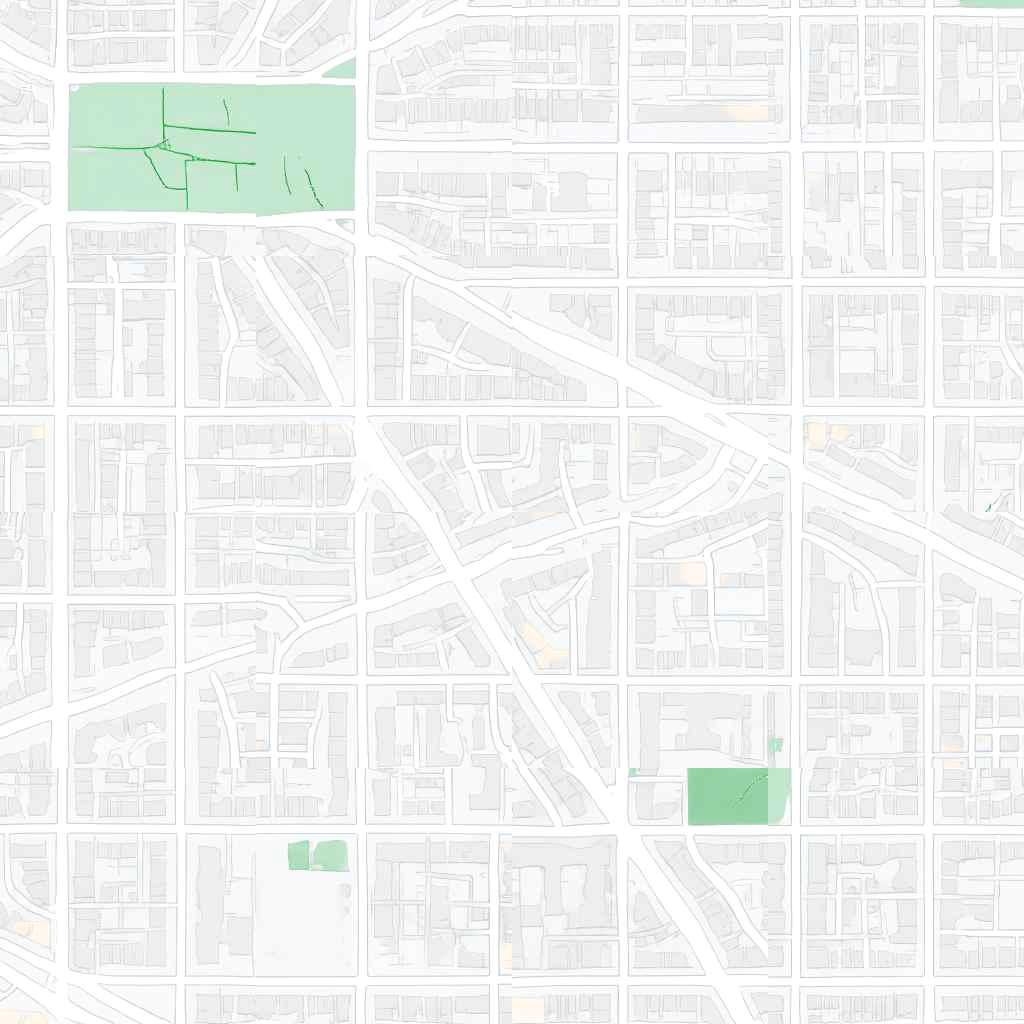}\hspace{-3mm}
					&\includegraphics[width=3.01cm, angle=0]{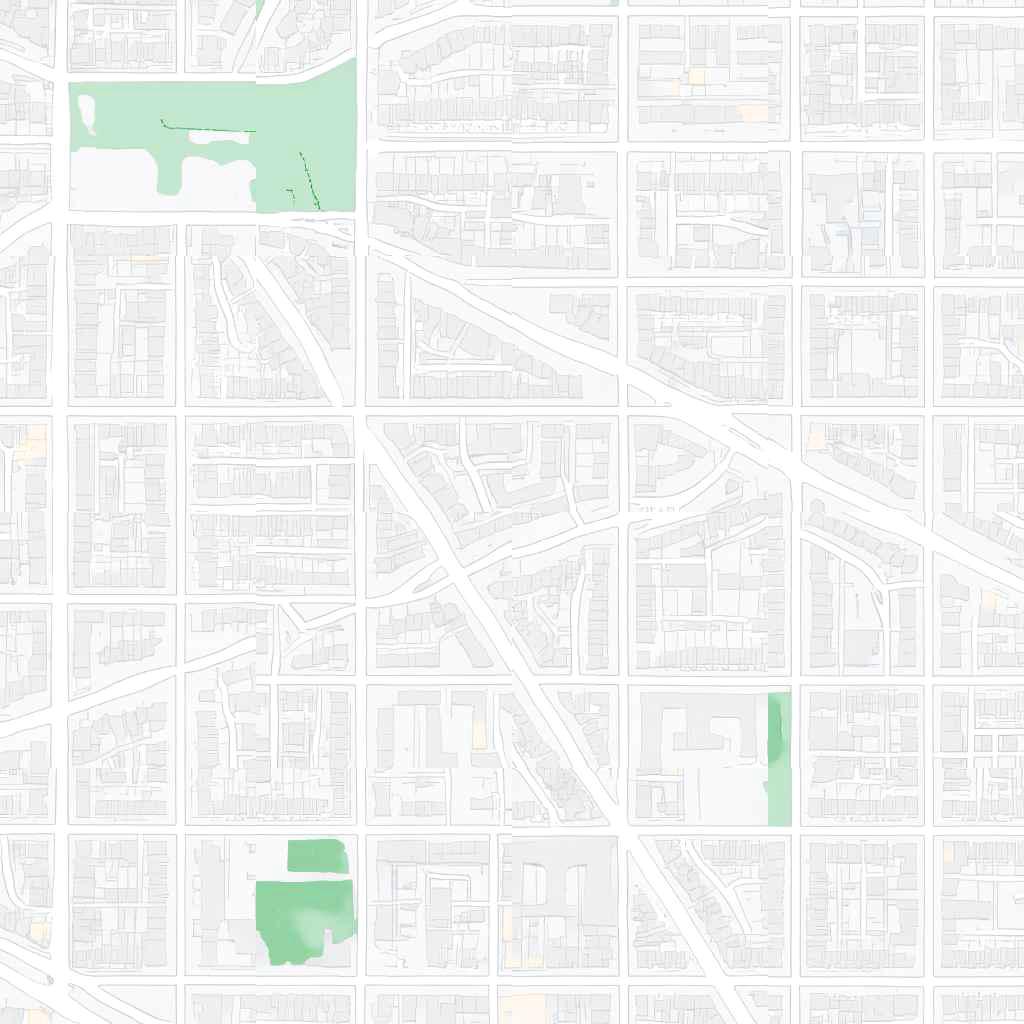}\hspace{-3mm}
					&\includegraphics[width=3.01cm, angle=0]{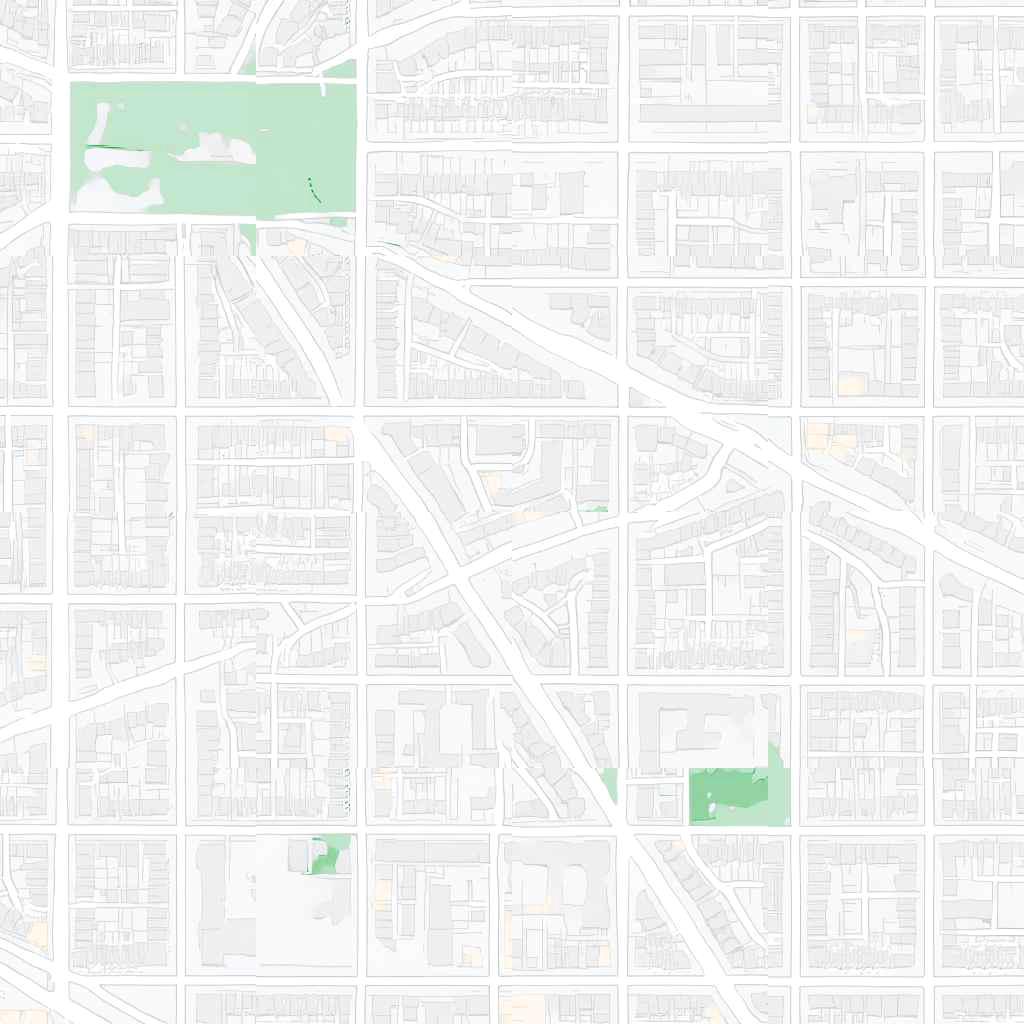}\hspace{-3mm}
					&\includegraphics[width=3.01cm, angle=0]{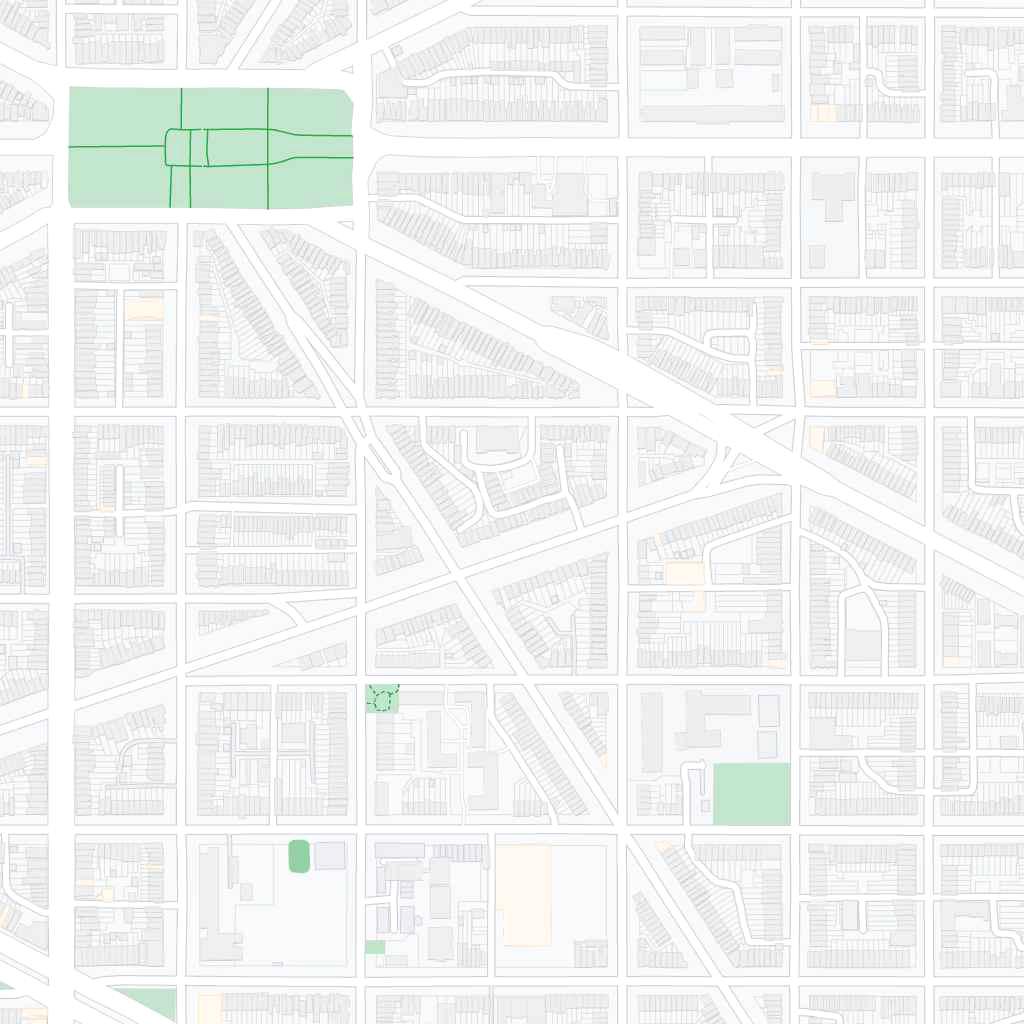}
					\begin{sideways}\qquad $1024\times 1024$\end{sideways}
					\\
					\begin{sideways}\qquad 18-th\ level\end{sideways}
					\includegraphics[width=3.01cm, angle=0]{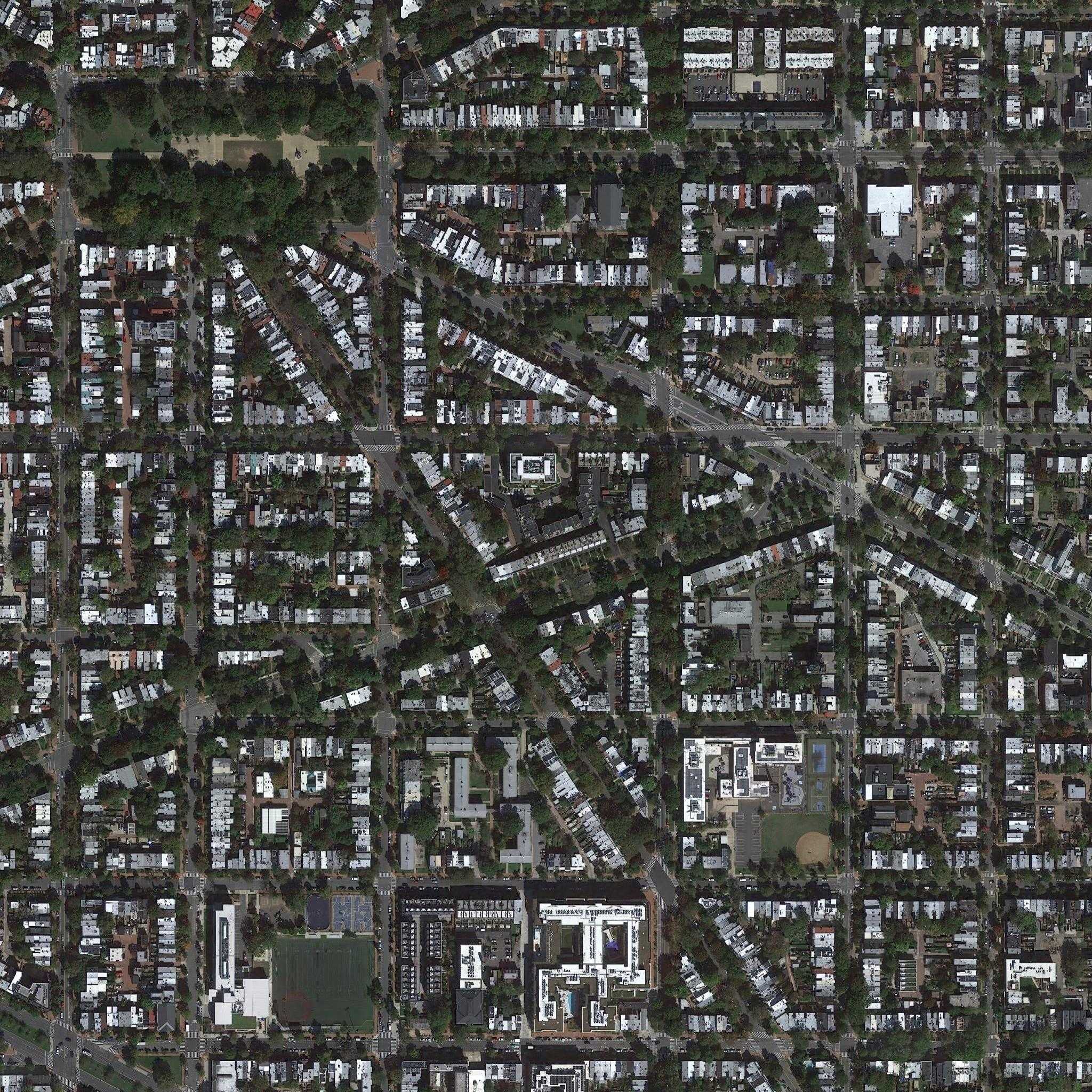}\hspace{-3mm}
					&\includegraphics[width=3.01cm, angle=0]{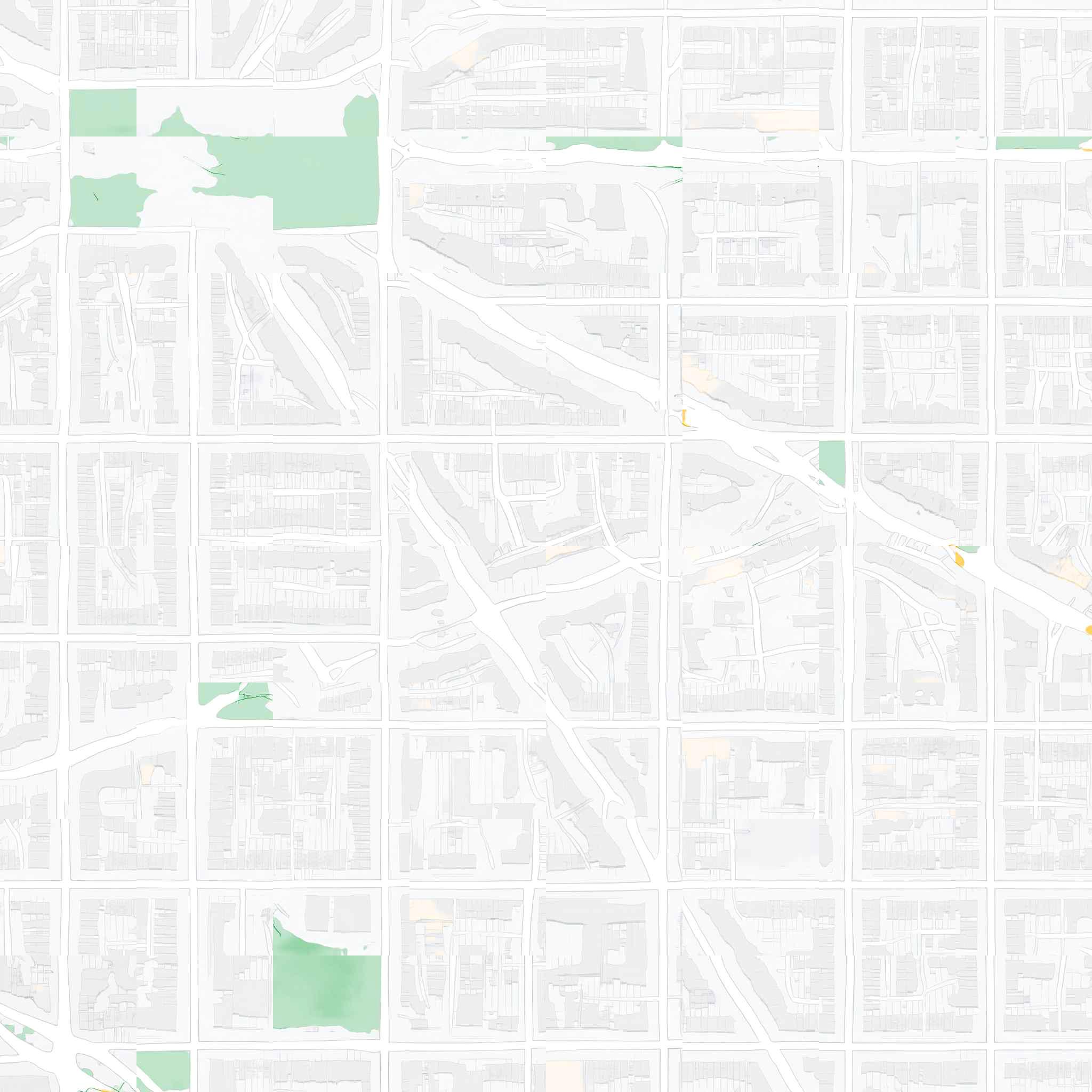}\hspace{-3mm}
					&\includegraphics[width=3.01cm, angle=0]{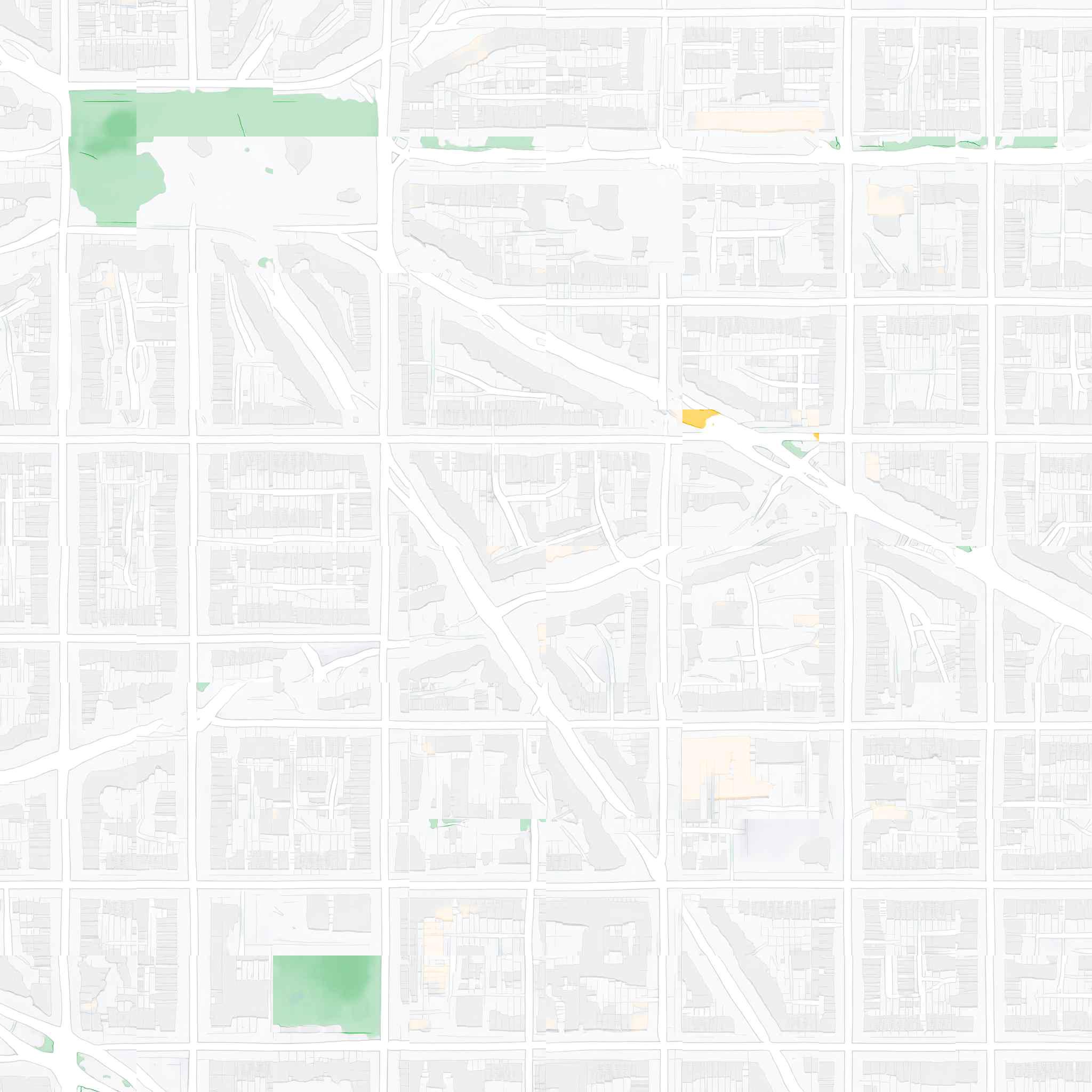}\hspace{-3mm}
					&\includegraphics[width=3.01cm, angle=0]{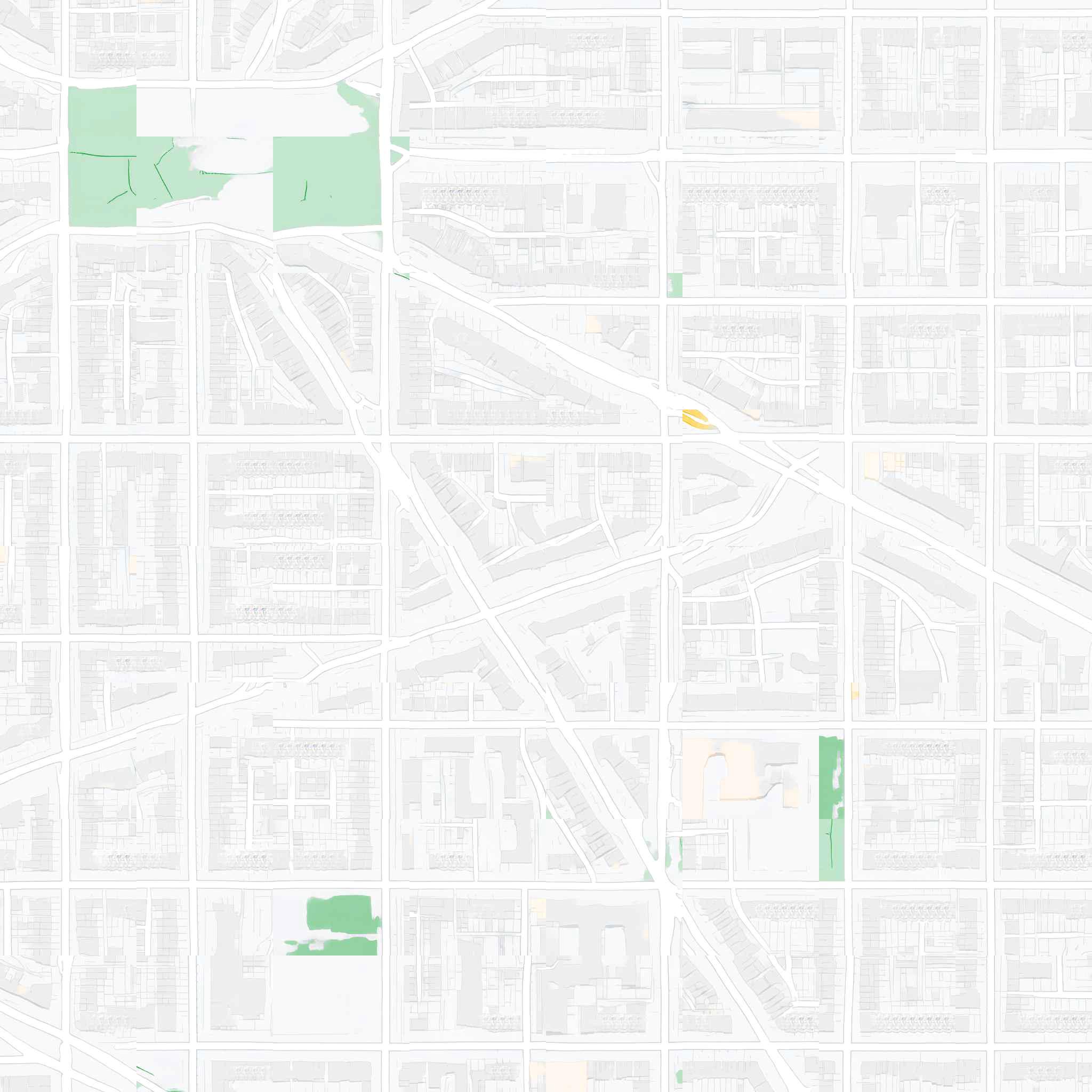}\hspace{-3mm}
					&\includegraphics[width=3.01cm, angle=0]{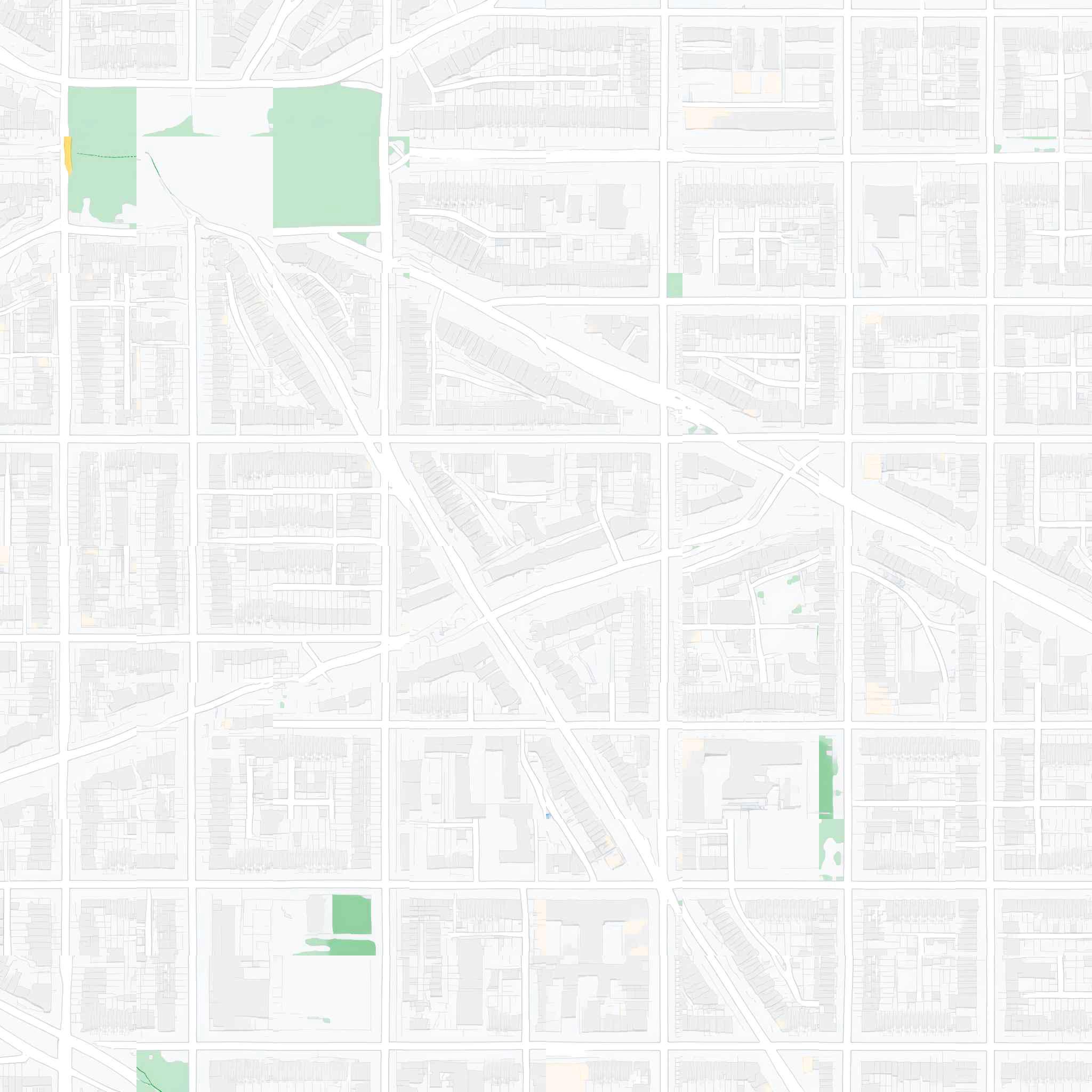}\hspace{-3mm}
					&\includegraphics[width=3.01cm, angle=0]{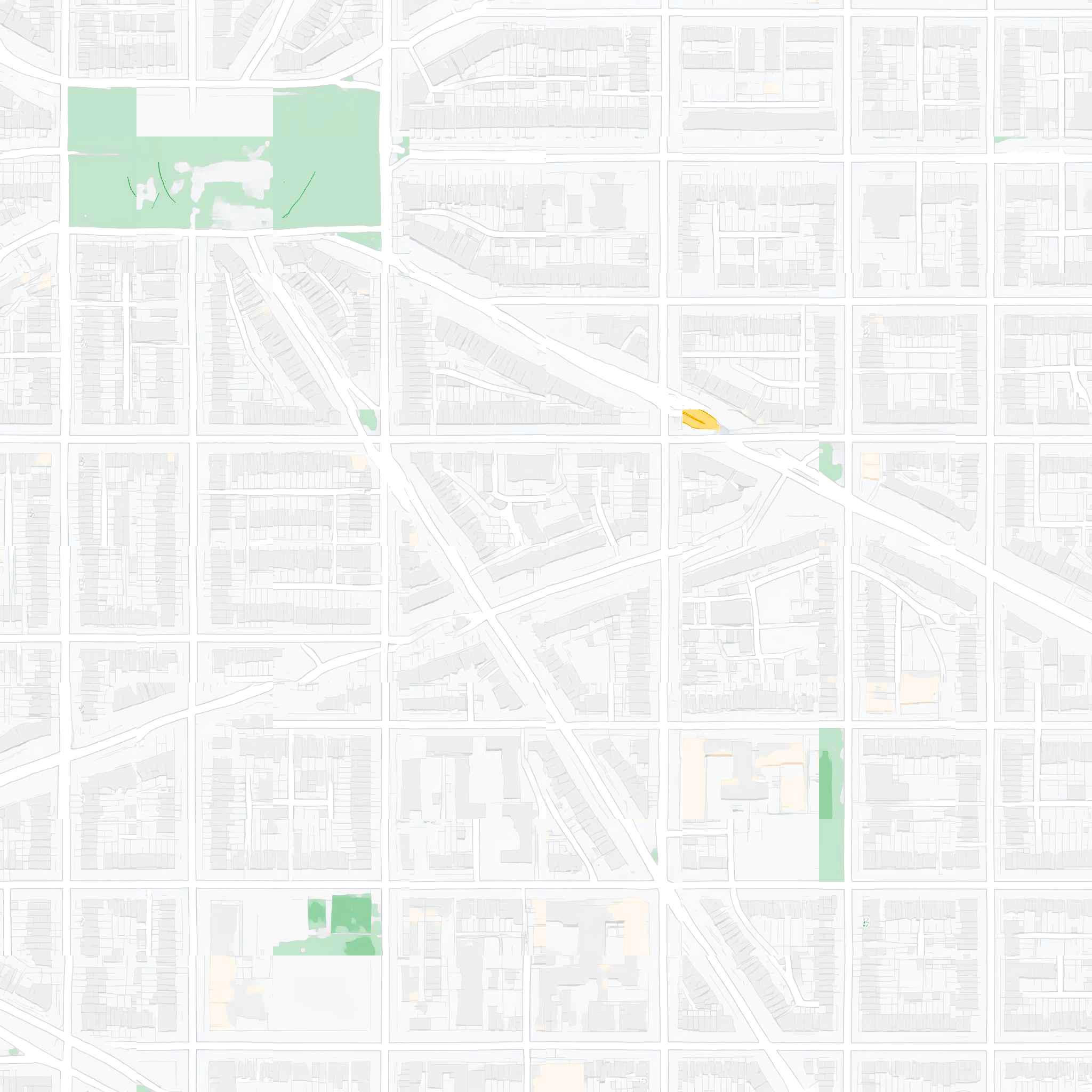}\hspace{-3mm}
					&\includegraphics[width=3.01cm, angle=0]{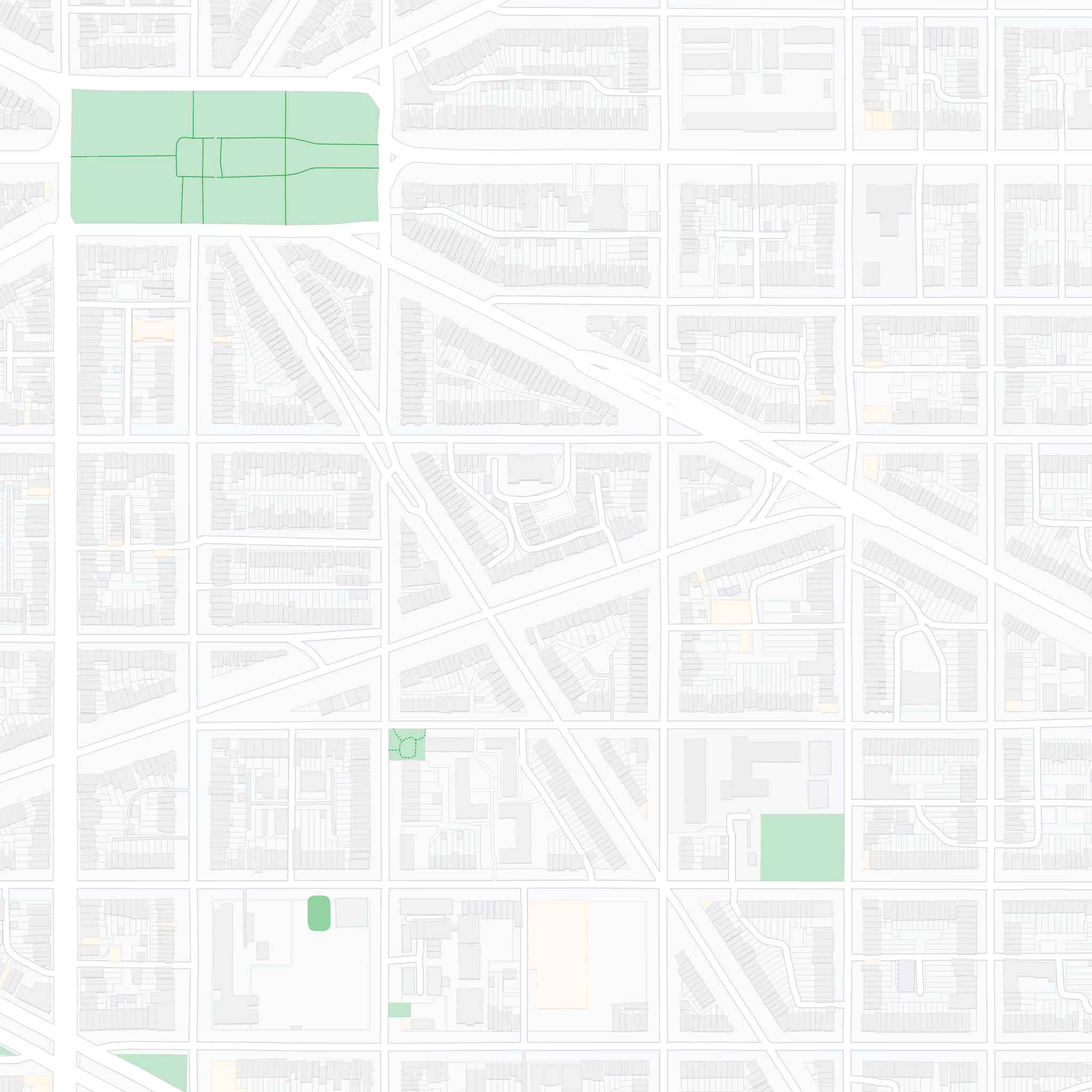}
					\begin{sideways}\qquad $2048\times 2048$\end{sideways}
					\\
					%\fbox{\rule{0pt}{2in} \rule{.9\linewidth}{0pt}}
					(a) RS image & (b) Baseline  & (c) Baseline
					& (d) Baseline
					% & (e) LAMG+CAMG
					& (e) Baseline
					& (f) Baseline
					& (g) Ground truth
					\\&&+level classifier&+level classifier&+level classifier & +level classifier
					\\&&&+ME extractor& +ME extractor& +ME extractor
					\\&&&& +MLF generator&+MLF generator
					\\&&&&  w/o the $(k-1)$-th & w/ the $(k-1)$-th
					
			\end{tabular}}
		\end{center}
		\vspace{-4mm}
		\caption{Visualized results for ablation study on MLMG-US dataset. Here are visualized results of our method after incrementally adding modules.
		}
		\vspace{+2mm}
		\label{fig:ablation}
	\end{figure*}
	%%%%%%%%%%%%%%%%%%%%%%%%%%%%%%%%%%%
	
	\subsection{Implementation Details}
	The network is trained for 100 epochs on a GeForce RTX 3090.
	%	There are 100 epochs during the training.
	We optimize the render generator, the level classifier, and the multi-level fusion generator using the Adam\cite{adam} optimizer with exponential decay rates $(\beta_1, \beta_2)=(0.5,  0.999)$.
	The initial learning rate is $1\times10^{-4}$ for the level classifier, and $2\times10^{-4}$ for the render generator, and the multi-level fusion generator.
	We also use AdamW\cite{admaw} with exponential decay rates $(\beta_1,\beta_2)=(0.9, 0.999)$ to optimize the map element extractor.
	The AdamW optimizer initializes the learning rate to $1.5\times 10^{-5}$ and uses warm-up\cite{warm_up} technology.
	The warm-up step is set to 1500.
	We randomly initialize the render generator, the level classifier, and the multi-level fusion generator.
	For the map element extractor, we initialize the backbone using the Swin-transformer model randomly pre-trained on ImageNet\cite{imagenet} and randomly initialize the rest.

	\begin{table}[tb]
		\begin{center}
			\caption{Quantitative results obtained by different methods. We use the training set of MLMG-CN for training and the test set of MLMG-US for testing.
			}
			\label{tab:Cross_Study_Areas}
			\scalebox{0.94}{
				\begin{tabular}{c|c|cccc}
					\specialrule{0em}{1.5pt}{1.5pt}
					%\toprule[1.5pt]
					\hline
					Level & Method & FID$\downarrow$ & KMMD$\downarrow$ & WD$\downarrow$ &PSNR$\uparrow$ \\
					%Level & Method & FID$\downarrow$ & IS$\uparrow$ &PSNR$\uparrow$ & SSIM$\uparrow$ 
					%& FID$^{c}$$\downarrow$ & IS$^{c}$$\uparrow$ &PSNR$^{c}$$\uparrow$ & SSIM$^{c}$$\uparrow$  \\
					%\midrule
					\hline
					\multirow{10}{*}{15}
					& Pix2Pix \cite{pix2pix}       & 396.02 & 0.59515 & 17.601 & 21.119 \\ 
					%\cmidrule{2-7} 
					& Pix2PixHD \cite{pix2pixhd}  & 393.64 & 0.53683 & 16.645 & 21.104 \\ 
					%\cmidrule{2-7}
					& CycleGAN \cite{cycleGAN}   & 358.90 & 0.58697 & 17.260 & 20.706 \\
					%\cmidrule{2-7} 
					%& StarGANv2 \cite{2020stargan}  & - & - & - & - \\
					% \cmidrule{2-10} 
					
					& SPADE \cite{spade} & 435.26 & 0.76502 & 19.297 & 20.734 \\ 
					& SelectionGAN \cite{selectiongan} & 406.55 & 0.62731 & 16.811 & 21.092 \\ 
					& TSIT \cite{tsit} & 349.14 & 0.56122 & 15.940 & 20.555 \\ 
					& LPTN \cite{lptn} & 340.72 & 0.64413 & 17.951 & 20.653 \\
					%\cmidrule{2-7}
					& SMAPGAN \cite{smapgan}  & 464.65 & 0.72831 & 18.655 & \bf 21.624 \\ 
					& CreativeGAN \cite{fuying}  & 309.06 & 0.44415 & 14.517 & 21.547 \\ 
					%\cmidrule{2-7}
					
					& Ours  & \bf 299.29 & \bf 0.42323 & \bf 14.177 & 21.584 \\
					%\midrule
					\hline
					\multirow{10}{*}{16}
					& Pix2Pix \cite{pix2pix}       & 308.65 & 0.49493 & 15.590 & 23.490 \\
					%\cmidrule{2-7} 
					& Pix2PixHD \cite{pix2pixhd}  & 251.64 & 0.40092 & 14.694 & 23.118 \\
					%\cmidrule{2-7}
					& CycleGAN \cite{cycleGAN}   & 263.18 & 0.44191 & 15.172 & 22.646 \\
					%\cmidrule{2-7} 
					%& StarGANv2 \cite{2020stargan}  & - & - & - & - \\
					% \cmidrule{2-10} 
					
					%\cmidrule{2-7}
					& SPADE \cite{spade} & 341.83 & 0.63769 & 16.710 & 23.167 \\
					& SelectionGAN \cite{selectiongan} & 330.58 & 0.50611 & 15.194 & 23.373 \\ 
					& TSIT \cite{tsit} & 278.61 & 0.46925 & 14.655 & 22.670 \\
					& LPTN \cite{lptn} & 307.11 & 0.55695 & 16.345 & 22.824 \\
					& SMAPGAN \cite{smapgan}  & 381.78 & 0.64536 & 16.991 & \bf 24.254 \\
					& CreativeGAN \cite{fuying}  & 205.22 & 0.30197 & 12.805 & 23.609 \\
					%\cmidrule{2-7}
					
					& Ours  & \bf 191.48 & \bf 0.29212 & \bf 12.248 & 23.545 \\
					%\midrule
					\hline
					\multirow{10}{*}{17}
					& Pix2Pix \cite{pix2pix}       & 269.05 & 0.40735 & 13.849 & 24.426 \\
					%\cmidrule{2-7} 
					& Pix2PixHD \cite{pix2pixhd}  & 206.56 & 0.38304 & 14.263 & 23.434 \\
					%\cmidrule{2-7}
					& CycleGAN \cite{cycleGAN}   & 200.38 & 0.40405 & 14.214 & 23.228 \\
					%\cmidrule{2-7} 
					%& StarGANv2 \cite{2020stargan}  & - & - & - & - \\
					% \cmidrule{2-10} 
					
					%\cmidrule{2-7}
					& SPADE \cite{spade} & 326.26 & 0.60956 & 15.703 & 24.148 \\ 
					& SelectionGAN \cite{selectiongan}  & 290.40 & 0.46775 & 14.826 & 24.216 \\
					& TSIT \cite{tsit} & 227.45 & 0.46671 & 14.555 & 23.381 \\
					& LPTN \cite{lptn} & 235.61 & 0.44371 & 14.484 & 23.015 \\
					& SMAPGAN \cite{smapgan}  & 352.25 & 0.59993 & 16.116 & \bf 25.133 \\ 
					& CreativeGAN \cite{fuying}  & 171.24 & \bf 0.32882 & \bf 13.253 & 23.815 \\
					%\cmidrule{2-7}
					
					& Ours  & \bf 165.85 & 0.33886 & 13.333 & 24.124 \\
					%\midrule
					\hline
					\multirow{10}{*}{18}
					& Pix2Pix \cite{pix2pix}       & 162.52 & \bf 0.29129 & \bf 11.718 & 25.158 \\
					%\cmidrule{2-7} 
					& Pix2PixHD \cite{pix2pixhd}  & 162.87 & 0.39792 & 13.804 & 23.981 \\
					%\cmidrule{2-7}
					& CycleGAN \cite{cycleGAN}   & 146.50 & 0.39239 & 13.335 & 23.999 \\
					%\cmidrule{2-7} 
					%& StarGANv2 \cite{2020stargan}  & - & - & - & - \\
					% \cmidrule{2-10} 
					
					%\cmidrule{2-7}
					& SPADE \cite{spade} & 254.02 & 0.55138 & 14.127 & 25.184 \\ 
					& SelectionGAN \cite{selectiongan}  & 252.53 & 0.49446 & 14.607 & 24.831 \\ 
					& TSIT \cite{tsit} & 189.61 & 0.49031 & 14.364 & 24.161 \\ 
					& LPTN \cite{lptn} & 192.57 & 0.46029 & 14.539 & 22.571 \\ 
					& SMAPGAN \cite{smapgan}  & 307.02 & 0.61090 & 15.059 & \bf 26.285 \\
					& CreativeGAN \cite{fuying}  & 138.27 & 0.38752 &  13.495 & 24.210 \\ 
					%\cmidrule{2-7}
					
					& Ours  & \bf 142.77 & 0.39634 & 13.658 & 24.807 \\
					%\midrule
					\hline
					\multirow{10}{*}{Avg.}
					& Pix2Pix \cite{pix2pix}        & 284.06 & 0.44718 & 14.689 & 23.548 \\ 
					%\cmidrule{2-7} 
					& Pix2PixHD \cite{pix2pixhd}  & 253.68 & 0.42968 & 14.851 & 22.909 \\ 
					%\cmidrule{2-7}
					& CycleGAN \cite{cycleGAN}   & 242.24 & 0.45633 & 14.995 & 22.645 \\
					%\cmidrule{2-7} 
					%& StarGANv2 \cite{2020stargan}  & - & - & - & - \\
					% \cmidrule{2-10} 
					
					%\cmidrule{2-7}
					& SPADE \cite{spade}  & 339.34 & 0.64091 & 16.459 & 23.308 \\ 
					& SelectionGAN \cite{selectiongan} & 320.01 & 0.52391 & 15.360 & 23.378 \\
					& TSIT \cite{tsit} & 261.20 & 0.49687 & 14.878 & 22.692 \\
					& LPTN \cite{lptn} & 269.01 & 0.52627 & 15.830 & 22.266 \\
					& SMAPGAN \cite{smapgan}  & 376.42 & 0.64612 & 16.705 & \bf 24.324 \\
					& CreativeGAN \cite{fuying}  & 205.95 & 0.36561 & 13.518 & 23.295 \\
					%\cmidrule{2-7}
					
					& Ours  & \bf 199.85 & \bf 0.36264 & \bf 13.354 & 23.515 \\ 
					%\bottomrule[1.5pt]
					\hline
			\end{tabular}}
		\end{center}
		\vspace{-0mm}
		
		\vspace{-0mm}
		
	\end{table}
	%%%%%%%%%%%%%%%%%%%%%%%%%%%%
	
	\subsection{Performance Comparison}
	To demonstrate the effectiveness of our method, we compare our method with existing image-to-image translation methods (Pix2pix\cite{pix2pix}, Pix2pixHD\cite{pix2pixhd}, cycleGAN\cite{cycleGAN}, SPADE\cite{spade}, selectionGAN\cite{selectiongan}, TSIT\cite{tsit}, and LPTN\cite{lptn}) and the RS based map generation methods (SMAPGAN\cite{smapgan}, Creative GAN \cite{fuying}).
	
	As shown in Tables~\ref{tab:mainresults1} and~\ref{tab:mainresults2}, for GAN metrics such as FID, KMMD, and WD, our method achieves the best results at each level and the average results across levels.
	For PSNR, the results of our method are inferior to SMAPGAN.
	We need to note that the visual results of SMAPGAN in Figures~\ref{fig:visual1} and~\ref{fig:visual2} are far inferior to our method.
	The generated results of SMAPGAN show blurred and unclear.
	%	Some researchers\cite{pei2018does,srgan} have found that the higher SSIM and PSNR do not mean better visual results.
	Some researchers\cite{pei2018does,srgan} have found that a higher PSNR does not mean better visual results.
	The reason we keep this metric is that it has a certain reference value in the ablation experiment.
	%	We keep these evaluation metrics because these pixel-level computed metrics can also reflect the quality of generated images to a certain extent, and combined with GAN evaluation metrics, can make the evaluation more comprehensive and accurate.
	
	Figures~\ref{fig:visual1} and~\ref{fig:visual2} show the visualized results of our method and the comparison method.
	We can see that our method works very close to the ground truth at all levels.
	The results of other methods have more breaks of road and noise at all levels, especially at the lower levels.
	
	These results show that our method generates far better results than compared methods in the RS based multi-level map generation, and prove the effectiveness of our method.

	\subsection{Ablation Study}
	Here, we verify the effectiveness of each component of our method.
	Table~\ref{tab:ablations1} shows the results of the ablation experiments with the addition of the level classifier, the map element extractor, and the multi-level fusion generator.
	
	\noindent \textbf{Level classifier.}
	The role of the level classifier is to assist the generator to optimize the output mapping at each level.
	It is used to ensure the level-dependent content differences.
	As shown in Figure~\ref{fig:ablation}(c), we can see that the visual results of the map generated after adding this classifier are better than that without this classifier.
	Specifically, the yellow background and roads that should not exist on the 16-level map are removed with the help of the level classifier.
	From Table~\ref{tab:ablations1}, we can see that after adding the level classifier, all metrics are improved compared to the baseline, especially the FID is increased by 6.83.
	By adding the level classifier, the results of each level are improved. The generated map at each level is more in line with the characteristics of its level.
	
	\noindent \textbf{Map element extractor.}
	The role of the map element extractor is to extract the main geographic element feature.
	It is used to ensure the main content consitency.
	It allows the model to focus more on the generation of the main geographic elements and generate a better quality map.
	As shown in Figure~\ref{fig:ablation}(d), we can see that the continuity and integrity of the main geographic elements are greatly improved after adding this extractor.
	Specifically, roads on the map are more coherent and vegetation locations are more accurate.
	The visual results are better when adding the map element extractor.
	From Table \ref{tab:ablations1}, we can see that all results are greatly improved after adding the extractor.
	Specifically, FID is increased by 28.57, KMMD is increased by 0.07564, WD is increased by 1.435, and PSNR is increased by 0.55.
	By adding the level map element extractor, the geographic elements of our various levels are more complete, and the metrics are greatly improved.
	
	\noindent \textbf{MLF generator w/o the $(k-1)$-th level.}
	Without the $(k-1)$-th level inputs, the model is equivalent to a lightweight generator.
	It uses the preliminary generated map to further get the refined map.
	It is one of the components of the dual generator architecture and is used to tackle the large domain gap.
	%	Because the RS pixel space is too different from the map pixel space, it is difficult to get an accurate map at once.
	As shown in Figure~\ref{fig:ablation}(e), we can see that after adding the MLF generator, the visual effect as a whole is improved.
	The details of the geographic elements are complemented.
	%	Some geographical elements that should not exist are erased when adding MLF generator.
	From Table \ref{tab:ablations1}, it can be found that all metrics are improved after adding the generator, especially FID is increased by 24.36.
	By adding the MLF generator w/o the $(k-1)$-th level, the preliminary map is reprocessed to make it closer to the real map.
	
	\noindent \textbf{MLF generator the w/ the $(k-1)$-th level.}
	The purpose of adding the MLF generator w/ the $(k-1)$-th level is to fuse the map information of the lower levels.
	It is used to further ensure the main content consistency.
	%	We can see that there is the main content consistency betwee the high and $(k-1)$-th maps.
	%	By using this consistency, we can generate more accurate map.
	As shown in Figure~\ref{fig:ablation}(f), after considering multi-level information, we can reduce some misjudgments of geographic elements caused by considering only this level of data. 
	Multi-level information can improve the quality of the generated map.
	From Table \ref{tab:ablations1}, we can see that after adding the MLF generator w/ the $(k-1)$-th level, all results are improved compared without adding the $(k-1)$-th level information, especially PSNR is increased by 0.129.
	By adding the MLF generator w/ the $(k-1)$-th level, the preliminary map incorporates information from other levels and is processed to obtain a higher-quality refined map.
	%%%%%%%%%%%%%%%%%%%%%%%%%%%%
	\begin{table}[tb]
		\begin{center}
			\caption{Quantitative single-level results on AIDOMG. The results of our method have higher quality than other methods.
			}
			\label{tab:single-level_generation}
			\scalebox{0.92}{
				\begin{tabular}{c|c|cccc}
					\specialrule{0em}{1pt}{1pt}
					\hline
					City & Method & FID$\downarrow$ & KMMD$\downarrow$ & WD$\downarrow$ &PSNR$\uparrow$ \\
					%Level & Method & FID$\downarrow$ & IS$\uparrow$ &PSNR$\uparrow$ & SSIM$\uparrow$ 
					%& FID$^{c}$$\downarrow$ & IS$^{c}$$\uparrow$ &PSNR$^{c}$$\uparrow$ & SSIM$^{c}$$\uparrow$  \\
					\hline
					\multirow{10}{*}{Haikou}
					& Pix2pix \cite{pix2pix}       & 148.03 & 0.38474 & 12.067 & 27.627 \\
					& Pix2pixHD \cite{pix2pixhd}       & 168.94 & 0.39606 & 12.006 & 27.361 \\ 
					& CycleGAN \cite{cycleGAN}       & 112.14 & 0.27461 & 10.428 & 26.484 \\ 
					
					& SPADE \cite{spade}       & 308.19 & 0.70027 & 15.144 & 27.135 \\ 
					& SelectionGAN \cite{selectiongan}       & 248.57 & 0.53087 & 13.383 & 27.645 \\ 
					& TSIT \cite{tsit}       & 151.65 & 0.40315 & 11.554 & 26.641 \\ 
					& LPTN \cite{lptn}       & 213.91 & 0.51806 & 13.402 & 26.729 \\ 
					& SMAPGAN \cite{smapgan}       & 324.78 & 0.73765 & 15.644 & \bf 29.839 \\ 
					& CreativeGAN \cite{fuying}       & 133.13 & 0.29809 & 10.653 & 27.588 \\ 
					
					& Ours \cite{pix2pixhd}  & \bf 105.07 & \bf 0.23826 & \bf 9.810  & 27.657    \\ 
					\hline
					\multirow{10}{*}{Paris}
					& Pix2pix \cite{pix2pix}       & 96.12  & 0.2062 & 9.450  & 26.462 \\ 
					& Pix2pixHD \cite{pix2pixhd}       & 125.19 & 0.2405 & 9.811  & 26.814 \\
					& CycleGAN \cite{cycleGAN}       & 132.31 & 0.2340 & 9.218  & 25.508 \\
					
					& SPADE \cite{spade}       & 276.79 & 0.5367 & 12.863 & 26.744 \\
					& SelectionGAN \cite{selectiongan}       & 254.71 & 0.4833 & 12.135 & 27.254 \\ 
					& TSIT \cite{tsit}       & 149.74 & 0.3425 & 10.287 & 25.872 \\ 
					& LPTN \cite{lptn}       & 216.35 & 0.4672 & 12.264 & 25.778 \\
					& SMAPGAN \cite{smapgan}       & 287.60 & 0.6138 & 13.811 & \bf 28.984 \\
					& CreativeGAN \cite{fuying}       & 81.93  & 0.1441 & 8.577  & 26.961 \\
					
					& Ours \cite{pix2pixhd}  & \bf 72.90  & \bf 0.1403 & \bf 8.488  & 27.078    \\ 
					\hline
					
			\end{tabular}}
		\end{center}

	\end{table}
	%%%%%%%%%%%%%%%%%%%%%%%%%%%%

	\subsection{Generalization Analysis of Cross Study Areas}
	To verify the generalization ability of our method in different regions, we use the RS images from the Chinese region for training and the RS images from the United States region for testing.
	Table~\ref{tab:Cross_Study_Areas} shows the evaluation results of the relevant methods.
	From Table~\ref{tab:Cross_Study_Areas}, we can see that our method achieves the best results on the GAN metrics averaged across levels. 
	It means that our method is still optimal for the RS based multi-level map generation across regions.
	%	In addition, to elucidate the visualization quality of the generated graphs, the generated results for each method at each level are shown in Figure~\ref{fig:Cross_Study_Areas}.
	%	Our method outperforms the comparison method in terms of coherence, completeness, and clarity of geographical elements, and is the closest to ground truth.
	
	\subsection{Comparison of the RS based single-level map generation}
	The RS based single-level map generation is a special case of the RS based multi-level map generation.
	To verify the generation effect of our method on the single-level map, we conduct single-level generation experiments on AIDOMG\cite{fuying} which is the latest single-level map public dataset.
	%	Haikou is relatively complex and Paris is relatively simple.
	%	We follow \cite{fuying} to take AIDOMG-Haikou and AIDOMG-Paris as experimental datasets.
	We follow \cite{fuying} to experiment on the cities Haikou and Paris, where Haikou is relatively complex and Paris is relatively simple.
	Table~\ref{tab:single-level_generation} shows the quantitative results of the related methods on AIDOMG, and we can see that our method also maintains the optimal results for the RS based single-level map generation.
	These further demonstrate the superiority of our method.
	\section{Conclusion}
	In this paper, we analyze the challenges of the RS based multi-level map generation,
	including the large domain gap, level-dependent content differences, and main content consistency. 
	We propose a level-aware fusion network for the RS based multi-level map generation, which aims to solve the challenges of the RS based multi-level map generation.
	%	The method tackles the three challenges, which are level-dependent content differences, content consistency, and map aesthetics, by using level classifier, map element extractor, and multi-level fusion generator.
	%	The method learns the differences of different levels, generates different content of map for different levels, and uses the content consistency of different levels to assist in generating high quality map.
	To tackle the large domain gap, we propose to generate maps in a coarse-to-fine way, \emph{i.e.}, the render generator and the multi-level fusion generator form a dual generator structure.
	We use the level classifier to discriminate the level of the map, which ensures the level-dependent content differences.
	We use the map element extractor to provide the main element feature and the multi-level fusion generator to fusion the multi-level preliminary map, which are used to ensure main content consistency. 
	%	We use the render generator to get preliminary map and use the multi-level fusion generator to fusion multi-level preliminary map, which further ensure the main content consistency.
	Our method achieves the best performance compared to the state-of-the-art RS based map generation methods\cite{smapgan,fuying} and image-to-image translation methods\cite{cycleGAN,pix2pix,pix2pixhd,selectiongan,tsit,spade,lptn}.
	In addition, to satisfy the needs of multi-level map training and testing, we collect a balanced large dataset MLMG from Google Maps.
	It provides 18,700 samples of RS images, corresponding map images, level labels, and element labels.

	In the existing results, some geographical items still lose their topology information, \emph{e.g.}, the road is not very consistent.
	In the future, we plan to investigate effective geometric constraints to further improve our model.
	%	We hope to tackle this problem by adding more efficient constraints.
	%	In the future, we plan to collect multi-level map data on a larger scale, at more levels, and in more cities and improve our method to make the model generation faster and the number of model parameters smaller.
	%	We hope that our initial work can serve as a foundation to move the field forward.
	\bibliographystyle{IEEEtran}
	\bibliography{reference}{}

\end{document}